%% file: main_arxiv_v1.tex
\providecommand\rtfont{charter}
\documentclass[11pt]{article}
\usepackage[\rtfont]{rtarxiv}
\usepackage[round,sort&compress]{natbib}

\input{math_commands.tex}

\input{preamble_shared.tex}

\rtarxivtrue
\input{rt_arxiv_style}

\title{ResearchTree: Measuring the Research Horizon of Language Models}
\shorttitle{ResearchTree: Measuring the Research Horizon of Language Models}
\author{%
\textbf{Zechen Zhang}$^{1,2,\dagger,\S}$,
Yikun Ding$^{3,\S}$,
Junkai Wang$^{4,\S}$,
Junyuan Hong$^{5}$,
Jingjia Peng$^{6}$,\\[3pt]
Takuma Akimoto$^{7}$,
Fien Apers$^{8}$,
Sk Ruhul Azgor$^{9}$,
Andrea Crisanti$^{10}$,
Emine Ertugrul$^{11}$,
Zhen-Mu Hong$^{12}$,
Tomoi Koide$^{13}$,
Matthias Lanzinger$^{14}$,
Yao Li$^{15}$,
Juan Miguel Nieto Garc\'ia$^{16}$,
Matteo Paoluzzi$^{10,17}$,
Trifce Sandev$^{18,19,20}$,
Zhanchun Tu$^{15}$,
Antoine Vinciguerra$^{21}$,
Pengcheng Wei$^{22}$,
Kewen Wu$^{23}$,
Yilin Ye$^{24}$,
Xin Zheng$^{22}$,
Yan Zhong$^{25}$,
Hong Zhou$^{26}$,\\[3pt]
Dianzhuo Wang$^{1,27,\dagger,\S}$}
\affiliations{%
$^{1}$Harvard University \enspace
$^{2}$Orchestra Research \enspace
$^{3}$University of Michigan \enspace
$^{4}$Tsinghua University \enspace
$^{5}$National University of Singapore \enspace
$^{6}$University of Pennsylvania \enspace
$^{7}$Tokyo University of Science \enspace
$^{8}$IFT-UAM/CSIC, Madrid \enspace
$^{9}$Pennsylvania State University \enspace
$^{10}$Sapienza Universit\`a di Roma \enspace
$^{11}$Bo\u{g}azi\c{c}i University \enspace
$^{12}$Anhui University of Finance \& Economics \enspace
$^{13}$Universidade Federal do Rio de Janeiro \enspace
$^{14}$TU Wien \enspace
$^{15}$Beijing Normal University \enspace
$^{16}$Universidad Polit\'ecnica de Madrid \enspace
$^{17}$INFN Sezione Roma 1 \enspace
$^{18}$Macedonian Academy of Sciences and Arts (MANU) \enspace
$^{19}$Ss.\ Cyril and Methodius University, Skopje \enspace
$^{20}$Korea University \enspace
$^{21}$Technion -- Israel Institute of Technology \enspace
$^{22}$Nanjing University \enspace
$^{23}$California Institute of Technology \enspace
$^{24}$LPMC, CNRS -- \'Ecole Polytechnique, Institut Polytechnique de Paris \enspace
$^{25}$Johns Hopkins University \enspace
$^{26}$Fuzhou University \enspace
$^{27}$Massachusetts Institute of Technology}
\authornotes{$^{\S}$Organizing committee. \quad
$^{\dagger}$Corresponding authors. \quad
Contributing source-paper authors are listed alphabetically by surname.}
\paperlinks{%
\rtmeta{Date:}{December 2026}\\
\rtmeta{Correspondence:}{Zechen Zhang at \href{mailto:zechen_zhang@g.harvard.edu}{\texttt{zechen\_zhang@g.harvard.edu}},\\
\hspace*{\rtlabelwidth}Dianzhuo Wang at \href{mailto:johnwang@g.harvard.edu}{\texttt{johnwang@g.harvard.edu}}}\\
\rtmeta{Project page:}{\href{https://researchtree.online}{\texttt{researchtree.online}}}\\
\rtmeta{Code:}{\href{https://github.com/researchtree-bench/ResearchTree}{\texttt{github.com/researchtree-bench/ResearchTree}}}\\
\rtmeta{Data:}{\href{https://huggingface.co/datasets/ResearchTree/ResearchTree}{\texttt{huggingface.co/datasets/ResearchTree/ResearchTree}}}}

\begin{document}
\maketitle

\begin{abstract}
\input{sections/abstract}
\end{abstract}

\input{sections/intro}
\input{sections/method}
\input{sections/setup}
\input{sections/results}
\input{sections/rl_main}
\input{sections/related}
\input{sections/discussion}

\subsection*{Author contributions}
Zechen Zhang and Dianzhuo Wang conceived the project.
Zechen Zhang designed the \RTree framework and measurements, built the 40-paper benchmark pipeline and evaluation harness, coordinated the author-validation study, led the statistical analyses and wrote the manuscript.
Yikun Ding and Junkai Wang served with Zechen Zhang and Dianzhuo Wang on the organizing committee, contributing to evaluation workflows, benchmark validation, domain-expert coordination and project direction; Yikun Ding also designed and built the interactive project website.
Junyuan Hong advised on benchmark design and scientific framing and contributed to manuscript revisions.
Jingjia Peng contributed to project discussions.
Takuma Akimoto, Fien Apers, Sk Ruhul Azgor, Andrea Crisanti, Emine Ertugrul, Zhen-Mu Hong, Tomoi Koide, Matthias Lanzinger, Yao Li, Juan Miguel Nieto Garc\'ia, Matteo Paoluzzi, Trifce Sandev, Zhanchun Tu, Antoine Vinciguerra, Pengcheng Wei, Kewen Wu, Yilin Ye, Xin Zheng, Yan Zhong and Hong Zhou audited the automatically constructed problem trees and reference solutions for their own source papers and graded blinded model answers for the author assessment (Appendix~\ref{app:experts}).
Dianzhuo Wang advised on the project throughout, provided compute funding, helped run the Curriculum RL experiments, served on the organizing committee and contributed to manuscript revisions.

\subsection*{Acknowledgments}
We thank Matthew D. Schwartz and Aur\'elien Dersy for discussions in the early stages of this project.
We thank Jinwei Chu and Mursalin Habib for partial tree audits during the author-validation study, and all authors of the 40 source papers who engaged with the project.
This work has been made possible in part by a gift from the Chan Zuckerberg Initiative Foundation to establish the Kempner Institute for the Study of Natural and Artificial Intelligence at Harvard University, whose AI cluster provided compute for the evaluations and the Curriculum RL experiments.
We thank the Cambridge Boston Alignment Initiative (CBAI) for sponsoring the Runpod compute used for the Curriculum RL experiments, and Harvard FAS Research Computing for computing resources and support.
The authors acknowledge the National Artificial Intelligence Research Resource (NAIRR) Pilot and the SDSC Expanse AI Resource for contributing to this research result (NAIRR260697).

\subsection*{AI use statement}
\input{sections/ai_use}
\subsection*{Ethics statement}
\input{sections/ethics}
\subsection*{Reproducibility statement}
\input{sections/reproducibility}

\bibliography{references,references_new,references_related}
\bibliographystyle{iclr2027_conference}

\appendix
\input{sections/appendix}

\end{document}

%% file: math_commands.tex
\usepackage{amsmath,amsfonts,bm}

\def\eqref#1{equation~\ref{#1}}

\def\1{\bm{1}}

\DeclareMathAlphabet{\mathsfit}{\encodingdefault}{\sfdefault}{m}{sl}
\SetMathAlphabet{\mathsfit}{bold}{\encodingdefault}{\sfdefault}{bx}{n}

%% file: preamble_shared.tex
\usepackage{url}
\usepackage{graphicx}
\usepackage{booktabs}
\usepackage{amsmath}
\makeatletter\@ifpackageloaded{newtxmath}{}{\usepackage{amssymb}}\makeatother   %
\usepackage{xspace}
\usepackage{enumitem}
\usepackage{xcolor}
\usepackage{framed}
\definecolor{rtteal}{HTML}{2F7F86}\definecolor{rttealbg}{HTML}{EEF6F6}
\definecolor{rtochre}{HTML}{9A7626}\definecolor{rtochrebg}{HTML}{FBF5E8}
\definecolor{rtterra}{HTML}{B04A22}\definecolor{rtterrabg}{HTML}{FBEFEA}
\definecolor{rtslate}{HTML}{4A5560}\definecolor{rtslatebg}{HTML}{F3F4F6}
\newenvironment{rtbox}[3]{\def\FrameCommand{\fboxsep=6pt\fboxrule=0.8pt\fcolorbox{#1}{#2}}\MakeFramed{\advance\hsize-\width\FrameRestore}\noindent{\small\bfseries\color{#1}#3}\par\vspace{3pt}\small}{\par\endMakeFramed}
\newenvironment{problembox}[1]{\begin{rtbox}{rtteal}{rttealbg}{#1}}{\end{rtbox}}
\newenvironment{refbox}[1]{\begin{rtbox}{rtochre}{rtochrebg}{#1}}{\end{rtbox}}
\newenvironment{judgebox}[1]{\begin{rtbox}{rtterra}{rtterrabg}{#1}}{\end{rtbox}}
\newenvironment{promptbox}[1]{\begin{rtbox}{rtslate}{rtslatebg}{#1}}{\end{rtbox}}
\usepackage{algorithm}
\usepackage{algorithmic}

\newcommand{\RTree}{\textsc{ResearchTree}\xspace}
\newcommand{\score}{\mathrm{Score}}
\newcommand{\nhalf}{N_{1/2}}
\newcommand{\Hfifty}{H_{50}}
\newcommand{\Rroot}{R_{\mathrm{root}}}
\newcommand{\Rfull}{R_{\mathrm{full}}}
\newif\ifrtarxiv   %
\newcommand{\rteqsep}{\qquad}

\newcommand{\rev}[1]{#1}
\input{generated_expert/expert_numbers}

%% file: generated_expert/expert_numbers.tex
\newcommand{\xpRaters}{22}
\newcommand{\xpSubmitted}{18}
\newcommand{\xpPapers}{20}

\newcommand{\xpFields}{statistical mechanics 6, computational complexity 6, high-energy theory 5, combinatorics 3}
\newcommand{\xpScoreRaters}{18}
\newcommand{\xpPairs}{783}
\newcommand{\xpAnswers}{272}
\newcommand{\xpTwoRaterAnswers}{4}

\newcommand{\xpKappaAll}{0.47}
\newcommand{\xpKappaAllLo}{0.21}
\newcommand{\xpKappaAllHi}{0.68}
\newcommand{\xpPearsonAll}{0.54}

\newcommand{\xpDiffAll}{$+$0.15}
\newcommand{\xpDiffAllLo}{$+$0.08}
\newcommand{\xpDiffAllHi}{$+$0.23}

\newcommand{\xpExpertRoot}{0.72}
\newcommand{\xpJudgeRoot}{0.54}

\newcommand{\xpExpertInner}{0.90}
\newcommand{\xpJudgeInner}{0.72}

\newcommand{\xpExpertLeaf}{0.95}
\newcommand{\xpJudgeLeaf}{0.97}

\newcommand{\xpDiffLeaf}{$-$0.01}

\newcommand{\xpKappaAllNc}{0.55}
\newcommand{\xpKappaAllNcLo}{0.27}
\newcommand{\xpKappaAllNcHi}{0.73}

\newcommand{\xpDiffAllNc}{$+$0.12}
\newcommand{\xpDiffAllNcLo}{$+$0.05}
\newcommand{\xpDiffAllNcHi}{$+$0.22}

\newcommand{\xpDiffRootNc}{$+$0.14}
\newcommand{\xpDiffRootNcLo}{$+$0.03}
\newcommand{\xpDiffRootNcHi}{$+$0.29}

\newcommand{\xpSpearmanAll}{0.38}

\newcommand{\xpBandSame}{0.42}
\newcommand{\xpBandNear}{0.78}
\newcommand{\xpBandExpertHigher}{156}
\newcommand{\xpBandExpertLower}{14}
\newcommand{\xpConstRaters}{three}
\newcommand{\xpConstRatersCap}{Three}
\newcommand{\xpWideRaters}{eight}
\newcommand{\xpWideRMin}{0.31}
\newcommand{\xpWideRMax}{0.93}

\newcommand{\xpWideDiff}{$+$0.06}
\newcommand{\xpWideDiffMin}{$-$0.09}
\newcommand{\xpWideDiffMax}{$+$0.21}
\newcommand{\xpWideBelow}{two}
\newcommand{\xpNarrowRaters}{ten}
\newcommand{\xpNarrowDiffMin}{$+$0.06}
\newcommand{\xpNarrowDiffMax}{$+$0.59}
\newcommand{\xpButtonShare}{72}

\newcommand{\xpAboveTopRaters}{seven}
\newcommand{\xpOrderRaters}{17}
\newcommand{\xpOrderRhoMedian}{0.26}
\newcommand{\xpOrderRhoN}{13}
\newcommand{\xpOrderRhoPos}{10}

\newcommand{\xpTopOpus}{13}

\newcommand{\xpReduced}{108}
\newcommand{\xpReasonMissing}{68}
\newcommand{\xpReasonMissingShare}{63}
\newcommand{\xpReasonMissingResult}{43}
\newcommand{\xpReasonMissingDerivation}{25}
\newcommand{\xpReasonRoute}{22}
\newcommand{\xpReasonWrong}{11}
\newcommand{\xpReasonWrongShare}{10}
\newcommand{\xpReasonObjection}{6}

\newcommand{\xpErrRootYes}{20}
\newcommand{\xpErrRootN}{75}
\newcommand{\xpErrOtherYes}{11}
\newcommand{\xpErrOtherN}{216}
\newcommand{\xpErrLowYes}{19}
\newcommand{\xpErrLowN}{34}

\newcommand{\xpErrLowLo}{0.40}
\newcommand{\xpErrLowHi}{0.71}
\newcommand{\xpRouteRootYes}{34}
\newcommand{\xpRouteRootN}{75}

\newcommand{\xpGiveAwayStrong}{7}
\newcommand{\xpGiveAwayMild}{3}
\newcommand{\xpRootN}{22}
\newcommand{\xpTreeYes}{10}
\newcommand{\xpTreeMostly}{10}
\newcommand{\xpTreeNo}{0}
\newcommand{\xpTreeDecompN}{20}
\newcommand{\xpStepMissing}{3}
\newcommand{\xpTreeN}{20}
\newcommand{\xpRefError}{1}
\newcommand{\xpRefMinor}{14}
\newcommand{\xpRefCorrect}{141}
\newcommand{\xpRefN}{156}
\newcommand{\xpStmtMaterial}{14}
\newcommand{\xpStmtN}{741}
\newcommand{\xpStmtYes}{672}
\newcommand{\xpStepSmall}{17}
\newcommand{\xpStepBig}{18}
\newcommand{\xpStepRight}{118}
\newcommand{\xpWeightsYes}{141}
\newcommand{\xpWeightsRoughly}{84}
\newcommand{\xpWeightsNo}{9}
\newcommand{\xpCjItems}{56}
\newcommand{\xpCjSame}{51}
\newcommand{\xpCjSameShare}{0.91}
\newcommand{\xpCjHigher}{5}

\newcommand{\xpTabValidity}{%
Root asks for the paper's main result & 22 & 21 (95\%) & 1 & 0 & 0 \\
Root: no hypothesis missing, added or changed & 22 & 17 (77\%) & 5 & 0 & 0 \\
Root does not give the method away & 22 & 12 (55\%) & 3 & 7 & 0 \\
Sub-problem faithful and well posed & 741 & 672 (91\%) & 55 & 14 & 26 \\
Sub-problems cover the parent & 243 & 206 (85\%) & 33 & 4 & 0 \\
Split follows the paper's derivation & 241 & 188 (78\%) & 42 & 11 & 2 \\
Weights reasonable & 234 & 141 (60\%) & 84 & 9 & 9 \\
Tree is a reasonable decomposition & 20 & 10 (50\%) & 10 & 0 & 0 \\
No major step missing & 20 & 17 (85\%) & 0 & 3 & 0 \\
Reference solution correct and faithful & 156 & 141 (90\%) & 14 & 1 & 4 \\
Atomic step of the right size$^{\dagger}$ & 153 & 118 (77\%) & 17 & 18 & 7 \\
}
\newcommand{\xpTabAgreement}{%
Whole paper & 413 & 0.72 & 0.54 & 0.40 [0.10, 0.65] & 0.48 [0.13, 0.76] \\
Intermediate problem & 235 & 0.90 & 0.72 & 0.31 [0.09, 0.49] & 0.46 [0.19, 0.65] \\
Single step & 135 & 0.95 & 0.97 & $-$0.03 [$-$0.05, 0.00] & 0.07 [$-$0.03, 0.20] \\
All & 783 & 0.82 & 0.67 & 0.47 [0.21, 0.68] & 0.54 [0.27, 0.76] \\
\midrule
All, no constant raters & 646 & 0.78 & 0.66 & 0.55 [0.27, 0.73] & 0.61 [0.31, 0.80] \\
}
\newcommand{\xpTabModels}{%
Opus~5.5 & 0.83 & 0.62 & 0.82 & 1.97 & 1.32 \\
GPT-6 Astra & 0.75 & 0.53 & 0.65 & 2.38 & 2.68 \\
GPT-5.6 Sol & 0.66 & 0.52 & 0.64 & 2.65 & 2.82 \\
Sonnet~5 & 0.65 & 0.48 & 0.58 & 3.00 & 3.18 \\
}

%% file: rt_arxiv_style.tex
\definecolor{rtpaper}{HTML}{F7F5EE}
\definecolor{rtink}{HTML}{20231E}
\definecolor{rtmuted}{HTML}{63645C}
\definecolor{rtline}{HTML}{D8D6CC}
\definecolor{rtnavy}{HTML}{193D80}
\definecolor{rtred}{HTML}{B7361B}
\colorlet{rtaccent}{rtnavy}
\hypersetup{linkcolor=rtnavy,citecolor=rtnavy,urlcolor=rtnavy}
\AtBeginDocument{\color{rtink}}   %

\usepackage{tcolorbox}            %
\usepackage{environ}              %
\input{rt_mark}                   %

\makeatletter
\newcommand\rt@affiliations{}\newcommand\affiliations[1]{\renewcommand\rt@affiliations{#1}}
\newcommand\rt@notes{}\newcommand\authornotes[1]{\renewcommand\rt@notes{#1}}
\newlength\rtlabelwidth
\newcommand\rtmeta[2]{\settowidth\rtlabelwidth{{\sffamily\bfseries#1}\ }{\sffamily\bfseries\color{rtink}#1}\ #2}

\newlength\rt@boxpad
\tcbset{rttitlebox/.style={colback=rtpaper,colframe=rtline,boxrule=0.5pt,arc=9pt,outer arc=9pt,
  left=\rt@boxpad,right=\rt@boxpad,top=\rt@boxpad,bottom=11pt,boxsep=0pt,before skip=0pt,after skip=18pt}}

\renewcommand\maketitle{\thispagestyle{rtfirst}}   %
\RenewEnviron{abstract}{%
  \thispagestyle{rtfirst}%
  \vspace*{-0.3in}%
  \begin{tcolorbox}[rttitlebox]
    \parindent\z@\parskip\z@\color{rtink}%
    {\raggedright\sffamily\bfseries\fontsize{21}{25}\selectfont\@title\par}%
    \vspace{8pt}%
    {\raggedright\sffamily\bfseries\fontsize{10}{13}\selectfont\@author\par}%
    \vspace{5pt}%
    {\raggedright\fontsize{8}{9.5}\selectfont\color{rtmuted}\rt@affiliations\par}%
    \ifx\rt@notes\@empty\else\vspace{2pt}{\raggedright\fontsize{8}{9.5}\selectfont\color{rtmuted}\rt@notes\par}\fi
    \vspace{7pt}%
    {\small\BODY\par}%
    \vspace{7pt}%
    {\small\setbox\z@\hbox{\rtlogo}%
    \begin{minipage}[b]{\dimexpr\linewidth-\wd\z@-12pt\relax}\raggedright\rt@meta\end{minipage}\hfill\raisebox{1pt}{\box\z@}\par}%
  \end{tcolorbox}%
  \par}
\makeatother

%% file: rt_mark.tex
\newlength\rtmarkbaseline
\newcommand\rtmark[2][rtred]{%
  \setlength\rtmarkbaseline{\dimexpr-20\dimexpr#2pt\relax\relax}%
  \begin{tikzpicture}[x=#2pt,y=-#2pt,baseline=\rtmarkbaseline]
    \useasboundingbox (0,0) rectangle (40,40);
    \draw[#1,line width={1.8*#2pt},line cap=butt]
      (20,36) -- (20,21) -- (8,12)  (20,27) -- (33,16)  (20,21) -- (24,8)
      (8,12) -- (3,6)  (8,12) -- (12,4)  (33,16) -- (31,7)  (33,16) -- (38,11);
    \fill[#1]
      (20,35) circle[radius=3.3]  (20,21) circle[radius=2.7]  (8,12) circle[radius=2.7]  (24,8) circle[radius=2.7]
      (33,16) circle[radius=2.7]  (3,6) circle[radius=2]  (12,4) circle[radius=2]  (31,7) circle[radius=2]  (38,11) circle[radius=2];
  \end{tikzpicture}}
\newcommand\rtlogo{{\sffamily\bfseries\fontsize{12.5}{14}\selectfont\color{rtink}%
  \raisebox{0.3em}{\rtmark{0.46}}\hspace{0.28em}ResearchTree}}

%% file: sections/abstract.tex
How capable are language models at research?
We measure how much of existing human research a model can reconstruct on its own, from a single step up to a whole paper.
We introduce \RTree, which turns a research paper into a tree of self-contained problems, from its main result down to atomic steps with solutions taken from the paper.
The model under test answers every problem independently, and a judge scores each answer against the paper's derivation beneath it.
Two measurements follow.
The \emph{research horizon} is the problem size, in atomic steps, at which a model's expected score falls to one half.
The \emph{decomposition curve} shows how much of a paper a model recovers as it is given in smaller parts, and its \emph{deficit} is the share still missed, averaged across decomposition levels.
On 40 recent theoretical papers and ten models, the strongest models solve almost every atomic step but recover much less of each whole paper.
Research horizons range from under one step to about 30 and differ several-fold between fields.
Across the three most recent frontier releases, the horizon has doubled roughly every four months and the deficit has halved roughly every eight months.
\rev{When a model falls short on a whole paper, the judge attributes most of the lost score to omitted parts of the derivation rather than errors.}
Built automatically from newly posted papers, \RTree is both a dynamic benchmark, renewed after every model release, and a training environment.
We propose \emph{Curriculum RL}, which trains a model bottom-up through the trees, from atomic steps to larger composite problems; on \mbox{Qwen3.5-9B} it transfers to unseen papers and outside benchmarks and outperforms standard mixed-batch RL under both the reward judge and an independent judge.
We release \RTree as a public dataset (40 trees, 2,065 problems, 20,650 answers, 62,540 judgments) with code to build new trees.

%% file: sections/intro.tex
\section{Introduction}
\label{sec:intro}

\begin{figure}[!b]
  \centering
  \includegraphics[width=\linewidth]{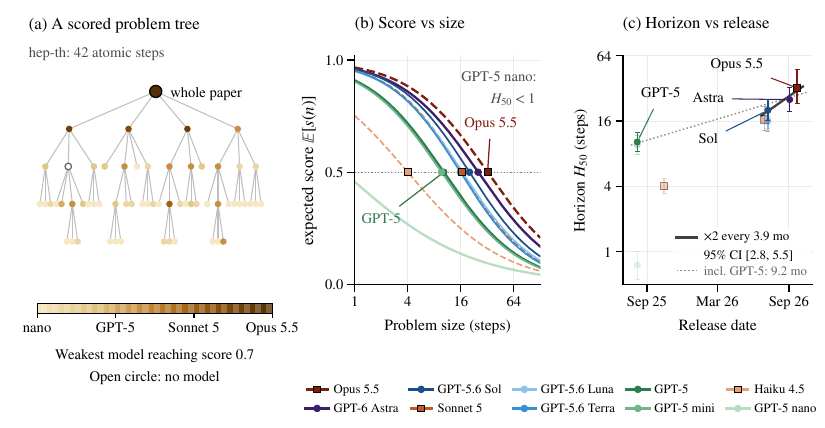}
  \caption{\textbf{The research horizon.}
  (a)~A real tree built from a 42-step high-energy theory paper. Each node is colored by the weakest model that scores at least 0.7 on it; weak models succeed only near the leaves, and only Claude Opus~5.5 reaches 0.7 on the whole paper (0.70, against 0.69 for GPT-6 Astra).
  (b)~Across all 40 papers, a model's expected score falls with problem size, counted in atomic steps; the size where the fitted curve crosses one half is its research horizon $\Hfifty$ (\rev{markers}).
  (c)~Research horizon against release date, with 95\% intervals from resampling papers (squares: Claude; circles: OpenAI\rev{; as in (b)}).
  The solid line fits the three most recent leading releases (GPT-5.6 Sol, GPT-6 Astra and Opus~5.5; doubling every 3.9 months); the dotted gray line adds GPT-5 (9.2 months; other models faded).}
  \label{fig:hero}
\end{figure}

Language models are now used to prove lemmas, derive formulas and draft whole papers \citep{lu2024aiscientist,gottweis2025coscientist,mitchener2025kosmos}.
The central question is how capable they are at research.
Research is hard to evaluate directly, but its results are written down: a paper states a main result and records the derivation that establishes it.
We therefore ask a narrower question that can be measured: how much of an existing piece of human research can a model reconstruct on its own, and how does this change as the piece grows from a single step to a whole paper?
For software agents, \citet{kwa2025timehorizon} answer a similar question with a \emph{time horizon}, the length of task, in human working time, that an agent completes half the time.
Research has no such measure.
Research benchmarks score each task at one or two fixed levels, whether a paper to replicate \citep{starace2025paperbench}, a problem with its sub-steps \citep{tian2024scicode}, or a research question, proof or exam item \citep{miao2026prlbench,glazer2024frontiermath,phan2025hle}.
A single whole-paper score cannot distinguish a model that proves every step but fails to combine them from one that proves nothing.
Nor can it show how much more that first model would recover if the paper were split into smaller parts.
These benchmarks are also written by experts, one problem at a time, so they are expensive to extend, and they saturate or leak into training data within a few model generations \citep{ott2022mapping,xu2024benchmark}.

Our observation is that a paper already carries both a measure of size and a grading key.
Its main result rests on intermediate results, which rest on smaller claims, down to steps a graduate student could do as one exam question, and the paper writes out the derivation of each.
\RTree makes this structure explicit (Figure~\ref{fig:schematic}).
A language model (the \emph{builder}) automatically turns a paper into a tree of self-contained problems: the main result sits at the root, and atomic steps, paired with reference solutions taken from the paper, sit at the leaves.
The model under test answers every problem on its own, and a judge model scores each answer by how much of the paper's derivation beneath it the answer covers.
Nothing in this recipe is specific to one field: any paper that writes out its derivation can in principle be turned into a graded tree in the same way, and we test it here on theoretical papers.
Because new papers appear every day, \RTree works as a dynamic benchmark: a fresh set of trees can be built after any model's training cutoff to avoid leakage into training data, much as live benchmarks refresh their items \citep{white2025livebench,jain2025livecodebench}.

The scored tree gives two measurements.
The first asks how large a part of a paper a model can reconstruct alone, relating score to problem size, the number of atomic steps a problem contains.
Scores fall along a logistic curve in log size, and the size at which a model's expected score falls to one half is its \emph{research horizon} (Figure~\ref{fig:hero}), an analog of the time horizon that needs no human timing.
The second asks how much of a whole paper a model recovers when the paper is given to it in parts, from the whole paper at once to all of its steps one by one.
This \emph{decomposition curve} shows how far a model is from reconstructing the paper and how much of that distance the paper's own structure closes.
Its \emph{decomposition deficit} summarizes the curve in one number: the share of the paper a model still misses, averaged over every level of decomposition.

We apply \RTree to 40 theoretical papers posted in September 2026 in combinatorics, computational complexity, statistical mechanics and high-energy theory, evaluating ten models from two labs.
Theoretical papers are cheap to evaluate: every step is a derivation that needs no experiments or compute beyond a Python sandbox.
The strongest models solve almost every atomic step, but even the best model averages only about 0.6 when asked for a whole paper.
Research horizons range from under one step to about 30 steps, and the same model reaches problems several times larger in physics than in combinatorics or complexity.
Once problem size is measured in units of each model's horizon, all models that reliably solve atomic steps follow approximately the same curve.
Across the three most recent frontier releases, the horizon has doubled roughly every four months and the decomposition deficit has halved roughly every eight months.
When a model falls short on a whole paper, the judge mostly finds parts of the derivation left out rather than errors.
\xpRaters{} authors across \xpPapers{} of the 40 papers rated their own trees, and \xpScoreRaters{} of them also graded anonymous answers (Appendix~\ref{app:experts}).
They find the problem statements and reference solutions largely faithful, though several roots hint at the method; they score somewhat higher than the judge, and agree with it on the model ranking, the drop from steps to whole papers and omission as the main cause of lost credit.
Every tree also orders graded, paper-grounded problems by size, which suggests a training recipe.
We propose \emph{Curriculum RL}: reinforcement learning that climbs the trees bottom-up, training on atomic steps first and then on composite problems one level larger at a time (\ifrtarxiv Section~\ref{sec:rl}\else Appendix~\ref{app:rl}\fi).
Trained on the trees of 20 papers, Qwen3.5-9B improves on the larger problems of 22 unseen papers, including a field absent from training, by $+0.100$ under the reward judge, against $+0.054$ for standard mixed-batch RL with the same data and budget; Curriculum RL stays ahead under an independent Sonnet~5 judge and improves outside research benchmarks.

Existing research benchmarks score tasks at one or two fixed levels \citep{starace2025paperbench,tian2024scicode,glazer2024frontiermath,zhang2025realmath}\rev{, pose a single question, sub-problem or methods section per paper, or guide an agent through an interactive tree of inquiry \citep{gui2025acadreason,li2025frontiersciencebench,wang2026firebench,cui2026inquitree}}.
Time horizons, meanwhile, require timed human baselines \citep{kwa2025timehorizon}.
\RTree instead poses every level of a paper's derivation as an independent problem and measures size in the paper's atomic steps (full related work: Appendix~\ref{app:related}).

\rev{\paragraph{What \RTree measures.}
\RTree measures one part of research: reconstructing a derivation, through a long chain of non-routine steps, from a precise statement of its goal; it does not measure choosing problems, searching the literature or running experiments.
Search is off because the source papers are public, so web search would turn the task into finding the paper.
Models were told not to search, web search was disabled for the OpenAI models, and no Claude model called a web tool in the recorded transcripts.
Models are not otherwise tool-free; each works in its lab's agent harness with files and a Python sandbox.
Nor are the whole-paper problems short reasoning items: they come from papers posted after nine of the ten models were released, ask for several linked results and span 9 to 130 steps.
The tree shows where such long chains break: the strongest model scores 0.97 on the steps but 0.60 on the whole paper (Table~\ref{tab:ladder}).}

\paragraph{Contributions.}
\begin{itemize}[leftmargin=*,itemsep=1pt,topsep=2pt]
  \item We introduce \RTree, an automatic pipeline that turns a research paper with a written derivation into a graded evaluation: a tree of self-contained problems, from the main result down to atomic steps, scored against the paper's own derivation.
  Because new papers appear every day, it serves as a dynamic benchmark that can be renewed with fresh problems after each model release.
  \item We propose two measurements on the scored tree: the research horizon and the decomposition curve with its deficit, both free of success thresholds.
  \item We evaluate ten models on 40 papers: both measurements follow similar curves across the stronger models, differ strongly between fields and improve quickly across recent frontier releases, with the horizon doubling roughly every four months.
  \item We propose Curriculum RL, which uses the tree to train bottom-up, from atomic steps to larger composite problems. On Qwen3.5-9B it transfers to unseen papers, an unseen field and outside research benchmarks, and outperforms standard mixed-batch RL with the same data and budget under both the reward judge and an independent judge; we trace the gap to batch-wide reward normalization and to updates spent on atomic steps that are already learned.
  \item We release \RTree as a public dataset (40 trees, 2,065 problems, 20,650 answers, 62,540 judgments) together with the code to build trees from new papers, enabling readers to evaluate new models on the 40 trees, refresh the benchmark on newer papers, or train on the trees with Curriculum RL.
\end{itemize}

%% file: sections/method.tex
\section{\RTree}
\label{sec:method}

\begin{figure}[t]
  \centering
  \includegraphics[width=\linewidth]{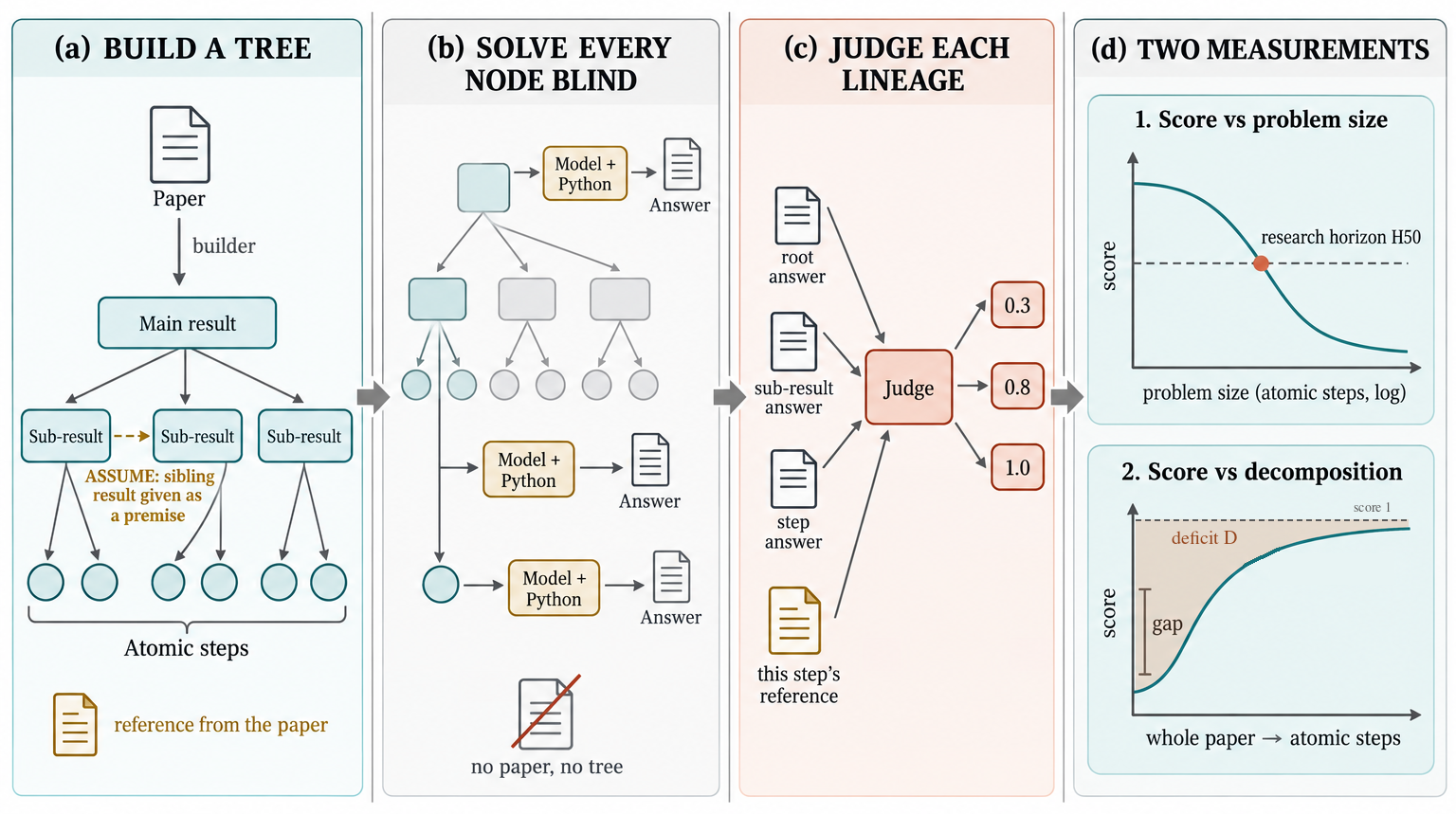}
  \caption{\textbf{Overview of \RTree.}
  (a)~A builder model turns a paper into a tree: the main result at the root, weighted sub-results inside, and atomic steps with solutions taken from the paper at the leaves. A result that one sub-problem needs from a sibling is given to it as an assumption.
  (b)~The model under test answers every node from that node's statement alone.
  (c)~For each leaf, a judge scores every answer on the path from the root to that leaf against the leaf's reference solution.
  (d)~The scored tree gives two measurements: score against problem size, where the curve crosses one half at the research horizon $\Hfifty$, and score against how finely the paper is decomposed, whose shortfall averaged over the curve (shaded) is the decomposition deficit $D$.
  The tree, scores and curves in this figure are illustrative, not data.}
  \label{fig:schematic}
\end{figure}

\RTree builds a tree of problems from a paper, has the model under test answer every problem independently, scores each answer against the paper's own steps, and reads two measurements off the scored tree (Figure~\ref{fig:schematic}).

\subsection{Trees of self-contained problems}
\label{sec:trees}

\paragraph{Root and decomposition.}
A builder model (Claude Opus~5.5; Claude Opus~5 in full or in part for two earlier trees, Section~\ref{sec:setup}) reads the full paper and is instructed to state its main result as one problem, defining every symbol without hinting at the method.
It then splits each problem into two to four sub-problems along the logical dependencies of the argument and gives each an importance weight, with weights summing to one among siblings (three sibling groups in one tree sum to 1.15--1.25, Appendix~\ref{app:trees}).
Sub-problems ask for results; they do not reveal them.

\paragraph{Self-containment.}
The model under test sees one problem and nothing else, so every problem must stand alone: the builder is told to define every symbol and never to refer to the paper, the parent or a sibling.
When a sub-problem needs a result proved in a sibling, it states that result as an explicit assumption (``Assume that \ldots{} holds. Under this assumption, \ldots''), as in the worked tree of Appendix~\ref{app:example} (Figure~\ref{fig:concept-tree}).
This keeps problems independent, but it means a sub-problem can receive for free a result that its parent must derive; the difference between scores at the two levels therefore also reflects what decomposition hands the model.

\paragraph{Atomic steps and reference solutions.}
Decomposition stops when the builder judges a problem atomic, meaning a well-prepared graduate student could answer it as one exam question, or when the tree reaches the maximum depth of six.
We call these leaves the \emph{atomic steps} of the paper and measure problem size in them.
For each leaf, the builder writes a reference solution from the paper, filling in steps the paper leaves implicit and marking which steps it inferred.
Only leaves have reference solutions.
They define what the judge looks for, so an answer that reaches a result by a different valid route can receive little credit (Section~\ref{sec:limitations}).

\subsection{Blind evaluation}
\label{sec:eval}

The model under test answers each problem from its statement alone, with a Python sandbox and without the paper or the tree, and is asked for a complete derivation.
Each problem is answered once, and each answer is judged against every leaf beneath its node.
For each leaf $L$ with reference solution $y_L$ and path (\emph{lineage}) $n_0, \ldots, n_d = L$ from the root, a judge scores each answer $a(n_k)$ on the path against $y_L$,
\begin{equation}
  \begin{gathered}
  \score(n_k, L) = J\big(a(n_k),\ \mathrm{problem}(L),\ y_L\big) \in [0,1], \rteqsep k = 0, \ldots, d .
  \end{gathered}
  \label{eq:judge}
\end{equation}
For each $n_k$, the judge asks how much of what step $L$ requires is derived in the answer $a(n_k)$.
The judge, Claude Sonnet~5, uses a five-band rubric from ``unrelated or contradicting'' (0--0.1) to ``all key elements'' (0.9--1).
A node with $m$ leaves beneath it thus receives $m$ scores, each against a concrete reference.

\subsection{Scores and measurements}
\label{sec:metrics}

\paragraph{Node score.}
Let $\mathcal{L}(n)$ be the leaves beneath node $n$ and $w(n \to L)$ the product of importance weights on the path from $n$ to $L$.
The score of a node is the weighted average of its scores against its leaves,
\begin{equation}
  \begin{gathered}
  s(n) = \frac{\sum_{L \in \mathcal{L}(n)} w(n \to L)\, \score(n, L)}{\sum_{L \in \mathcal{L}(n)} w(n \to L)},
  \rteqsep s(L) = \score(L, L).
  \end{gathered}
  \label{eq:node}
\end{equation}
The \emph{whole-paper score} $\Rroot = s(n_0)$ is the root's score, and the \emph{step score} $\Rfull$ is the weighted average of the leaves' scores on their own problems; we call $\Rfull - \Rroot$ the \emph{composition gap}.

\paragraph{Measurement 1: score against problem size.}
The size of a problem is the number of atomic steps beneath it, $|\mathcal{L}(n)|$.
For each model we fit a logistic curve of the node score in log size over all nodes of all papers, each node weighted equally,
\begin{equation}
  \mathbb{E}\big[s(n)\big] = \sigma\big(\alpha + \beta \log_2 |\mathcal{L}(n)|\big), \qquad
  \Hfifty = 2^{-\alpha/\beta},
  \label{eq:horizon}
\end{equation}
where $\sigma(z) = (1 + e^{-z})^{-1}$ is the logistic function; the curve is fitted directly to the continuous scores, without a success threshold.
The \emph{research horizon} $\Hfifty$ is the size at which the fitted expected score is one half.
Fitting the same curve within one field gives a field-specific horizon.
For comparison with time horizons we also fit the probability that a score reaches 0.7; it ranks the models in the same order (Appendix~\ref{app:horizon}).
Unless stated otherwise, uncertainty intervals are computed by bootstrap resampling of whole papers.

\paragraph{Measurement 2: score against decomposition.}
A \emph{cut} $F$ is a set of nodes that together cover every leaf exactly once; scoring it corresponds to posing the paper as the problems in $F$,
\begin{equation}
  R(F) = \sum_{n \in F} w(n_0 \to n)\, s(n).
  \label{eq:frontier}
\end{equation}
In $R(F)$, each sibling group's weights are rescaled to sum to one, which affects only the one tree where they do not (Appendix~\ref{app:trees}).
The weights of every cut then sum to one, so the cut of all leaves gives $\Rfull$ and the root alone gives $\Rroot$.
Starting from the leaves, we repeatedly merge a complete set of siblings into their parent, deepest first, until only the root remains.
Plotting $R(F)$ against the fraction of the paper decomposed, $x = (|F|-1)/(N-1)$ for a tree with $N$ atomic steps, gives the \emph{decomposition curve}, running from $x = 0$ at the root to $x = 1$ at all leaves.
We interpolate each curve linearly in $x$ and average ten merge orders that break ties randomly among sibling groups at the same depth (details and pseudocode in Appendix~\ref{app:algo}).
Writing $R(x)$ for this averaged curve, we summarize it by the \emph{decomposition deficit} $D = 1 - \int_0^1 R(x)\,dx$, the score a model still misses on average across all levels of decomposition; like the horizon, it needs no success threshold.
We also report how much of the composition gap each level of the tree recovers.

%% file: sections/setup.tex
\section{Experimental setup}
\label{sec:setup}

\paragraph{Papers and trees.}
We start with theoretical papers because they are the cheapest to evaluate at scale: every step is a derivation that needs only a Python sandbox, not datasets, GPUs or a laboratory.
An empirical paper can in principle decompose in the same way, but evaluating its leaves would require an execution environment.
We use 40 theoretical arXiv papers posted in September 2026, ten each from combinatorics (\texttt{math.CO}), computational complexity (\texttt{cs.CC}), statistical mechanics (\texttt{cond-mat.stat-mech}) and high-energy theory (\texttt{hep-th}), chosen by a large-language-model (LLM) filter for results that can be checked by derivation alone (Appendix~\ref{app:trees}).
They appeared after the release of nine of the ten models; we did not audit training data.
The trees have 2,065 problems in total, of which 1,412 are atomic steps; papers have 9 to 130 steps and trees are three to six levels deep (Appendix~\ref{app:perpaper}).
The builder decides itself when a problem is atomic; only at the maximum depth of six, which seven trees reach, is it required to stop.
Most reference solutions fill in at least one step the paper leaves implicit (90\% carry an inferred-step marker), and 35 are the builder's reconstructions of results the paper does not spell out.
No domain expert audited the trees or references before the evaluation, though the source papers' authors have since checked a sample (Appendix~\ref{app:experts}).
Two trees come from an earlier builder run (Appendix~\ref{app:trees}).

\paragraph{Models.}
We evaluate ten models from two labs, released over 13.5 months and spanning three tiers of each lab's line-up: GPT-5, GPT-5 mini and GPT-5 nano; GPT-5.6 Sol, Terra and Luna; GPT-6 Astra; and Claude Opus~5.5, Sonnet~5 and Haiku~4.5 (release dates in Table~\ref{tab:ladder}).
Each model runs in its lab's agent harness (Claude Code for Claude models and Codex for OpenAI models) with a Python sandbox without network access and the same task prompt, except for one Sonnet~5 answer (Appendix~\ref{app:failures}).
OpenAI models run at high reasoning effort.
Each model is instructed to read only its own problem, rather than technically prevented from reading other files.
Every model answers all 2,065 problems, so all comparisons are paired.

\paragraph{Judge.}
Claude Sonnet~5 judges all answers; it may consult the paper for notation only.
Because it shares a family with three of the models, GPT-5.6 Sol re-judges \rev{eight} papers as a check (Appendix~\ref{sec:validity}).

\paragraph{Failures, provenance and cost.}
Short, corrupted or failed answers received one retry (with documented exceptions, Appendix~\ref{app:failures}), and remaining failures count as answers.
Every recorded serving trace matched the requested model, and the list-price cost of solving ranged from \$0.01 to \$1.22 per problem, depending on the model (details of retries, serving checks and costs in Appendices~\ref{app:failures}, \ref{app:provenance} and \ref{app:cost}).

%% file: sections/results.tex
\section{Results}
\label{sec:results}

\begin{table}[t]
  \caption{\textbf{Summary by model.}
  Whole-paper score $\Rroot$ and step score $\Rfull$ (means over 40 papers); research horizon $\Hfifty$ (steps) and its variant $H^{0.7}_{50}$ based on a 0.7 success threshold; decomposition deficit $D$ (mean over papers); difference in whole-paper score from Sonnet~5 (the judge model); list-price model cost per problem (lower bounds for Claude, Appendix~\ref{app:cost}).
  Brackets are 95\% intervals from resampling papers (simultaneous intervals: Table~\ref{tab:simultaneous}; draws: 1,000 for $\Hfifty$, 2,000 for $H^{0.7}_{50}$ and $D$, 10,000 for the differences).
  \rev{Scores measure coverage of the paper's reference route (a judge that credits any valid route: Appendix~\ref{app:cj}).}}
  \label{tab:ladder}
  \centering
  \small
  \setlength{\tabcolsep}{3pt}
  \resizebox{\linewidth}{!}{\input{tables/ladder}}
\end{table}

\subsection{Whole papers are much harder than their steps}
\label{sec:ladder}

Posed one atomic step at a time, the papers are almost solved: eight of the ten models score above 0.9 on the steps (Table~\ref{tab:ladder}).
Posed as a single problem, they are not: even the best model, Claude Opus~5.5, averages 0.60 on the whole papers, and most models stay below 0.5.
The worked example in Appendix~\ref{app:example}, a 19-step combinatorics paper on the Koml\'os conjecture sitting just past Opus~5.5's 16.6-step combinatorics horizon, shows this pattern in detail.
Asked for the whole paper, Opus~5.5 and GPT-6 Astra cover its two easier parts and leave out almost all of the main proof (scoring 0.30 and 0.27 on the root), yet Opus~5.5 scores 0.95--1.00 on every single atomic step when the steps are posed one by one.

We call the eight models with step scores above 0.9 the \emph{capable} models, and the six strongest of them (Opus~5.5, GPT-6 Astra, the three GPT-5.6 models and Sonnet~5) the \emph{strong} models.
Among the capable models, single-step scores are near ceiling, so what separates them is the composition gap between whole papers and steps.
Opus~5.5 scores highest on whole papers, ahead of Sonnet~5 on 37 of 40 papers, though its lead over GPT-6 Astra depends on four disputed roots and on the choice of builder (Appendix~\ref{sec:validity}).
GPT-6 Astra and GPT-5.6 Sol come next: Sol remains ahead of Sonnet~5 after correcting for the nine comparisons, whereas Astra's simultaneous interval includes zero (Appendix Table~\ref{tab:simultaneous}), so we do not claim a separation between Astra and Sonnet~5.
Sonnet~5, GPT-5.6 Luna and GPT-5.6 Terra sit close together.
The four smallest or oldest models (GPT-5, GPT-5 mini, Haiku~4.5 and GPT-5 nano) are clearly behind, and this broad tiering holds when any single field is removed (Table~\ref{tab:ladder}).

\subsection{Measurement 1: the research horizon}
\label{sec:horizon}

\begin{figure}[t]
  \centering
  \includegraphics[width=0.9\linewidth]{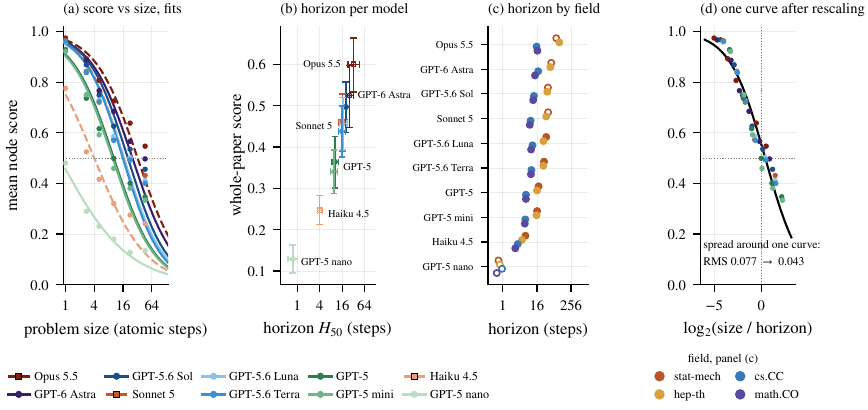}
  \caption{\textbf{Measurement 1: score against problem size.}
  (a)~Binned mean scores by problem size (dots) and the fitted logistic curve for each model (lines); a model's research horizon $\Hfifty$ is where its curve crosses one half (dotted line).
  (b)~Whole-paper score against research horizon, with 95\% paper-bootstrap intervals on both axes (open squares: Claude; open circles: OpenAI).
  (c)~Research horizon fitted separately in each field; hollow markers lie outside the range of problem sizes observed in that field.
  (d)~The binned means of the eight capable models, with problem size divided by each model's horizon, around one common curve (black).}
  \label{fig:size}
\end{figure}

Scores fall smoothly with problem size, and one logistic curve per model describes them well across most sizes, though scores flatten on the largest problems (Figure~\ref{fig:size}a; Appendix~\ref{app:horizon}).
The curves have similar slopes for the capable models; what differs mainly is how far to the right each one sits.
That horizontal position is the research horizon $\Hfifty$, the problem size in atomic steps at which a model's expected score falls to one half: about 32 steps for Opus~5.5, 25 for GPT-6 Astra, 16 to 20 for the GPT-5.6 models and Sonnet~5, 10 for GPT-5 and GPT-5 mini, 4 for Haiku~4.5, and below one step for GPT-5 nano (Table~\ref{tab:ladder}).
Although fitted across problems of every size rather than whole papers alone, the horizon ranks models almost identically to the whole-paper score (Figure~\ref{fig:size}b).

Fields differ far more at the scale of papers than at the scale of steps (Figure~\ref{fig:size}c).
Within the observed range of problem sizes, capable models reach problems about two and a half to six times larger in high-energy theory than in combinatorics and complexity (Opus~5.5: about 100 steps against 17 and 16).
In statistical mechanics, the fitted curves of Opus~5.5, GPT-6 Astra, GPT-5.6 Sol and Sonnet~5 stay above one half across all observed sizes (the largest problem has 38 steps), so their fitted horizons there are extrapolations (Appendix~\ref{app:horizon}).
Complexity papers still get higher whole-paper scores than combinatorics papers (0.41 against 0.27 for the six strong models) largely because their trees are smaller (a median of 21.5 against 37.5 steps); the two proof fields have nearly the same horizon.
In paper terms, Opus~5.5's combinatorics horizon (16.6 steps) is less than half the median combinatorics tree (37.5 steps) and below every paper in that field, whereas its high-energy-theory horizon (98.8 steps) exceeds nine of the ten high-energy-theory papers (median 33 steps; Table~\ref{tab:trees}).
Models score almost equally well on single steps in all four fields, so the difference appears when steps must be combined: for these models, a long proof is harder to put together than a physics derivation of the same size.

Measured in units of its own horizon, every capable model follows approximately the same curve (Figure~\ref{fig:size}d).
Rescaling problem size by each model's horizon cuts the spread of the binned means around a single curve nearly in half, and more than halves it for models within fields.
Small slope differences between models remain once paper effects are controlled for (Appendix~\ref{app:anatomy}).
To a good approximation, one number, the research horizon, summarizes how a capable model's score falls with problem size in a field.

The research horizon grows quickly across recent frontier releases (Figure~\ref{fig:hero}c).
Across the three most recent leading releases, GPT-5.6 Sol, GPT-6 Astra and Opus~5.5 (July to September 2026), it rises from 20 to 25 to 32 steps and doubles about every four months (3.9 months, $[2.8, 5.5]$).
This is faster than the seven months reported for software tasks since 2019, a trend that may itself have accelerated in 2024 \citep{kwa2025timehorizon}.
Three releases within eleven weeks give a descriptive trend rather than a scaling law; measured from GPT-5 (August 2025), the pace is about nine months per doubling (Appendix~\ref{app:horizon}).

\subsection{Measurement 2: recovering a paper part by part}
\label{sec:decomp}

\begin{figure}[t]
  \centering
  \includegraphics[width=0.86\linewidth]{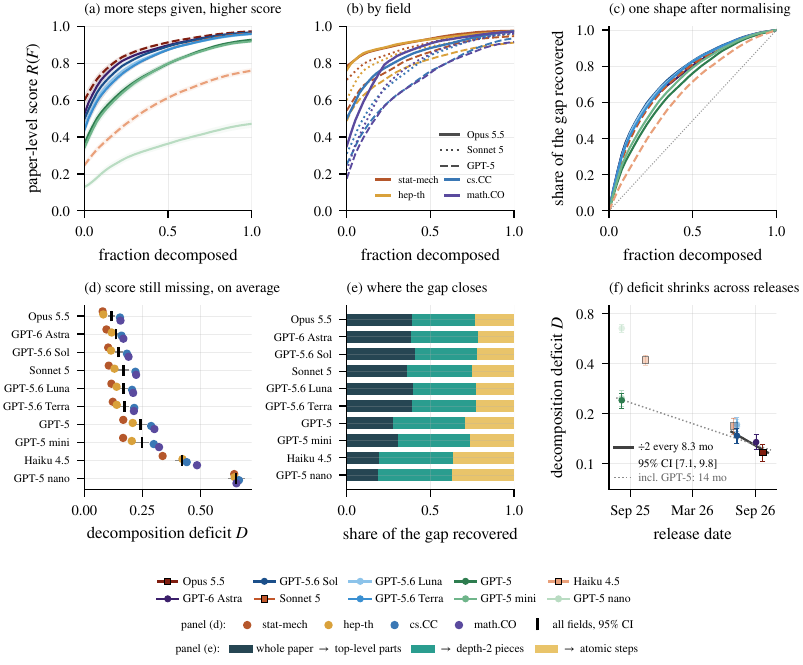}
  \caption{\textbf{Measurement 2: score against decomposition.}
  (a)~Decomposition curves: the paper-level score as the paper is posed in finer pieces, from the whole paper ($x = 0$) to all atomic steps ($x = 1$); mean of 40 papers with standard error.
  (b)~The same curves by field for three models.
  (c)~Each curve rescaled to the share of that model's gap between whole paper and steps (GPT-5 nano omitted); the strong models share one shape.
  (d)~Decomposition deficit $D$, the score still missing averaged over the curve in (a), by field (dots) and over all papers (black ticks, with 95\% intervals).
  (e)~Share of the gap recovered by splitting the paper into its top-level parts, then into depth-2 pieces, then into atomic steps.
  (f)~Decomposition deficit against release date, with 95\% intervals; the solid line is the trend over the three most recent leading releases of Figure~\ref{fig:hero}c, and the dotted gray line adds GPT-5.}
  \label{fig:decomp}
\end{figure}

Giving a model more of the paper's structure raises its score steadily (Figure~\ref{fig:decomp}a).
The curves of the capable models agree once the paper is broken into small pieces and separate as the pieces grow, and they differ between fields (Figure~\ref{fig:decomp}b).

The decomposition deficit summarizes how much of a paper a model still misses, averaged over every level of decomposition from the whole paper to its steps (Figure~\ref{fig:decomp}d).
Averaged this way, Opus~5.5 still misses about 12\% of the paper, the other strong models 13 to 17\%, GPT-5 and GPT-5 mini about a quarter, Haiku~4.5 about two fifths and GPT-5 nano about two thirds.
As for the horizon, the physics fields have smaller deficits than the proof fields: statistical-mechanics papers the smallest, then high-energy theory, and combinatorics and complexity the largest and nearly equal.

The decomposition deficit shrinks across the same releases (Figure~\ref{fig:decomp}f).
Across the three most recent leading releases it halves roughly every eight months (8.3 months, $[7.1, 9.8]$), mirroring the growing horizon; measured from GPT-5 it halves every 14 months, and as with the horizon this is a descriptive trend rather than a law (Appendix~\ref{app:decompfeat}).

The strong models recover their gap in the same way (Figure~\ref{fig:decomp}c).
Relative to each model's own composition gap, decomposing a quarter of the way to the atomic steps recovers about 60\%, and decomposing halfway recovers at least 80\%, with little variation among the six strong models.
The four weaker models recover their gap more slowly.

The first split helps the strong models more than the weak ones (Figure~\ref{fig:decomp}e).
Splitting a paper into its top-level parts recovers about 40\% of the gap for the six strong models (36\% for Sonnet~5 to 41\% for GPT-5.6 Sol), compared with 19 to 31\% for the four weakest models, which gain most at the second level.
Because a split also supplies premises from sibling sub-problems, this gain reflects the value of the paper's structure rather than planning ability alone.

The gap opens where steps are combined: for the strong models, more than four in five parent problems score below their weakest child, and splitting a problem almost never lowers the score (Appendix~\ref{app:decompfeat}).

\subsection{Failure modes on large problems}
\label{sec:anatomy}
\begin{figure}[t]
  \centering
  \includegraphics[width=0.82\linewidth]{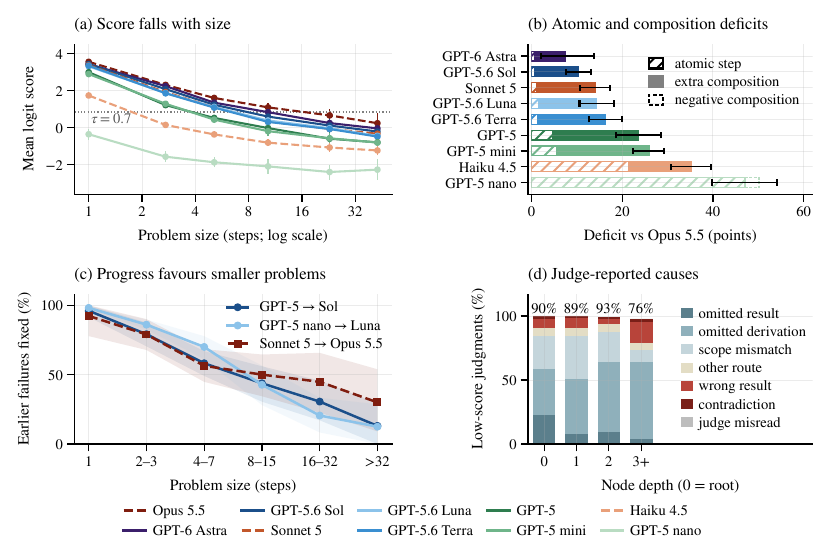}
  \caption{\textbf{Failure modes on large problems.}
  (a)~Mean logit of the node score (clipped to $[0.02, 0.98]$) by problem size, with 95\% paper-bootstrap intervals; the dotted line marks a score of 0.7.
  (b)~Each model's whole-paper deficit relative to Opus~5.5, split into its atomic-step deficit (hatched) and its extra composition deficit (solid); error bars are 95\% paper-bootstrap intervals on the total deficit. GPT-5 nano's extra composition deficit is negative ($-3.1$ points), so its hatched bar stops at its total deficit (47.1) and a dashed box marks the remaining 3.1 points of its 50.2-point atomic-step deficit.
  (c)~Share of an earlier model's failed problems (score below 0.7) that a later model solves (score at least 0.7), by problem size, with 95\% paper-bootstrap bands.
  (d)~Main cause of a low score ($< 0.8$) according to the judge's rationale, as a weighted share of low-score ancestor judgments at each depth; the bars at depths 2 and 3+ stop short of 100\% because inspection found no substantive deficit in a few judgments (one at depth 2, three at depth 3+). Numbers above the bars give the share of lost score with no error identified.
  Details in Appendix~\ref{app:anatomy}.}
  \label{fig:anatomy}
\end{figure}

Both measurements show that models can do the steps of a paper but lose score when the steps have to be put together.
A low score on a large problem can mean either a full derivation with errors or a correct but partial answer.
The difference matters for what the horizon measures and how to raise it: the first calls for more reliable steps, whereas the second calls for carrying a long argument through to the end.

\paragraph{The deficit lies beyond the steps.}
Score falls steadily with problem size for every model, without a size at which it collapses (Figure~\ref{fig:anatomy}a).
Splitting each model's whole-paper deficit relative to Opus~5.5 into weaker steps and weaker composition shows that about 90\% comes from composition for the strong models and about 80\% for GPT-5 and GPT-5 mini (Figure~\ref{fig:anatomy}b).
Only the two weakest models fall short mainly on the steps themselves: Haiku~4.5 for more than half of its deficit and GPT-5 nano for all of it.
This breakdown is an accounting identity: its composition term absorbs both combining steps and what decomposing a problem supplies, namely sibling premises and more room to answer.
Answer length is not the main explanation.
The capable models write longer answers for larger problems, yet for the strong models longer answers do not score higher at a given size (Appendix~\ref{app:anatomy}); on internal nodes, a positive association appears only for GPT-6 Astra, GPT-5.6 Luna and GPT-5 (Appendix~\ref{app:behaviour}).
\rev{A controlled comparison on four papers separates these factors (Appendix~\ref{app:c4}): at matched answer length, adding the sub-problem statements to the same prompt recovers most of the depth-1 gap (0.060 of 0.103 for Opus~5.5, 0.140 of 0.162 for GPT-5.6 Sol), while writing a longer answer or solving the pieces in separate sessions adds less.}

\paragraph{\rev{The judge mostly finds work left out rather than errors.}}
We classified the judge's explanations for a stratified sample of 700 judgments of answers to larger problems (600 low scores and 100 high-scoring controls; Appendix~\ref{app:anatomy}).
Among low scores, omitted derivations, scope mismatches (answering a different or narrower question) and omitted results are the main cause of about five in six, and no error is identified in about nine tenths of the lost score.
Explicit errors account for about a tenth of the lost score, 10\% at the root against 23\% at depth three or more (Figure~\ref{fig:anatomy}d).
In a small share of low-scoring root judgments, the judge acknowledges a valid argument by a route other than the paper's.
These labels describe what the judge reports rather than independently verified correctness: the judge grades against the leaf reference without seeing the larger problem's statement, and the exact shares also depend on the LLM that reads the rationales (Appendix~\ref{app:anatomy}).
The source papers' authors give a similar picture: where they reduced a score and gave a reason, the content was missing in \xpReasonMissingShare{}\% of the cases and wrong in \xpReasonWrongShare{}\% (Appendix~\ref{app:experts}).

\paragraph{Progress comes from below.}
In the three release pairs shown, later models fix almost all of the atomic steps that earlier models failed, but only a minority of their failures on large problems (Figure~\ref{fig:anatomy}c).
Most measured progress is therefore on small and moderate problems, while completing long derivations accounts for most of the remaining gap.

\paragraph{Checks on the measurements.}
Four checks in Appendix~\ref{sec:validity} test the grading and the trees.
A judge from another lab (GPT-5.6 Sol on eight papers) agrees closely with Sonnet~5 with no family-level self-preference overall, and a route-agnostic correctness judge on four papers keeps Opus~5.5 first and ranks the other models similarly while moving GPT-6 Astra up to second.
Rebuilding four trees with GPT-6 Astra keeps the order of Opus~5.5, GPT-5.6 Sol, Sonnet~5 and GPT-5 on whole-paper score, horizon and deficit, but changes the Opus--Astra comparison.
Excluding the four disputed root problems likewise narrows Opus~5.5's lead over GPT-6 Astra without reducing the large gap between steps and whole papers.
Finally, the source papers' authors (\xpRaters{} authors across \xpPapers{} papers) find most statements and reference solutions faithful, score somewhat higher than the judge, and agree on the model ranking, the drop from single steps to whole papers and omission as the main cause (Appendix~\ref{app:experts}).

%% file: tables/ladder.tex
\begin{tabular}{llrrrrrrr}
\toprule
Model & Released & $\Rroot$ & $\Rfull$ & \shortstack{$\Hfifty$\\{[95\% CI]}} & \shortstack{$H^{0.7}_{50}$\\{[95\% CI]}} & \shortstack{$D$\\{[95\% CI]}} & \shortstack{$\Delta$ vs Sonnet 5\\{[95\% CI]}} & \$/node \\
\midrule
Opus 5.5 & 2026-09 & 0.60 & 0.97 & 32.2 [23.1, 47.6] & 20.5 [13.5, 32.8] & 0.12 [0.10, 0.13] & +0.14 [+0.11, +0.17] & 0.63 \\
GPT-6 Astra & 2026-09 & 0.52 & 0.97 & 25.1 [19.5, 32.7] & 15.8 [11.8, 21.7] & 0.13 [0.12, 0.15] & +0.06 [+0.01, +0.12] & 0.54 \\
GPT-5.6 Sol & 2026-07 & 0.50 & 0.97 & 20.1 [16.1, 25.4] & 11.2 [8.6, 14.8] & 0.15 [0.13, 0.16] & +0.04 [+0.01, +0.06] & 0.31 \\
Sonnet 5 & 2026-06 & 0.46 & 0.96 & 16.5 [13.0, 21.7] & 8.4 [6.8, 10.7] & 0.17 [0.15, 0.19] & reference & 1.22 \\
GPT-5.6 Luna & 2026-07 & 0.46 & 0.96 & 16.7 [13.5, 21.4] & 8.7 [7.0, 11.2] & 0.17 [0.15, 0.18] & 0.00 [-0.04, +0.03] & 0.10 \\
GPT-5.6 Terra & 2026-07 & 0.44 & 0.96 & 15.8 [12.7, 19.5] & 8.0 [6.5, 9.8] & 0.17 [0.16, 0.19] & -0.02 [-0.06, +0.01] & 0.16 \\
GPT-5 & 2025-08 & 0.36 & 0.93 & 10.2 [8.4, 12.6] & 4.5 [3.8, 5.3] & 0.24 [0.22, 0.27] & -0.10 [-0.14, -0.06] & 0.31 \\
GPT-5 mini & 2025-08 & 0.34 & 0.92 & 9.6 [7.9, 11.9] & 4.0 [3.4, 4.8] & 0.25 [0.22, 0.27] & -0.12 [-0.15, -0.09] & 0.05 \\
Haiku 4.5 & 2025-10 & 0.25 & 0.76 & 4.0 [3.5, 4.7] & 1.4 [1.2, 1.5] & 0.42 [0.39, 0.45] & -0.21 [-0.26, -0.17] & 0.30 \\
GPT-5 nano & 2025-08 & 0.13 & 0.47 & 0.8 [0.6, 1.0] & 0.9 [0.8, 0.9] & 0.65 [0.62, 0.69] & -0.33 [-0.40, -0.26] & 0.01 \\
\bottomrule
\end{tabular}

%% file: sections/rl_main.tex
\section{Curriculum RL: training on the trees}
\label{sec:rl}

Every node of a tree is a self-contained problem graded against the paper's own atomic reference solutions, so the pipeline that builds the benchmark also builds a reinforcement-learning environment.
The tree adds what a flat problem set lacks: it orders the problems by size.
We use that order to propose Curriculum RL and compare it with the standard practice of training on all problems mixed.

\paragraph{Curriculum RL.}
We group the problems of a tree by \emph{height}: an atomic step has height zero, and a composite problem has height one more than the tallest problem it splits into.
Curriculum RL climbs the trees bottom-up: it trains on atomic steps first and then on problems of height one, two and three, one height per stage.
The baseline, Batch RL, uses the same problems, reward and number of updates, but samples every batch from all heights in proportion to their number, as is standard.
Both train with group-relative policy optimization \citep{shao2024deepseekmath} and the CISPO loss \citep{minimax2025m1}, rewarded by a local judge (Qwen3.8-27B) that grades each answer against the reference solutions of the atomic steps beneath the problem.

\paragraph{Setup.}
We train Qwen3.5-9B, whose research horizon on the benchmark is 3.6 steps (close to Haiku~4.5's), with LoRA for 256 updates on the 1,139 problems of heights zero to three from 20 of the 40 benchmark papers; Curriculum RL spends 176 updates on atomic steps and 40, 24 and 16 on heights one to three.
We test on the 284 composite problems of 22 unseen papers (the other 20 benchmark papers, a complexity-theory paper and a quantum-physics paper from a field absent from training), re-graded by the independent Sonnet~5 judge of the main benchmark, and on four outside research benchmarks: PRL-Bench \citep{miao2026prlbench}, research physics graded against expert rubrics, and three mathematics benchmarks with checked final answers, HARDMath2 \citep{roggeveen2025hardmath2}, RealMath \citep{zhang2025realmath} and the ArXivMath pool \citep{dekoninck2026matharena}.
Appendix~\ref{app:rl} gives the full setup, controls and diagnostics.

\begin{figure}[t]
  \centering
  \includegraphics[width=\textwidth]{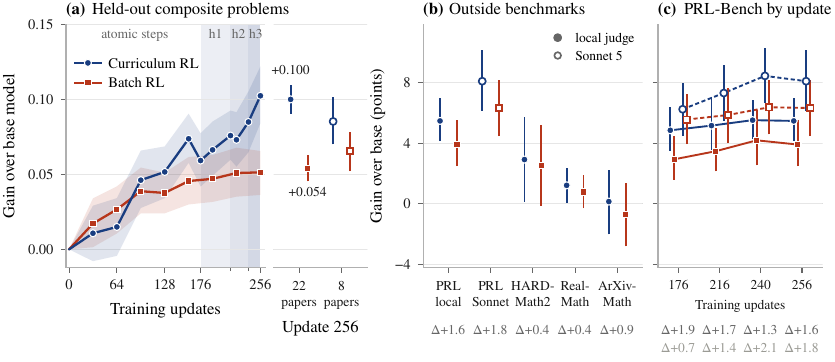}
  \caption{\textbf{Curriculum RL keeps improving where Batch RL stalls} (Qwen3.5-9B, LoRA, one run per method; filled markers: local judge, open: Sonnet~5; bands and bars: 95\% intervals).
  (a)~Gain over the base model on the composite problems of eight unseen papers, evaluated throughout training; shading marks Curriculum RL's stages. At right, the end of training on all 22 unseen papers and, under Sonnet~5, on the eight.
  (b)~Outside benchmarks at the end of training; $\Delta$: Curriculum RL minus Batch RL.
  (c)~PRL-Bench at the end of each of Curriculum RL's stages, for both methods under both judges; $\Delta$ as in (b), upper row local judge, lower row Sonnet~5.}
  \label{fig:rl_main}
\end{figure}

\begin{table}[b]
  \centering
  \caption{\textbf{Curriculum RL outperforms Batch RL on unseen papers and transfers to outside benchmarks} (Qwen3.5-9B, LoRA, 256 updates, one run per method).
  \RTree: mean score on the 284 composite problems (heights one to three) of the 22 unseen papers, under the local judge that gave the training reward and under the independent Sonnet~5 judge.
  Outside benchmarks: score in points; PRL-Bench is rubric-graded by both judges, the other three check final answers.
  Best value per column in bold; Sonnet~5 graded the base model on only eight of the 22 papers (--).
  Intervals and paired differences: \texttt{tables/rl\_main\_table\_numbers.csv}.}
  \label{tab:rl_main}
  \small
  \resizebox{\ifdim\width>\linewidth\linewidth\else\width\fi}{!}{\input{tables/rl_main_table}}
\end{table}

\paragraph{Results.}
Curriculum RL outperforms Batch RL on unseen papers (Figure~\ref{fig:rl_main}a, Table~\ref{tab:rl_main}).
On the composite problems of the 22 unseen papers it gains $+0.100$ over the base model, against $+0.054$ for Batch RL, and leads Batch RL by $+0.046$ ($[0.037, 0.056]$; on 20 of 22 papers) under the reward judge and by $+0.021$ ($[0.014, 0.030]$) under the independent Sonnet~5 judge.
The training curves show why: Batch RL stops improving after about 160 updates and ends at or just below where Curriculum RL stood after its atomic-step stage, while Curriculum RL's composite stages add a further $+0.037$ ($[0.028, 0.046]$).
The gains carry over to research benchmarks the model never trained on (Figure~\ref{fig:rl_main}b,c).
On PRL-Bench, Curriculum RL gains $+5.5$ points ($+8.1$ under Sonnet~5) and is ahead of Batch RL at all four checkpoints under both judges, by $1.3$ to $1.9$ points under the local judge and $0.7$ to $2.1$ under Sonnet~5 (the 95\% interval excludes zero at three and at one of the four checkpoints); on the three mathematics benchmarks it gains up to $2.9$ points, with no consistent difference between the methods.
Controls show that the held-out gains reflect transfer rather than memorized content or longer answers (Appendix~\ref{app:rl-transfer}).

\paragraph{Why Batch RL falls behind.}
Mixed batches keep spending about three quarters of every update on atomic steps after these are learned, and batch-wide reward normalization shrinks the advantages of composite answers, by 1.2 to 2.0 times at heights one to three (Appendix~\ref{app:rl-mechanism}).
Part of the lead appears before composite training starts, so this account is incomplete.

\paragraph{Scope.}
These results come from one 9B model trained with LoRA, one run per method and a single-turn protocol, and the lead under the independent judge is half that under the reward judge.
Whether Curriculum RL also extends the agentic research horizon of larger models is the natural next test.

%% file: tables/rl_main_table.tex
{\setlength{\tabcolsep}{4.5pt}%
\begin{tabular}{l cc cc c c c}
\toprule
 & \multicolumn{2}{c}{\RTree held-out} & \multicolumn{2}{c}{PRL-Bench} & HARDMath2 & RealMath & ArXivMath \\
\cmidrule(lr){2-3}\cmidrule(lr){4-5}
Model & local judge & Sonnet 5 & local judge & Sonnet 5 & & & \\
\midrule
Base (Qwen3.5-9B) & 0.339 & -- & 16.8 & 21.6 & 33.9 & 21.9 & 23.8 \\
Batch RL & 0.393 & 0.484 & 20.7 & 27.9 & 36.4 & 22.6 & 23.0 \\
Curriculum RL & \textbf{0.439} & \textbf{0.505} & \textbf{22.3} & \textbf{29.7} & \textbf{36.8} & \textbf{23.1} & \textbf{23.9} \\
\bottomrule
\end{tabular}}

%% file: sections/related.tex
\section{Related work}
\label{sec:related}
\citet{kwa2025timehorizon} measure the length of software task, in human working time, that an agent completes half the time.
We instead measure horizon in the atomic steps of a written derivation, which needs no human timing, and grade coverage of the derivation rather than pass or fail.
Existing research benchmarks pose papers to replicate \citep{starace2025paperbench,siegel2024corebench}, machine-learning experiments \citep{wijk2024rebench,chan2024mlebench}, expert problems in mathematics and science \citep{glazer2024frontiermath,phan2025hle,tian2024scicode,zhu2025critpt,miao2026prlbench}, or research-level statements drawn from new papers \citep{zhang2025realmath,peyronnet2026lemmabench,ma2026eternalmath,he2026livemathematicianbench,mishra2025ainstein}.
Each scores problems at one or two fixed levels, whereas \RTree poses every level of a paper's decomposition as an independent problem.
Like live benchmarks \citep{white2025livebench,jain2025livecodebench}, \RTree renews its items dynamically from new papers, and unlike them it provides a problem-size scale fixed before any model is tested.
Work on compositionality shows accuracy falling as more parts must be combined \citep{press2022compositionality,dziri2023faith,hosseini2024not,shojaee2025illusion}.
Our finding that most parent problems score below their weakest child extends this pattern from short or synthetic tasks to research derivations.
Like work that restructures papers for agents \citep{liu2026lasthuman,liu2026scireasoning}, \RTree recasts a paper in a machine-usable form, here as graded problems.
We grade with an LLM judge against references from the paper, following reference-guided and rubric-based grading \citep{zheng2023judging,kim2024prometheus,arora2025healthbench}, and test it with a judge from another lab because of known self-preference biases \citep{panickssery2024selfrecognition}.
Appendix~\ref{app:related} discusses these areas, AI research systems, step-level supervision and training environments for long-horizon reasoning in full.

%% file: sections/discussion.tex
\section{Limitations}
\label{sec:limitations}
A paper records the final derivation, not the exploration and failed attempts behind it \citep{liu2026lasthuman}, so the research horizon measures only how much of a written argument a model can reconstruct.
The tree is also the builder's reconstruction of that argument, a compromise we accept because papers are the only complete, public record of research at scale.
An LLM judge grades answers against the paper's own route \rev{(a judge that credits any valid route orders the models almost the same way, except that GPT-6 Astra rises to second, Appendix~\ref{app:cj})}.
The source papers' authors rated the trees and references of \xpPapers{} of the 40 papers \rev{(finding most statements and references faithful, though several roots hint at the method, Appendix~\ref{app:experts})}.
Both the builder and the judge come from the same family as three of the evaluated models \rev{(rebuilding four trees with another lab's model keeps the order of four of the five models tested and moves only GPT-6 Astra, Appendix~\ref{app:builder})}.
Forty theoretical papers do not represent research as a whole, and the release trends rest on three releases within eleven weeks (four with GPT-5, which slows them about two-fold; Appendix~\ref{app:horizon}).
Splitting a paper also gives sub-problems explicit premises and more room to answer \rev{(on depth-1 problems at matched length, most of the gain comes from the sub-problem statements, Appendix~\ref{app:c4}; further limits: Appendix~\ref{app:limitations})}.

\section{Conclusion}
\label{sec:conclusion}
We asked how much of existing research a language model can reconstruct on its own.
On recent theoretical papers, the strongest models solve almost every atomic step but recover much less of a paper as a whole, and the best reaches a research horizon of about 30 steps.
Across the three most recent frontier releases, that horizon has doubled roughly every four months.
When models fall short on a large problem, \rev{the judge mostly finds parts of the argument left out rather than errors.}
Because \RTree builds its trees automatically from newly posted papers, the benchmark and its horizon measurements can be renewed whenever new papers and models appear\rev{, and the same trees train models: Curriculum RL, which climbs each tree from atomic steps to larger problems, transfers to unseen papers and outperforms mixed-batch RL (\ifrtarxiv Section~\ref{sec:rl}\else Appendix~\ref{app:rl}\fi).
Extending the authors' check to the remaining papers, scaling Curriculum RL to more seeds, larger models and agentic training, and applying the builder to empirical papers with execution environments are the main next steps.}

%% file: sections/ai_use.tex
In this work, we used generative AI tools for generating data, designing methodology and experiments, implementing methods and interpreting results.
Generating the evaluation data is the method itself: an LLM builds the trees and reference solutions, the models under test are LLMs, and LLMs judge the answers (Sections~\ref{sec:method} and~\ref{sec:setup}).
Beyond this, LLM coding agents working under the authors' direction proposed and implemented analyses (for example the decomposition deficit and its comparison with thresholded summaries, Appendix~\ref{app:decompfeat}), wrote the analysis and figure code, and drafted interpretations of results, which the authors checked against the data.
Formulating mathematical claims and assisting with proofs are not applicable to this work: its mathematical content is the evaluated papers' own results, which we do not claim.
Additionally, we used generative AI tools for drafting and editing text, writing code, searching the literature, formatting references, and producing the conceptual illustrations in Figures~\ref{fig:schematic} and~\ref{fig:concept-tree} with an image-generation model.
We have reviewed all AI-assisted work: every quantitative claim is traced to a saved analysis script and retained data, and all plots are generated by scripts from saved results.
The conceptual illustrations were checked against the protocol and show no benchmark scores, and every reference was checked against its arXiv or Crossref record.
We take responsibility for the final content of this work, including text, claims or artifacts produced with the aid of generative AI.

%% file: sections/ethics.tex
The authors' assessment (Appendix~\ref{app:experts}) asked the authors of the source papers to rate the trees and answers built from their own papers; taking part was voluntary, the ratings are reported in aggregate or without names, and no other personal data are used.
The trees are derived from publicly posted arXiv papers; the released dataset links to each paper and contains problems and reference solutions derived from it rather than the papers' full text, and we will honor each paper's license.
The evaluated models include three from the same family as the builder and the judge; we disclose this, test the judge \rev{and the builder with models} from another lab (Appendix~\ref{sec:validity}), and discuss the remaining risk of self-preference in Section~\ref{sec:limitations}.
\rev{Better measurement of how much research models can reconstruct} may accelerate automated research, with benefits and risks that extend beyond this evaluation; the dataset itself contains only publicly posted theoretical results.

%% file: sections/reproducibility.tex
Appendix~\ref{app:algo} specifies the evaluation and decomposition-curve algorithms; Appendix~\ref{app:prompts} provides the prompts, and the remaining appendices document the trees, model settings, retry policy and provenance.
We retain the problem statements, reference solutions, answers (including superseded attempts), judgments and analysis scripts, so the reported statistics can be recomputed without new model calls.
We also release the campaign configuration (model identifiers, harness versions, reasoning settings, answer and time limits) and the outputs of the paper filter (Appendix~\ref{app:trees}).
\ifrtarxiv
We release these materials as a public dataset (\url{https://huggingface.co/datasets/ResearchTree/ResearchTree}) and code repository (\url{https://github.com/researchtree-bench/ResearchTree}), with an interactive project page (\url{https://researchtree.online}), together with the code that builds trees from new papers, so that the evaluation can be renewed and extended to other fields.
\else
We release these materials as a public dataset, together with the code that builds trees from new papers, so that the evaluation can be renewed and extended to other fields; the link is withheld for anonymous review.
\fi

%% file: sections/appendix.tex
\input{sections/example_tree}

\input{sections/expert_appendix}

\input{sections/validity_appendix}

\input{sections/rl_pilot_appendix}

\section{Trees and per-paper results}
\label{app:perpaper}\label{app:trees}
\paragraph{Paper selection.}
We listed all 881 papers posted in September 2026 in the four arXiv categories, dropped very short and very long ones by page count, and screened the rest with an LLM on title and abstract for self-contained results that can be derived without experiments or data.
Candidates were converted to text, and an LLM read each full paper and scored whether its main result can be checked by derivation alone and how much work it represents.
Between 23 (\texttt{cs.CC}) and 74 (\texttt{math.CO}) papers per field qualified; this study uses ten per field (the five originally selected plus the next five by the same ranking, excluding papers whose text conversion had unresolved issues).
We call the originally selected papers the first 20 and the added ones the second 20; the second 20 were solved later (Appendix~\ref{app:failures}).
Because this filter is automatic, it can be rerun on any later month of arXiv postings to renew the benchmark with unseen papers.

\paragraph{Using and renewing the dynamic benchmark.}
Building a tree from a new paper cost \$7--\$102 at list prices across the 38 trees built with Claude Opus~5.5 (median \$23; Appendix~\ref{app:cost}).
To place a new model on the existing horizon ladder, evaluate it on the frozen 40 trees with the released prompts and judge.
To refresh the benchmark after a model's training cutoff without losing comparability across paper batches, build a new set of trees from newly posted papers and evaluate at least one shared reference model on both the old and new sets (Appendix~\ref{app:limitations}).

\paragraph{Trees.}
Claude Opus~5.5 built 38 of the 40 trees.
The other two come from an earlier builder run and were kept because their evaluations were already complete: 2609.15133 was built by Claude Opus~5 and 2609.10859 mostly by Opus~5.5, with some Opus~5 calls.
Every model answered the same tree for every paper.
In one tree (2609.16164) three sibling groups have weights summing to 1.15--1.25 rather than one; node scores $s(n)$, including $\Rroot$, use these weights as built, while $\Rfull$ and $R(F)$ rescale each group to sum to one (Section~\ref{sec:metrics}).
Weighting atomic steps by importance raises every model's whole-paper score relative to an unweighted average (by about 0.04 on average) and leaves the ranking of models unchanged.
Table~\ref{tab:trees} lists the trees; Table~\ref{tab:perpaper-root} and Table~\ref{tab:perpaper-leaf} give the whole-paper and step scores of every model on every paper.
Individual papers mostly agree with the overall ranking: a paper's ranking of the models by whole-paper score correlates with the ranking from the other 39 papers at 0.82 on average (Spearman, $[0.75, 0.88]$).

\begin{table}[!htbp]
  \caption{\textbf{The 40 trees.} One lineage per leaf, so lineages equal leaves.}
  \label{tab:trees}
  \centering
  \small
  \resizebox{\ifdim\width>\linewidth\linewidth\else\width\fi}{!}{%
  \input{tables/trees}}
\end{table}

\begin{table}[!htbp]
  \caption{\textbf{Whole-paper (root) score per paper and model.}}
  \label{tab:perpaper-root}
  \centering\scriptsize
  \resizebox{\linewidth}{!}{\input{tables/perpaper_root}}
\end{table}

\begin{table}[!htbp]
  \caption{\textbf{Atomic-step (leaf) score per paper and model.}}
  \label{tab:perpaper-leaf}
  \centering\scriptsize
  \resizebox{\linewidth}{!}{\input{tables/perpaper_leaf}}
\end{table}

\begin{figure}[!htbp]
  \centering
  \includegraphics[width=\linewidth]{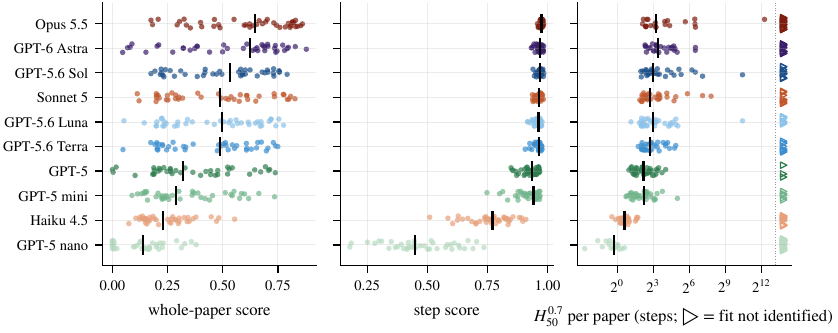}
  \caption{\textbf{Per-paper spread.} Weighted whole-paper score, weighted step score and per-paper thresholded horizon $H^{0.7}_{50}$ for every model; one dot per paper. Black ticks mark medians across all 40 papers in the left and middle panels and across papers with a finite fit only in the right panel; open triangles at the right edge mark papers whose per-paper fit is not identified (all successes or separation). The right panel's axis spans every finite per-paper fit, from 0.15 steps (GPT-5 nano on 2609.07496) to about 4,900 steps (Opus~5.5 on 2609.16164); a dotted line separates them from the not-identified fits.}
  \label{fig:perpaper}
\end{figure}

\section{Measurement 1: research horizon details}
\label{app:horizon}
\subsection{The research horizon $\Hfifty$}
\begin{figure}[!htbp]
  \centering
  \includegraphics[width=\linewidth]{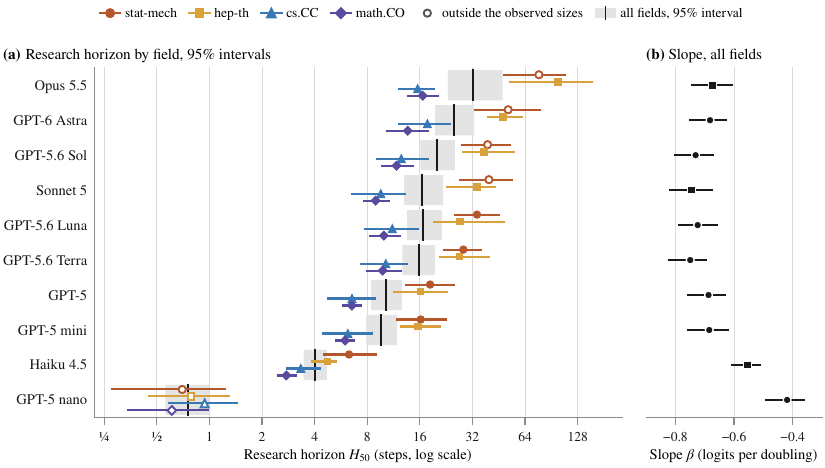}
  \caption{\textbf{Research horizon by model and field.} (a)~Horizon $\Hfifty$ fitted in each field (ten papers each), with 95\% paper-bootstrap intervals; the black tick and gray band show the horizon over all fields and its interval. Hollow markers lie outside the problem sizes observed in that field (largest problem: 38, 130, 67 and 63 steps) and are extrapolations. For every capable model (the eight above Haiku~4.5), the intervals of both physics fields lie above those of both proof fields (including the extrapolated ones), and the two fields of each pair overlap. (b)~Slope $\beta$ (logits per doubling) with 95\% intervals (squares: Claude; circles: OpenAI); the eight capable models lie between $-0.67$ and $-0.75$.}
  \label{fig:horizon-fields}
\end{figure}

\paragraph{The main fit.}
The main text fits a fractional logistic curve, $\mathbb{E}[s(n)] = \sigma(\alpha + \beta \log_2 |\mathcal{L}(n)|)$, directly to the continuous node scores in $[0, 1]$ by quasi-binomial likelihood, weighting each node equally with no clipping or pass/fail threshold, and defines $\Hfifty$ as the size where the fitted expected score reaches one half.
Intervals resample papers with replacement (1,000 draws for the horizons, 2,000 paired draws for the release doubling times; each field fit resamples that field's ten papers).
Table~\ref{tab:horizon-fields} and Figure~\ref{fig:horizon-fields} give every model's horizon and slope, overall and by field.
The slopes of the eight capable models lie between $-0.67$ and $-0.75$ logits per doubling of problem size, which is why dividing problem size by each model's horizon collapses their curves onto one common curve (Figure~\ref{fig:size}d).
Across size bins, the root-mean-square distance of their mean scores from a single logistic curve falls from 0.077 unrescaled to 0.043 after rescaling, and from 0.140 to 0.066 when each model is also separated by field.
The eight capable models' slopes are similar but not identical; a clipped-logit regression with paper fixed effects resolves differences of about 0.1 logits per doubling (Appendix~\ref{app:anatomy}), so the collapse is approximate.

\paragraph{Release trend and its dependence on GPT-5.}
Across the three most recent leading releases (GPT-5.6 Sol, GPT-6 Astra and Opus~5.5, released between 9 July and 22 September 2026), this horizon doubles every 3.9 months ($[2.8, 5.5]$), the trend reported in the main text; their horizons are 20.1, 25.2 and 32.2 steps.
These releases span only eleven weeks.
Adding GPT-5 (released in August 2025, horizon 10.2 steps) gives 9.2 months ($[8.0, 10.6]$) over 13.5 months, and leaving out any one of the other three releases from that four-release fit gives 8.9--10.4.
The pace is therefore not uniform: the two-point doubling time is 11.4 months from GPT-5 to GPT-5.6 Sol ($[9.9, 13.6]$) and 5.6 months from GPT-5.6 Sol to GPT-6 Astra ($[3.9, 9.7]$).
With so few releases, either number describes the releases we measured rather than a law; the faster recent pace may not persist.
The mid tier (GPT-5 mini, Sonnet~5 and GPT-5.6 Terra) gives 14.6 months ($[12.5, 17.4]$).

\paragraph{Robustness of $\Hfifty$.}
Removing the complete trees of the three misstated root problems, or of all four disputed papers (Appendix~\ref{app:disputed}), lowers Opus~5.5's horizon from 32.2 to 29.8 and 29.5 steps and changes every other capable model by less than one step, so Opus~5.5 stays first and the ranking of the others is nearly unchanged.
Weighting papers equally instead of weighting nodes equally gives 27.6 steps for Opus~5.5.
With GPT-5, the doubling time is 9.3 and 9.2 months under these exclusions and 9.6 months with equal paper weights.
The leading releases are the top tier of each lab; taking instead every release that raised the best horizon so far adds Sonnet~5 and gives 9.5 months with GPT-5 ($[8.3, 10.9]$).
In every one of these variants, the fit without GPT-5 gives 3.4--4.6 months, so the two estimates differ because of the gap between GPT-5 and the 2026 releases, not because of any one paper or weighting; the paper-bootstrap intervals do not include uncertainty from the choice of releases.

\paragraph{Field horizons and the range of the data.}
The largest problems per field have 38 (statistical mechanics), 130 (high-energy theory), 67 (complexity) and 63 (combinatorics) steps.
In statistical mechanics the fitted crossing lies beyond 38 steps for Opus~5.5, GPT-6 Astra, GPT-5.6 Sol and Sonnet~5 (39 to 77 steps), and GPT-5 nano's crossings lie below one step in all four fields; these values are extrapolations of the fitted curve and are marked in Figure~\ref{fig:size}c, Figure~\ref{fig:horizon-fields} and Table~\ref{tab:horizon-fields}.
All other field horizons lie within the observed range.
For every capable model, the intervals of both physics fields lie above those of both proof fields (including the four extrapolated statistical-mechanics horizons), while the two fields within each pair overlap.

\paragraph{Calibration of the fitted curve.}
Against binned means, the fitted curve is within 0.09 of the data up to 31 steps for every capable model but underestimates the mean score above 32 steps by 0.13 to 0.18: the decline flattens at the largest sizes (Appendix~\ref{app:anatomy}), so horizons that lie beyond the data are uncertain in both directions.

\begin{table}[!htbp]
  \caption{\textbf{Research horizon by model and field} (fitted expected score $= 0.5$; steps; 95\% paper-bootstrap intervals). Field fits use ten papers each; $^{*}$ marks crossings outside the range of problem sizes observed in that field (largest problem: 38, 130, 67 and 63 steps), which are extrapolations.}
  \label{tab:horizon-fields}
  \centering\small
  \resizebox{\linewidth}{!}{\input{tables/horizon_fields}}
\end{table}

\subsection{Thresholded variant $H^{\tau}_{50}$}
\begin{figure}[!htbp]
  \centering
  \includegraphics[width=\linewidth]{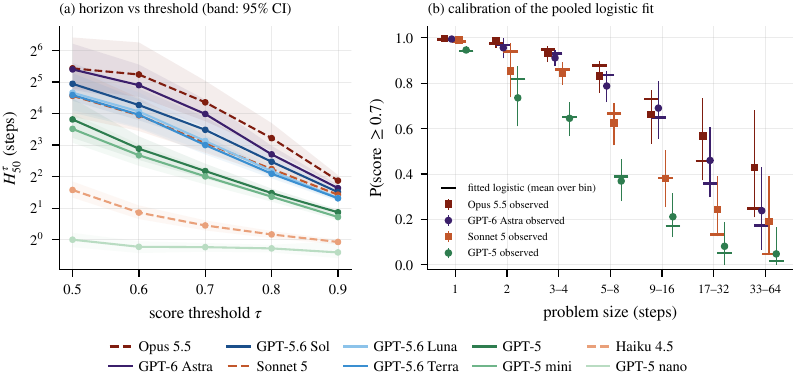}
  \caption{\textbf{Thresholded horizon.} (a)~$H^{\tau}_{50}$ against the success threshold $\tau$ (pooled fit; bands are 95\% paper-bootstrap intervals). (b)~Calibration of the pooled logistic fit at $\tau = 0.7$ for four models across the seven size bins up to 64 steps: observed success rate per size bin with 95\% paper-bootstrap interval (markers) against the mean fitted probability over the nodes in the bin (dashes).}
  \label{fig:horizon-app}
\end{figure}

For comparison with time horizons we also fit the probability of success, $\Pr[s(n) \ge \tau] = \sigma(\alpha' + \beta' \log_2 |\mathcal{L}(n)|)$, whose one-half crossing we write $H^{\tau}_{50}$.
At $\tau = 0.7$ ($H^{0.7}_{50}$) it gives horizons about 0.4 to 0.6 times as long as $\Hfifty$ for the capable models (0.42 for GPT-5 mini to 0.63 for Opus~5.5 and GPT-6 Astra) and ranks the models in the same order.
The per-paper, calibration, granularity and disputed-paper analyses in this subsection were computed for this variant; the granularity check on whole-paper scores does not depend on how the horizon is defined.
These analyses fit a pooled logistic curve for whether $s(n) \ge \tau$ against $\log_2$ problem size across all 2,065 nodes of the 40 papers, using 2,000 paired paper-bootstrap draws (the same resampled paper sets for every model, threshold and trend, so that ratios and doubling times stay paired).
Figure~\ref{fig:horizon-app} shows how $H^{\tau}_{50}$ moves with the threshold and how well the logistic describes the data.

\paragraph{Thresholded variant: choice of threshold.}
$H^{\tau}_{50}$ falls with $\tau$ for every model (Opus~5.5: 43, 38, 20, 9.3 and 3.7 steps at $\tau = 0.5, \dots, 0.9$; GPT-5 nano: 1.0 to 0.76).
The model ranking barely changes: Kendall rank correlation $\tau_b$ against the $\tau = 0.7$ ranking is 0.96 at each of the other thresholds, with a single reversal each among the closely spaced middle models, and Opus~5.5 $>$ GPT-6 Astra $>$ GPT-5.6 Sol at every threshold.
The threshold-free $\Hfifty$ of the main text gives the same ordering (Kendall $\tau_b = 1.00$, $[0.91, 1.00]$; no reversals).
Horizons set at each model's own midpoint between $\Rfull$ and $\Rroot$ grade each model against its own scale rather than a common bar: under them GPT-6 Astra draws level with Opus~5.5 (10.1 against 10.4 steps for the binary midpoint fit, 8.4 against 8.4 for the continuous one) and the leading-release trend stretches to 17--26 months per doubling, so we do not use model-specific thresholds.

\paragraph{Calibration.}
The logistic is a coarse summary of a curve that bends slightly, most visibly for Opus~5.5, the only model that fails a Holm-corrected paper-bootstrap calibration test (Holm $p = 0.03$; every other model $p > 0.12$).
A quadratic term in log size improves held-out (leave-one-paper-out) deviance for Opus~5.5 ($-19.7$, CI $[-36.3, -1.4]$) and not decisively for any other model.
Among the seven tested size bins (up to 64 steps), the largest gap is at 33--64 steps, where Opus~5.5 succeeds on 0.43 of nodes ($[0.21, 0.68]$, 21 nodes in 18 papers) against a fitted 0.25.
Compared with tree depth and subtree height, $\log_2$ of the number of steps has the lowest AIC for 7 of 10 models (subtree height is marginally lower, by 4--8 units, for GPT-5 mini, GPT-5 nano and Haiku~4.5).
Adding paper fixed effects moves $H^{0.7}_{50}$ of Opus~5.5 from 20.5 to 19.5 steps.

\paragraph{Per-paper fits.}
Fitting a logistic curve to each paper separately leaves no finite horizon for the strongest models on many of the 40 papers: Opus~5.5 passes every node on 11 papers and has a separated or non-decreasing pattern on 8 more (19 papers), and GPT-6 Astra has 6 all-success and 8 separated papers (14 papers).
Over the 21 papers with a finite fit, Opus~5.5's median $H^{0.7}_{50}$ is 9.1 steps ($[5.8, 18.0]$).
We therefore use the pooled fit throughout and give the per-paper values, with the papers whose fit is degenerate, in Figure~\ref{fig:perpaper}.

\paragraph{Granularity.}
A step is the builder's unit, and papers were cut into 9 to 130 steps.
We detect no association between whole-paper scores and the number of steps (Spearman between $-0.24$ and $+0.25$, all $p > 0.12$; $|\rho| \le 0.12$ for Opus~5.5, GPT-5.6 Sol and Sonnet~5, and $\rho = -0.24$ for GPT-6 Astra).
Among finite fits, horizons correlate with tree size only for Opus~5.5 ($\rho = 0.73$, $p < 0.001$, 21 papers).
This comparison is affected by which papers have finite fits: the other 19 papers, 11 of them passed at every node, have smaller trees (median 26 against 36 steps).
Paper fixed effects or equal paper weights change each model's $H^{0.7}_{50}$ by at most 21\% (Opus~5.5: 20.5, 19.5, 16.1 steps) and leave the ordering of all ten models unchanged.
Because a step is the builder's unit, horizons compare models on a common set of trees, not across differently built trees; their absolute scale is relative to this builder, and converting it to human working time would require timing experts on a sample of nodes.

\paragraph{Doubling time of the thresholded horizon.}
The three most recent leading releases (GPT-5.6 Sol, GPT-6 Astra and Opus~5.5) give 3.0 months per doubling of $H^{0.7}_{50}$ ($[2.0, 4.7]$); adding GPT-5 gives 6.8 months ($[5.7, 8.4]$, $R^2 = 0.95$).
The three OpenAI leading releases alone give 7.5 months ($[6.4, 9.1]$), and the mid tier (GPT-5 mini, Sonnet~5 and GPT-5.6 Terra) gives 10.6 months ($[9.0, 13.1]$).
Across thresholds 0.5--0.9 the three-release estimate is 4.8, 2.6, 3.0, 3.8 and 7.7 months, and the four-release estimate 8.4, 6.3, 6.8, 9.1 and 15.1 months.
For the four-release fit, leaving out any one paper gives 6.6--7.1 months; leaving out GPT-5 gives 3.0 months and leaving out any other release gives 6.6--7.5.
Weighting papers equally in the fit gives 7.5 months, and excluding the two papers with earlier-builder trees gives 7.1.
Two-point successions (GPT-5 to GPT-5.6 Sol 8.5 months, GPT-5.6 Sol to GPT-6 Astra 3.7 with CI $[2.3, 8.6]$) show that the trend is not uniform within the series.
All intervals condition on the chosen releases, trees, judge and logistic form; they do not describe a population of models.

\paragraph{Disputed-paper sensitivity.}
For the thresholded horizon $H^{0.7}_{50}$, with the same four leading releases, we remove the complete trees of the audited papers (Appendix~\ref{app:disputed}); the same check for $\Hfifty$ is reported above.
With 2,000 paired paper-bootstrap draws per cohort, excluding the three misstated roots' papers gives a doubling time of 6.87 months ($[5.73,8.25]$); excluding all four disputed papers gives 6.90 ($[5.76,8.36]$).
On the latter subset, Opus~5.5's horizon is 2.26 times Sonnet~5's ($[1.75,3.08]$) but only 1.17 times GPT-6 Astra's ($[0.87,1.63]$).
The selected-release trend and the separation from Sonnet~5 persist under these exclusions; an Opus--Astra horizon difference is not resolved.
Removing complete trees also changes the size and field mixture, so this is a post-hoc diagnostic rather than a corrected horizon estimate or validation of the remaining problems.

\section{Measurement 2: decomposition curve details}
\label{app:decompfeat}
\begin{figure}[!htbp]
  \centering
  \includegraphics[width=\linewidth]{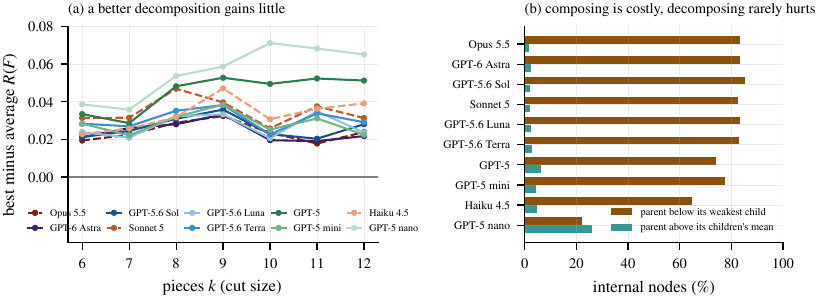}
  \caption{\textbf{Two further decomposition features.} (a)~Highest-scoring valid cut of $k$ pieces within the tree minus the mean deepest-first cut of the same size ($R(F)$), averaged over papers (cut sizes 6--12, each reached on at least 20 of the 40 papers). (b)~Share of internal nodes scoring below their weakest child (brown) and above the weighted mean of their children (teal).}
  \label{fig:decomp-app}
\end{figure}

Figure~\ref{fig:decomp-app} shows two properties of the decomposition curves that the main text states briefly.
(a)~For each cut size $k$ from 6 to 12, we use dynamic programming to find the highest-scoring valid cut of $k$ pieces within the tree and compare it with the average cut of the same size along the deepest-first collapse: the best cut gains only 0.02--0.07 in $R(F)$, so the deepest-first order is close to the best $k$-piece cut of the tree and the curves do not depend much on how the tree is collapsed.
(b)~Composing is costly and decomposing rarely hurts: 83--85\% of the six strongest models' parents score below their weakest child, and only 2--3\% score above the weighted mean of their children (GPT-5: 6\%; GPT-5 nano, whose leaves often fail: 26\%).
The per-level shares behind Figure~\ref{fig:decomp}e and the per-paper deficits are released with the analysis outputs.

\paragraph{The decomposition deficit.}
$D$ is one minus the integral of the decomposition curve over the fraction decomposed $x \in [0, 1]$, computed by the trapezoid rule on a 41-point grid after averaging ten deepest-first orders.
It is computed per paper and averaged over papers, giving the area above the curve in Figure~\ref{fig:decomp}a.
It needs no success threshold and is finite for every model.
We compared it with the number of pieces needed to reach a paper-level score $\tau$ (Table~\ref{tab:decomp-choice}).
The pieces needed are intuitive: at $\tau = 0.8$, Opus~5.5 needs about six pieces on a typical paper, GPT-6 Astra and GPT-5.6 Sol eight to nine, Sonnet~5, GPT-5.6 Luna and GPT-5.6 Terra nine to eleven, and GPT-5 and GPT-5 mini thirteen to fourteen, while Haiku~4.5 reaches 0.8 on only 13 of the 40 papers and GPT-5 nano on none.
But the medians move in integer-like jumps, the release trend changes with $\tau$ (halving times from 5.5 to 27.8 months), and for every threshold it moves by a factor of two or more when one release is dropped (at $\tau = 0.7$ the trend vanishes without GPT-5).
Pieces read off a fitted logistic give tighter trends, but they depend on the chosen $\tau$ and on the logistic form, and for the weakest models on extrapolation far beyond the tree.
$D$ needs neither a threshold nor a functional form, is a direct average of the measured curve, is finite for every model and gives a stable trend, so it is the summary we use.
By field, the six strongest models have $D = 0.10$ in statistical mechanics, 0.12 in high-energy theory and 0.19 in both combinatorics and complexity.

\paragraph{Deficit over time.}
Over the three most recent leading releases (GPT-5.6 Sol, GPT-6 Astra, Opus~5.5), a least-squares fit of $\log_2 D$ on release month gives a halving time of 8.3 months (95\% paper-bootstrap interval $[7.1, 9.8]$, 2,000 draws, all with a negative slope), the trend reported in the main text.
Adding GPT-5 gives 14.2 months ($[12.8, 15.8]$, $R^2 = 0.97$, on the same draws), and leaving out instead one of the other three releases from that four-release fit gives 13.7 to 15.5 months: the same dependence on the earliest release as the horizon trend.

\input{tables/decomp_choice}

\paragraph{Half-gap size and merge order.}
An earlier summary of the decomposition curve is $\nhalf$, the largest cut whose score is at or below the midpoint of $\Rfull$ and $\Rroot$.
Across papers its median is 5--6 nodes for the six strongest models (16--20\% of a tree's leaves) and 7--9.5 for GPT-5, GPT-5 mini, Haiku~4.5 and GPT-5 nano (20--32\%); Table~\ref{tab:anatomy} gives paper-bootstrap intervals for the medians.
Collapsing sibling groups in a fully random order instead of deepest-first changes the median by at most one node for every model (largest shifts: Haiku~4.5 from 9 to 10, GPT-5 nano from 9.5 to 10.5), so the curves are robust to merge order in the aggregate even though individual papers move by several nodes.
We ran this merge-order check on $\nhalf$ and have not repeated it for $D$.

\section{Fields}
\label{app:fields}
\begin{figure}[!htbp]
  \centering
  \includegraphics[width=\linewidth]{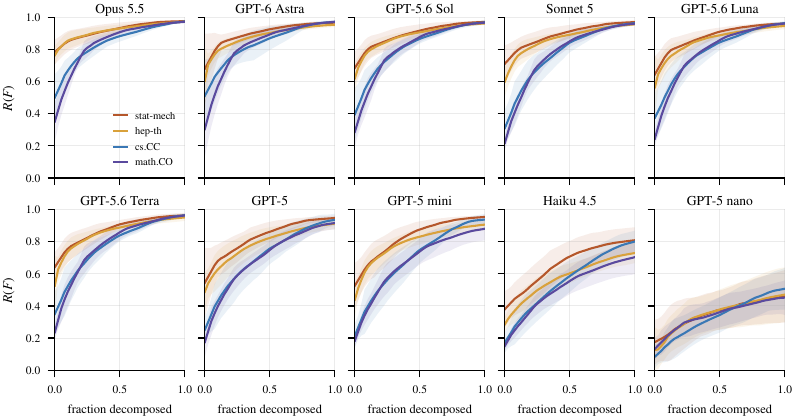}
  \caption{\textbf{Decomposition curves by field and model.} Mean paper-level score $R(F)$ from the whole paper ($x=0$) to isolated atomic steps ($x=1$); each field averages ten papers, and shaded bands show $\pm 1$ standard deviation across papers (clipped to $[0, 1]$).}
  \label{fig:category}
\end{figure}

Table~\ref{tab:category-root} gives the whole-paper score of every model in every field, and Figure~\ref{fig:category} gives the decomposition curves of every model by field.
With ten papers per field, we test for field effects on decomposition-curve features averaged over the six strongest models (Opus~5.5, GPT-6 Astra, GPT-5.6 Sol, Sonnet~5, GPT-5.6 Terra and GPT-5.6 Luna) using permutation $F$-tests over the field labels (5,000 permutations, with $+1$ added to numerator and denominator).
The field explains 70\% of the between-paper variance in whole-paper score ($F = 28.6$, $p < 0.001$; an in-sample association without an interval) and 72\% of the variance in the composition gap ($p < 0.001$).
These two tests are strongly dependent because step scores are 0.96--0.97 in every field, so the spread across fields is one fortieth of the spread at the root (0.01 against 0.42).
Grouping into physics (\texttt{stat-mech}, \texttt{hep-th}) and proof fields (\texttt{cs.CC}, \texttt{math.CO}) gives whole-paper scores of 0.65 against 0.34 (Mann--Whitney $p < 10^{-5}$).
The two physics fields are not separated: \texttt{stat-mech} and \texttt{hep-th} differ by 0.08 (Hedges $g = 0.65$, Welch $p = 0.15$), an effect estimate rather than evidence of equivalence.
Between the two proof fields, \texttt{cs.CC} papers score 0.13 higher than \texttt{math.CO} papers ($g = 1.2$, Welch $p = 0.02$, uncorrected).
Level-free shape features (the area under the decomposition curve after rescaling it from $[\Rroot, \Rfull]$ to $[0, 1]$, and the fraction of the tree that must be decomposed to close half the gap) are not resolved by field with this sample ($p = 0.15$ and $p = 0.15$).
No pairwise shape difference is nominally significant; the largest is a smaller rescaled area for \texttt{cs.CC} than for \texttt{math.CO} papers ($g = -0.9$, $p = 0.054$, uncorrected, $n = 10$ per field).
As an exploratory check, a leave-one-paper-out nearest-centroid classifier (assigning each held-out paper to the field with the closest mean curve) recovers the field from a paper's full decomposition curve 55\% of the time (chance 25\%, permutation $p < 0.001$, permuting whole-paper labels and refitting each time) and physics versus proof 82.5\% of the time ($p < 0.001$).
From the rescaled shape alone it recovers the four fields 42.5\% of the time ($p = 0.02$), a weak signal that the two scalar shape features do not resolve, and physics versus proof not at all (52.5\%, $p = 0.54$).

\begin{table}[!htbp]
  \centering\small
  \caption{\textbf{Whole-paper scores by field.} Each cell averages the importance-weighted root score over the same ten papers.}
  \label{tab:category-root}
  \input{tables/category_root}
\end{table}

\section{Where the lost score goes: details}
\label{app:anatomy}
\begin{figure}[!htbp]
  \centering
  \includegraphics[width=0.55\linewidth]{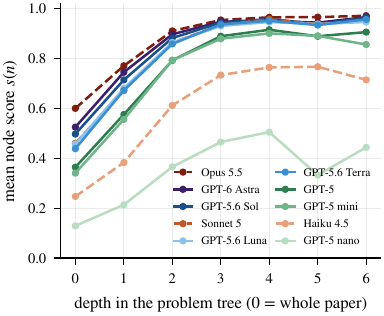}
  \caption{\textbf{Score by depth.} Mean weighted node score $s(n)$ at each depth (0 = the whole paper), averaged within and then over papers; depth-0 points are the whole-paper scores of Table~\ref{tab:ladder}. The six strongest models score 0.86--0.91 at depth two and 0.93--0.95 at depth three; depths 4, 5 and 6 occur in 36, 16 and 7 papers only, so the profile mixes papers as well as granularities.}
  \label{fig:depth}
\end{figure}

Figure~\ref{fig:depth} shows the mean node score at each depth of the tree.
This section gives the analyses behind Figure~\ref{fig:anatomy}; Table~\ref{tab:anatomy} summarizes them by model.
Intervals resample papers (2,000 draws); the size regressions include paper fixed effects (one intercept per paper).

\paragraph{Score and size.}
For every model the logit of the node score (clipped to $[0.02, 0.98]$) has a negative linear association with $\log_2$ size (slopes $-0.48$ to $-0.87$ per doubling, every interval below zero), and a positive quadratic term captures flattening at large sizes; the quadratic improves leave-one-paper-out error for all 10 models.
The slope is not universal: Sonnet~5 loses 0.12 logits per doubling more than Opus~5.5 ($[0.10, 0.15]$).
With 39 nodes of 16--32 steps and 24 above 32, we measure the flattening but cannot determine its asymptote.

\paragraph{Composition tax.}
The composition tax of a parent node, $\mathrm{logit}\, s(\mathrm{parent}) - \mathrm{mean}_{\mathrm{children}}\, \mathrm{logit}\, s(\mathrm{child})$, measures how much its logit score falls below the average of its direct children; it is $-1.3$ to $-1.7$ logits for the eight capable models and shows no clear depth trend (Opus~5.5: $-1.03$ at the root, $-1.3$ to $-1.4$ at depths 1--4 and $-1.1$ at the sparse depth 5, 22 parents in 7 papers).
For Opus~5.5, 83\% of parents ($[80, 86]$) score below their weakest child; the mean of the children's scores is associated with the parent slightly more strongly than the minimum in-sample ($R^2$ 0.53 vs.\ 0.47), so the data do not single out a weakest-link mechanism.
GPT-5 nano is the exception (22\% of parents below the weakest child): when the leaves themselves fail, there is little left to lose in composition.

\paragraph{Nesting.}
With success defined as $s(n) \ge 0.7$, the models are nearly nested, meaning stronger models pass almost every problem that weaker models pass: Opus~5.5 succeeds on 99.4\% of the nodes Sonnet~5 succeeds on ($[99.0, 99.8]$), and nodes that only Sonnet~5 solves make up 0.5\% of all nodes ($[0.2, 0.9]$).
Across all 45 model pairs the weaker-only share is at most 5.1\% (Haiku~4.5 vs.\ GPT-5 nano, the two weakest models; 4.8\% for GPT-5 vs.\ GPT-5 mini, whose whole-paper scores differ by 0.02).
Node-level Spearman correlations between models are 0.25--0.81 over all nodes but only 0.16--0.48 over leaves, where ceiling effects dominate; the shared size gradient inflates the pooled correlations, so this is nesting of success, not evidence of a one-dimensional difficulty scale.

\paragraph{Where newer models improve.}
Conditioning on the nodes an earlier release fails, the fraction its successor fixes falls with node size.
GPT-5 to GPT-5.6 Sol fixes 96\% of failed leaves and 13\% of failed nodes above 32 steps ($[0, 29]$); Haiku~4.5 to Sonnet~5 fixes 98\% and 17\%; Sonnet~5 to Opus~5.5 fixes 92\% and 30\% ($[9, 54]$); and GPT-5 nano to GPT-5.6 Luna, the second pair in Figure~\ref{fig:anatomy}c, fixes 98\% and 13\% ($[0, 29]$).
Comparing atomic steps against large nodes (16 or more steps), the difference in fixing rate is 54--87 percentage points across the other five release pairs (including GPT-5 mini to GPT-5.6 Terra).
GPT-5.6 Sol to GPT-6 Astra points the same way (47 percentage points, $[1, 85]$) but rests on little leaf support: Sol fails only six leaves, of which Astra fixes four, and Astra fixes one of twenty failed nodes above 32 steps.

\paragraph{Composition versus steps.}
For each model the whole-paper deficit against Opus~5.5 splits exactly, paper by paper, into an atomic-step deficit ($\Rfull$ difference) and an extra composition gap.
Composition accounts for 89--94\% of the deficit of GPT-6 Astra, GPT-5.6 Sol, Sonnet~5, GPT-5.6 Terra and GPT-5.6 Luna (for example, Sonnet~5: 14.0 points, $[10.8, 17.2]$, of which 1.1 is atomic, $[0.8, 1.4]$, and 12.9 is composition, $[9.7, 16.1]$; Astra: 0.8 $[0.4, 1.2]$ and 6.8 $[1.4, 12.6]$; Sol: 0.7 $[0.4, 0.9]$ and 9.6 $[6.9, 12.5]$).
It accounts for about 80\% of the deficit for GPT-5 and GPT-5 mini, 40\% for Haiku~4.5, and none for GPT-5 nano: nano's 47.1-point deficit is atomic (50 points; extra composition gap $-3.1$, $[-11.2, +4.5]$).
Reading the same thing off depth instead of the endpoints gives the same picture: Sonnet~5 trails Opus~5.5 by 12.3 points at depths 0--1 and by 2.3 points at depths $\ge 3$.

\paragraph{Answer length.}
A whole-paper answer is graded against far more reference text than a single step (the median root answer is 0.1 to 0.3 times as long as the reference text beneath the root for the capable models), so a fixed-length answer spread over more references could produce the fall of score with size on its own.
If a model's odds of covering a reference were inversely proportional to the number of references, the logit slope per doubling would be $-\ln 2 \approx -0.69$, close to the fitted slopes.
The saved answers do not support this reading.
Models write longer answers for larger problems (length grows as size to the power 0.17 to 0.33 for the eight capable models; Opus~5.5 goes from a median of 9.1k characters on single steps to 33k above 32 steps).
When we regress the logit of the node score on $\log_2$ size and $\log_2$ answer length with paper fixed effects, a fixed-length dilution would give a length coefficient near $+0.69$.
For the strong models the length coefficient is instead small and mostly negative ($-0.35$ to $-0.12$, and $+0.11$ for Sonnet~5 with an interval including zero), and adding length changes the size coefficient by at most 0.14 (Opus~5.5: $-0.70$ to $-0.65$).
GPT-5 mini's coefficient is $-0.54$; only GPT-5 and GPT-5 nano show a large positive one ($+0.55$, $+0.72$), because their failed answers are short.
These fits pool all nodes, two thirds of which are leaves; restricted to internal nodes, the length coefficient is positive for several OpenAI models, in line with Appendix~\ref{app:behaviour}.
This argues against answer length as the main explanation within the answers we have, but it does not test whether a model given an explicit, larger output budget for a whole paper would close the gap; the controlled comparison of Appendix~\ref{app:c4} tests that at matched length on four papers.

\paragraph{Leaf difficulty is local.}
Partitioning the variance of atomic-step scores sequentially by field, paper, top-level branch, sibling group and residual attributes 20\% ($[16, 25]$) of within-model variation to field, paper and branch together, and 80\% to sibling groups and individual steps: in this in-sample partition, which step a model misses is mostly local.

\begin{table}[!htbp]
  \caption{\textbf{Anatomy of the composition gap by model.} Slope of the node score against size (fixed-effects logit regression on $\log_2$ size), mean composition tax, share of parents scoring below their weakest child, median $\nhalf$ over papers on the decomposition curves (deepest-first orders; unit: nodes of the cut) and its median fraction of the tree's $N$ atomic steps, with 95\% paper-bootstrap intervals for the first four columns.}
  \label{tab:anatomy}
  \centering\small
  \resizebox{\linewidth}{!}{\input{tables/anatomy}}
\end{table}

\paragraph{What the judge rationales report.}
From the 31,747 eligible low-scoring ($< 0.8$) judgments of a proper ancestor against one of its leaves (excluding recorded model failures and answers under 500 characters), we drew 600 by stratified random sampling over model, depth of the judged node and field, plus 100 high-score controls.
One LLM reader labeled each judge rationale with a primary cause (and an optional secondary cause) from a codebook fixed before sampling, and inspected the answer and leaf solution for 66 pairs, including every proposed alternative route and judge error and a random audit of 20 otherwise clear cases.
With sampling weights and paper-cluster bootstrap intervals (5,000 draws, stratified by field), the primary causes of the low scores are an omitted derivation of a stated result (45\%, $[40, 50]$), a scope mismatch (26\%, $[22, 30]$), an omitted result (13\%, $[10, 17]$), a wrong result or invalid step (8\%, $[6, 10]$), a contradiction of the leaf (2\%) and a supported alternative route (6\%).
Cases with no identified asserted error make up 89.7\% ($[87.2, 92.4]$) of the low-scoring judgments and 89.1\% ($[86.2, 92.3]$) of the lost score; explicit errors, as either primary or secondary cause, account for 10.8\% ($[7.5, 13.7]$) of the lost score, and no case was left unresolved.
The error share of lost score is 10.1\% at the root and 22.8\% at depths of three or more, a difference of $+12.7$ points ($[+2.8, +19.7]$) that is confounded with node size; at depths of three or more the remaining 1.1\% of the lost score falls on three judgments in which inspection found no substantive deficit.
Supported alternative-route penalties occur in 6.4\% ($[3.0, 10.6]$) of low-scoring root judgments; this is the incidence of the route-coverage penalty, not the size of a score correction.
The 66 inspections found no judge misreading; because inspection targeted flagged cases, this does not show that the judge never misreads an answer.
The shares depend on the reader: an earlier labeling of a separate 700-case sample from the first 20 papers, by a different session of the same LLM, found errors in 16.6\% of the lost score.
A re-labeling of 120 of those cases agreed with the earlier session on the primary cause in 66\% (Cohen's $\kappa = 0.57$) and on error versus no error in 90\% ($\kappa = 0.52$), identifying errors less often (10\% against 16\% of those low scores).
The qualitative result, that most lost score carries no identified error, holds under both readings.
All labels come from an LLM reader without human adjudication, describe the judge's diagnosis rather than independent correctness, and do not show that an omission reflects an inability to compose; the intervals cover sampling of papers, not labeling uncertainty.

\input{sections/decomposition_control_appendix}

\section{Model behavior and failures}
\label{app:behaviour}\label{app:failures}
All models received the same instructions and the same Python tool, with one exception: one Sonnet~5 answer (node 0 of 2609.20724, a depth-1 node) comes from a run at medium reasoning effort whose prompt also asked the model to keep the thinking of each response short and to write the answer in steps (see Failures and retries below).
Table~\ref{tab:behaviour} shows how the models used the tool.
Claude models ran Python one to three times per problem on average, while the newer OpenAI models rarely used it and reasoned internally instead.
The same ``high'' reasoning setting meant about 1.0--4.3k median reasoning tokens per problem for the GPT-5.6 and GPT-6 models, against 12--14k for GPT-5 and GPT-5 mini.
\paragraph{Answer length.}
Longer answers are not simply better.
After controlling for paper, depth and node size, the partial correlation between answer length and score is 0.78 for GPT-5 nano over all its answers, but $-0.02$ ($[-0.11, +0.06]$) once its short and failed answers are excluded.
On internal nodes, the partial correlation is 0.00 ($[-0.12, +0.12]$) for Opus~5.5, and only GPT-6 Astra (0.39, $[0.21, 0.51]$), GPT-5.6 Luna (0.29, $[0.21, 0.36]$) and GPT-5 (0.31, $[0.16, 0.44]$) show a positive association.
These internal-node associations differ from the all-node fits of Appendix~\ref{app:anatomy}, in which leaves dominate and the length coefficient of the strong models is negative or near zero.
Across the 280 OpenAI whole-paper answers, reasoning-token count has a partial correlation of 0.06 ($[-0.09, +0.21]$) with the whole-paper score.
Because models may spend more tokens on harder problems and scores are capped at one, these correlations are observational; we ran no randomized effort comparison.

\paragraph{Failures and retries.}
Answers that were short, corrupted by the harness's shell commands, or lost to an infrastructure failure received one retry, and the affected lineages were re-judged.
On the second 20 papers the Codex harness also automatically re-solved any answer written in a turn that then failed on a rate or plan limit; 25 GPT-5 nano answers and one GPT-5 answer that were still technical failures after the retry were re-solved again (the nano ones a second time to restore the high reasoning-effort setting).
Answers that hit the output-length cap were not retried on the first 20 papers.
On the second 20 papers, Sonnet~5's output-cap failures (six nodes on two papers) were retried until answered; one of them (2609.20724, node 0) comes from a separate run at medium reasoning effort with a hint to keep thinking turns short, after 15 attempts filled the 128k output cap (under the first-20 rule it would have been kept as an output-cap failure).
The two harnesses detected short answers slightly differently (OpenAI: under 2,000 characters; Claude: at most 2,000 bytes without an explicit no-answer marker).
In total 1,434 OpenAI-model nodes were retried: 718 on the first 20 papers (five of them twice by accident) and 716 on the second 20 (where 25 GPT-5 nano nodes were re-solved twice more, after a technical failure and to restore the high reasoning-effort setting).
Three Opus~5.5 nodes, each an interrupted file edit, were retried successfully (leaving no final Opus~5.5 failures), while Sonnet~5 kept three output-cap failures, all on the first 20 papers.
Sonnet~5 and Haiku~4.5 had 26 and 120 nodes re-solved, almost all because two solver processes had run on the same paper at once and written to the same answer files; the rest were interrupted file edits.
GPT-5 kept 40 nodes (1.9\%) with answers under 2,000 characters, 37 of them on the first 20 papers and mostly shell-test text (the second 20 were solved after the harness fix; some may be legitimate short answers).
On the remaining nodes GPT-5 scores 0.02 higher than GPT-5 mini.
GPT-5 nano has no answer or a flagged short or corrupted answer on 49\% of its nodes.
On two nodes the problem file was overwritten during GPT-5 nano's own first attempt (emptied on one, replaced by two lines of tool-output text on the other), so its retries had no real prompt to answer (both score 0; every other problem file is byte-identical across models).
We keep the judged scores rather than forcing failures to zero, since short or partial answers can earn some credit.
Twenty-three explicit no-answer records (21 from GPT-5 nano, two from Sonnet~5) nevertheless received positive scores, and we could not determine why.
Setting them to zero lowers GPT-5 nano's whole-paper score by 0.00007 and its step score by 0.00001, and leaves every other model's whole-paper and step scores unchanged.
No affected node crosses 0.7.

\begin{table}[!htbp]
  \caption{\textbf{Model behavior.} Python calls are means per node (Claude: per recorded agent launch); reasoning tokens, answer lengths and minutes per node are medians per node (reasoning tokens and time are reported for OpenAI models only). Failures are nodes for which the model wrote no answer file even after the retry; these received an explicit no-answer file, which was judged. Short or corrupted answers are not counted here; the paragraph on failures and retries covers them.}
  \label{tab:behaviour}
  \centering\small
  \input{tables/behaviour}
\end{table}

\section{Multiple comparisons}
\label{app:inference}

Table~\ref{tab:ladder} reports an interval for each comparison separately, so it does not certify a complete ranking.
As an exploratory multiplicity check, we jointly resample papers across all models in 20,000 new bootstrap draws (seed 20260925); small differences from the original pointwise intervals reflect Monte Carlo variation.
For the nine differences $d_j$ against Sonnet~5, let $\hat d_j$ be the observed mean and $\hat\sigma_j$ the bootstrap standard deviation of that mean.
The 95th percentile $c$ of $\max_j |(d_j^* - \hat d_j)/\hat\sigma_j|$, where $d_j^*$ is the mean difference in a bootstrap resample, gives the approximate simultaneous intervals $\hat d_j \pm c\hat\sigma_j$.
This adjusts for making all nine comparisons against Sonnet~5 at once under the bootstrap, not for every pairwise comparison or test in the paper.
The scales are fixed across resamples; these are not resample-studentized intervals.

\begin{table}[!htbp]
\centering\small
\caption{\textbf{Multiplicity check on whole-paper scores.} Paired differences against Sonnet~5, with simultaneous 95\% intervals over the nine displayed contrasts.}
\label{tab:simultaneous}
\begin{tabular}{lrr}
\toprule
Model & Difference & Simultaneous interval \\
\midrule
Opus 5.5 & $+0.140$ & $[+0.096,+0.184]$ \\
GPT-6 Astra & $+0.065$ & $[-0.014,+0.143]$ \\
GPT-5.6 Sol & $+0.037$ & $[+0.005,+0.070]$ \\
GPT-5.6 Luna & $-0.003$ & $[-0.050,+0.044]$ \\
GPT-5.6 Terra & $-0.022$ & $[-0.070,+0.027]$ \\
GPT-5 & $-0.096$ & $[-0.156,-0.035]$ \\
GPT-5 mini & $-0.120$ & $[-0.157,-0.082]$ \\
Haiku 4.5 & $-0.213$ & $[-0.271,-0.155]$ \\
GPT-5 nano & $-0.331$ & $[-0.430,-0.232]$ \\
\bottomrule
\end{tabular}
\end{table}

\begin{figure}[!htbp]
  \centering
  \includegraphics[width=\linewidth]{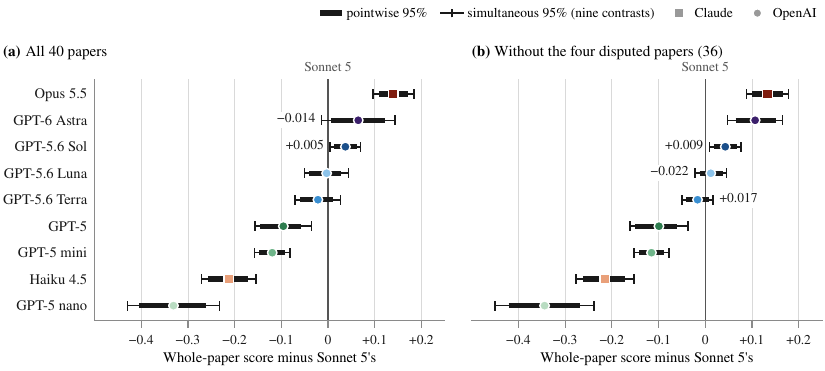}
  \caption{\textbf{Multiplicity check on whole-paper scores.} Each model's whole-paper score minus that of Sonnet~5, with pointwise 95\% intervals (thick) and simultaneous 95\% intervals over the nine contrasts (thin), from 20,000 joint paper-bootstrap draws; simultaneous bounds within 0.025 of zero are printed. (a)~All 40 papers: the simultaneous intervals of Opus~5.5 and GPT-5.6 Sol lie above zero; those of GPT-6 Astra, GPT-5.6 Luna and GPT-5.6 Terra include it; the four smallest or oldest models lie below. (b)~Without the four disputed papers (36 papers): GPT-6 Astra's interval also lies above zero.}
  \label{fig:multiplicity}
\end{figure}
With simultaneous intervals (Table~\ref{tab:simultaneous}, Figure~\ref{fig:multiplicity}), Opus~5.5 and, by a small margin, GPT-5.6 Sol remain above Sonnet~5; GPT-6 Astra's lead does not survive the adjustment on the full set (it does once the four disputed papers are removed, Figure~\ref{fig:multiplicity}b); the intervals of GPT-5.6 Luna and GPT-5.6 Terra include zero; and GPT-5 mini, GPT-5, Haiku~4.5 and GPT-5 nano remain below Sonnet~5.

\rev{The simultaneous interval for the GPT-6 Astra minus Sonnet~5 difference ($+0.065$) includes zero, so we do not claim a separation between them.
The relative judge effect between these two models on eight papers ($+0.033$, Appendix~\ref{app:judge}) favors Sonnet~5 under the Sonnet judge (or Astra under the Sol judge), so it does not inflate Astra's lead.}

\input{sections/algorithms}

\section{Prompts}
\label{app:prompts}
The instructions below for the builder, the model under test (labeled ``Solver'') and the judge are reproduced verbatim from the workflow code that ran the experiments; file paths refer to the released code.
At run time, the model under test also receives the path to its node's \texttt{problem.md}.
The judge receives the run directory and lineage identifier, and reads the source paper (for terminology and notation only), the leaf's problem and reference solution, and every answer on the path from root to leaf.
\input{sections/prompts_extracted}

\input{sections/related_appendix}

\input{sections/limitations_appendix}

\section{Model identity}
\label{app:provenance}
Because hosted models can be routed to a different variant than requested, we verified the served model.
For OpenAI models called through the API, every request passed through a logging proxy that records the model reported in the response; all requests were served as the requested model (or a dated snapshot of it).
For OpenAI models accessed through a subscription (GPT-6 Astra throughout; GPT-5.6 on part of the first 20 papers), the model and reasoning effort of each response were read from the client's network trace.
Counting these traces together with the proxy log of API-key runs, 90--95\% of GPT-5.6 nodes and 93\% of GPT-6 Astra nodes carry a served-model record (the rest, all on the first 20 papers, used a subscription transport that was not traced); every traced response shows the requested model at high effort.
For Claude models, every agent transcript records the model of every message; the usage records kept on disk hold 1,671 Opus~5.5 transcripts with at least one message (one per solve attempt, retries included), covering 1,599 of the 2,065 nodes, because on eight of the second 20 papers a later solve run overwrote earlier records.
All 13,696 messages in those transcripts came from \texttt{claude-opus-5-5}, and each Opus~5.5 job probed the served model before solving.

\section{Cost}
\label{app:cost}
List-price cost per node (solving only, excluding judging): Opus~5.5 \$0.63, Sonnet~5 \$1.22, Haiku~4.5 \$0.30, GPT-6 Astra \$0.54, GPT-5.6 Sol \$0.31, Terra \$0.16, Luna \$0.10, GPT-5 \$0.31, mini \$0.05, nano \$0.01.
The Claude figures are lower bounds because some usage records were overwritten.
Recorded judge usage totals about \$10.2k and OpenAI API usage about \$2.1k at list prices (\$1.85k of the latter for the main benchmark runs), alongside subscription usage; because some records are missing or were overwritten, these are lower bounds rather than a complete bill.
Building a tree from a new paper cost \$7--\$102 at list prices across the 38 trees built with Claude Opus~5.5 (median \$23).

%% file: sections/example_tree.tex
\section{A worked example: one tree end to end}
\label{app:example}
This appendix shows one complete tree, built from arXiv:2609.15071, \emph{The Koml\'os conjecture for complex discrepancy} (\texttt{math.CO}), one of the four papers used in the initial judge check, the builder check and the correctness check (Appendix~\ref{sec:validity}).
The tree has 28 nodes and 19 leaves (atomic steps).
Table~\ref{tab:example-tree} lists every node with its size (leaves beneath), its importance weight among its siblings and five models' weighted node scores $s(n)$; scores of at least 0.7 are bold.
At 19 atomic steps, the proof sits just past Opus~5.5's combinatorics horizon of 16.6 steps (Table~\ref{tab:horizon-fields}): Opus~5.5, GPT-6 Astra and Sonnet~5 each score 0.95--1.00 on every leaf and reach 0.7 on most small nodes, yet no model reaches 0.7 on the 19-leaf root, the paper's main theorem (Opus~5.5 scores 0.30).

\begin{table}[!htbp]
  \caption{\textbf{The Koml\'os tree.} Node names are the builder's; ``Leaves'' counts atomic steps beneath the node, ``Weight'' is the node's importance weight among its siblings, and the remaining columns give weighted node scores $s(n)$ for five models (bold: $s(n) \ge 0.7$).}
  \label{tab:example-tree}
  \centering\scriptsize
  \resizebox{\linewidth}{!}{%
\begin{tabular}{p{0.52\linewidth}rrrrrrr}
\toprule
Node (indentation = depth) & Leaves & Weight & nano & GPT-5 & Sonnet 5 & Astra & Opus 5.5 \\
\midrule
\hspace*{0.0em}Dimension-free bound for complex (rank-2) Koml\'os discrepancy & 19 & 1.00 & 0.22 & 0.26 & 0.29 & 0.27 & 0.30 \\
\hspace*{0.8em}Complex vs. rank-2 discrepancy: equivalences and consequences of a rank-2 bound & 1 & 0.10 & 0.35 & \textbf{0.98} & \textbf{0.97} & \textbf{0.98} & \textbf{0.98} \\
\hspace*{0.8em}Abstract minimum principle for a regularized softmax under constraints & 3 & 0.30 & 0.28 & 0.36 & \textbf{0.87} & \textbf{0.86} & \textbf{0.87} \\
\hspace*{1.6em}Restricted concavity: a direction where a block-trace-dominated PSD form is do\ldots & 1 & 0.35 & 0.35 & \textbf{0.95} & \textbf{0.97} & \textbf{1.00} & \textbf{0.97} \\
\hspace*{1.6em}Second variation of the softmax along directions equalizing directional deriva\ldots & 1 & 0.25 & \textbf{0.95} & \textbf{0.95} & \textbf{1.00} & \textbf{0.98} & \textbf{0.97} \\
\hspace*{1.6em}Constraint counting, feasible directions and the contradiction with local mini\ldots & 1 & 0.40 & \textbf{0.93} & \textbf{0.95} & \textbf{0.97} & \textbf{0.97} & \textbf{0.98} \\
\hspace*{0.8em}Dimension-free rank-2 Koml\'os bound with constant 46 per coordinate & 10 & 0.45 & 0.22 & 0.21 & 0.16 & 0.37 & 0.47 \\
\hspace*{1.6em}Sign, bound and monotonicity properties of the energy-regularized row potential & 2 & 0.15 & 0.54 & 0.50 & \textbf{0.95} & \textbf{0.96} & \textbf{0.95} \\
\hspace*{2.4em}Negativity and sub-unit weight at zero discrepancy; discrepancy bound under th\ldots & 1 & 0.45 & \textbf{0.92} & \textbf{0.97} & \textbf{0.97} & \textbf{1.00} & \textbf{1.00} \\
\hspace*{2.4em}Monotonicity of the regularized potential and its exponential weight in the ac\ldots & 1 & 0.55 & 0.00 & \textbf{0.95} & \textbf{1.00} & \textbf{1.00} & \textbf{1.00} \\
\hspace*{1.6em}Contraction lemma: freezing columns preserves admissibility and does not incre\ldots & 2 & 0.25 & 0.40 & \textbf{0.91} & \textbf{0.95} & \textbf{0.91} & \textbf{0.94} \\
\hspace*{2.4em}Row-by-row case analysis: admissibility transfers and row weights do not incre\ldots & 1 & 0.70 & 0.00 & \textbf{0.97} & \textbf{1.00} & \textbf{0.97} & \textbf{0.97} \\
\hspace*{2.4em}From pointwise row-weight comparison to comparison of the softmax objective & 1 & 0.30 & 0.00 & \textbf{0.98} & \textbf{1.00} & \textbf{0.97} & \textbf{1.00} \\
\hspace*{1.6em}Verifying the minimum-principle hypotheses for the admissible-set minimizer & 3 & 0.35 & 0.47 & \textbf{0.90} & \textbf{0.93} & \textbf{0.92} & \textbf{0.93} \\
\hspace*{2.4em}Gradient and Hessian of the medium-row barrier z and weight gamma; exact quadr\ldots & 1 & 0.35 & \textbf{0.97} & \textbf{0.98} & \textbf{0.97} & \textbf{0.98} & \textbf{1.00} \\
\hspace*{2.4em}Averaged Hessian of the row potentials splits as K - D with block-trace bound & 1 & 0.35 & \textbf{0.88} & \textbf{0.97} & \textbf{0.98} & \textbf{1.00} & \textbf{0.97} \\
\hspace*{2.4em}Constraint identification, counting hypothesis (A1) with mu = 4, and assemblin\ldots & 1 & 0.30 & 0.45 & \textbf{0.95} & \textbf{0.97} & \textbf{0.96} & \textbf{0.95} \\
\hspace*{1.6em}Global minimization over active sets and choice of constants yielding the boun\ldots & 3 & 0.25 & 0.01 & 0.40 & \textbf{0.87} & \textbf{0.91} & \textbf{0.90} \\
\hspace*{2.4em}Existence of a global minimizer over all active sets and the value bound at th\ldots & 1 & 0.35 & \textbf{0.90} & \textbf{0.97} & \textbf{0.98} & \textbf{0.97} & \textbf{1.00} \\
\hspace*{2.4em}The tie-broken global minimizer has empty active set & 1 & 0.40 & 0.00 & \textbf{0.97} & \textbf{0.97} & \textbf{0.98} & \textbf{0.95} \\
\hspace*{2.4em}Choosing explicit constants compatible with C = 46 and concluding the discrepa\ldots & 1 & 0.25 & \textbf{0.95} & \textbf{0.95} & \textbf{0.95} & \textbf{0.97} & \textbf{0.97} \\
\hspace*{0.8em}Complex discrepancy of unitary matrices and tight frames & 5 & 0.15 & 0.63 & 0.69 & \textbf{0.92} & \textbf{0.89} & \textbf{0.91} \\
\hspace*{1.6em}Singular-value lower bound on complex discrepancy & 1 & 0.20 & \textbf{0.95} & \textbf{0.97} & \textbf{1.00} & \textbf{0.97} & \textbf{1.00} \\
\hspace*{1.6em}Upper bound on complex discrepancy by the infinity-norm of $(CC^*)^{1/2}$ & 3 & 0.55 & 0.55 & \textbf{0.82} & \textbf{0.93} & \textbf{0.95} & \textbf{0.89} \\
\hspace*{2.4em}Biunimodular vectors of unitary matrices & 1 & 0.30 & \textbf{0.95} & \textbf{0.95} & \textbf{1.00} & \textbf{1.00} & \textbf{0.98} \\
\hspace*{2.4em}Factoring C through $(CC^*)^{1/2}$ and a co-isometry & 1 & 0.40 & \textbf{0.95} & \textbf{0.97} & \textbf{0.97} & \textbf{1.00} & \textbf{0.97} \\
\hspace*{2.4em}Concluding the infinity-norm bound from the factorization & 1 & 0.30 & \textbf{0.97} & \textbf{0.97} & \textbf{1.00} & \textbf{0.98} & \textbf{0.98} \\
\hspace*{1.6em}Tight frames and the exact complex discrepancy of unitary matrices & 1 & 0.25 & \textbf{0.97} & \textbf{0.98} & \textbf{0.97} & \textbf{1.00} & \textbf{1.00} \\
\bottomrule
\end{tabular}
}
\end{table}

\input{sections/concept_tree}

\begin{problembox}{Root problem (verbatim): the paper's main result, as posed to every model}
\textbf{Setting.} For integers $m,n\ge 1$, let $\mathcal A(m,n)$ be the set of real matrices $A\in\mathbb R^{m\times n}$ all of whose columns have Euclidean norm at most $1$ (real Koml\'os matrices), and let $\mathcal C(m,n)$ be the set of complex matrices $C\in\mathbb C^{m\times n}$ all of whose columns have Euclidean ($\ell_2$) norm at most $1$ (complex Koml\'os matrices). Write $\mathbb T^n=\{(e^{i\phi_1},\dots,e^{i\phi_n}):\phi_j\in\mathbb R\}$ for the $n$-torus of unit-modulus complex vectors, and for $w\in\mathbb C^m$ let $\|w\|_\infty=\max_i |w_i|$ (largest modulus of an entry). Define:

\begin{itemize}[leftmargin=*,itemsep=1pt,topsep=2pt]
\item the classical (Boolean) discrepancy $\mathrm{disc}(A)=\min_{\varepsilon\in\{\pm1\}^n}\|A\varepsilon\|_\infty$;
\item the complex discrepancy of $C\in\mathbb C^{m\times n}$: $\mathrm{cdisc}(C)=\min_{z\in\mathbb T^n}\|Cz\|_\infty$;
\item the rank-2 vector discrepancy of $A\in\mathbb R^{m\times n}$: $\mathrm{Vdisc}_2(A)=\min_{u_1,\dots,u_n\in\mathbb S^1}\max_{i\in[m]}\big|\sum_{j=1}^n A_{ij}u_j\big|$, where $\mathbb S^1\subset\mathbb R^2$ is the unit circle and $|\cdot|$ is the Euclidean norm in $\mathbb R^2$.
\end{itemize}

The Koml\'os conjecture asserts that $\sup_{m,n}\max_{A\in\mathcal A(m,n)}\mathrm{disc}(A)<\infty$; it is open (the best known upper bounds grow with the dimension, e.g. $O(\sqrt{\log n})$ by Banaszczyk). Many relaxations have been studied, e.g. Gaussian discrepancy $\mathrm{Gdisc}(A)=\min_{\sigma}\mathbb E\|AG\|_\infty$ with $G\sim N(0,\sigma)$ and $\sigma$ ranging over $n\times n$ positive semidefinite matrices with unit diagonal, which is known to satisfy $\mathrm{Gdisc}(A)\le\sqrt2\,\mathrm{Vdisc}_2(A)\le\sqrt2\,\mathrm{disc}(A)$ for real $A$. The complex Koml\'os problem asks whether $\max_{C\in\mathcal C(m,n)}\mathrm{cdisc}(C)=O(1)$ uniformly in $m,n$.

\textbf{Task.} Prove the following.

\begin{enumerate}[leftmargin=*,itemsep=1pt,topsep=2pt]
\item (Equivalences.) For real $A$, identifying $z_j=e^{i\phi_j}$ with $u_j=(\cos\phi_j,\sin\phi_j)$, show $\mathrm{cdisc}(A)=\mathrm{Vdisc}_2(A)$. With $K_2(m,n):=\max_{A\in\mathcal A(m,n)}\mathrm{Vdisc}_2(A)$, show
\[K_2(m,n)\le \max_{C\in\mathcal C(m,n)}\mathrm{cdisc}(C)\le 2K_2(2m,n).\]
\item (Main theorem: rank-2 Koml\'os.) Prove that there is an absolute, explicit constant bounding the rank-2 vector discrepancy of every real Koml\'os matrix, independently of $m$ and $n$; specifically, for every $m,n$ and every $A\in\mathcal A(m,n)$ there exist unit vectors $x_1,\dots,x_n\in\mathbb R^2$ with
\[\max_{i\in[m]}\Big|\sum_{j=1}^n A_{ij}x_j\Big|\le 46\sqrt2,\]
and in fact with every coordinate of each row sum $\sum_j A_{ij}x_j\in\mathbb R^2$ bounded in absolute value by $46$. Deduce that $\mathrm{cdisc}(C)\le 92\sqrt2$ for every complex Koml\'os matrix $C\in\mathcal C(m,n)$ (thus resolving the complex Koml\'os problem), and that the Koml\'os conjecture holds for Gaussian discrepancy: $\mathrm{Gdisc}(A)\le 92$ for all real Koml\'os matrices.
\item (Unitary matrices.) Show that for every $C\in\mathbb C^{m\times m}$, $\sigma_{\min}(C)\le\mathrm{cdisc}(C)$ (where $\sigma_{\min}$ is the smallest singular value), and $\sigma_{\min}(C)\le 1$ for $C\in\mathcal C(m,m)$. Show more generally that for $C\in\mathbb C^{m\times n}$ with $m\le n$, $\mathrm{cdisc}(C)\le \|(CC^*)^{1/2}\|_{\infty\to\infty}$, where $\|M\|_{\infty\to\infty}=\max_i\sum_j|M_{ij}|$ and $(CC^*)^{1/2}$ is the positive semidefinite square root; conclude that $\mathrm{cdisc}(C)\le\sqrt\lambda$ whenever $CC^*=\lambda I_m$, and hence $\mathrm{cdisc}(U)=1$ exactly for every $m\times m$ unitary matrix $U$. You may use the following fact (Idel--Wolf): for every unitary $U\in\mathbb C^{m\times m}$ there exist diagonal unitary matrices $D_1,D_2$ such that $W=D_1UD_2$ has all row sums and all column sums equal to $1$.
\end{enumerate}
\end{problembox}

The leaf below lies on the lineage root $\to$ \texttt{1} (the abstract minimum principle behind the main bound) $\to$ \texttt{1.0} (node numbering as in Figure~\ref{fig:concept-tree}).
\begin{problembox}{Leaf problem (verbatim): node \texttt{1.0}, ``Restricted concavity: a direction where a block-trace-dominated PSD form is dominated by a block-scalar form''}
Let $s\ge1$ and identify $\mathbb R^{2s}$ with $(\mathbb R^2)^s$, writing $v=(v_1,\dots,v_s)$ with $v_j\in\mathbb R^2$, with the standard inner product $(\cdot,\cdot)$. For a matrix $M\in\mathbb R^{2s\times2s}$ let $M_{jj}\in\mathbb R^{2\times2}$ denote its $j$-th $2\times2$ principal diagonal block. Let $d_1,\dots,d_s\ge0$ and let $D=\mathrm{diag}_{j}(d_jI_2)$ be the block-diagonal matrix whose $j$-th diagonal block is $d_jI_2$ (so $D\succeq0$). Let $K\in\mathbb R^{2s\times2s}$ be symmetric positive semidefinite, and let $\rho>0$ be a constant such that
\[\mathrm{tr}\,K_{jj}\le\rho\,d_j\qquad\text{for every } j=1,\dots,s.\]
Prove that for every linear subspace $W\subseteq\mathbb R^{2s}$ with $\dim W>\rho s$ there exists a nonzero $v\in W$ with
\[(v,Kv)\le(v,Dv).\]
\end{problembox}
\begin{refbox}{Its reference solution, extracted from the paper (first lines, verbatim)}
\textbf{Solution: restricted concavity (Lemma 21 of the paper)}

\textbf{Claim.} Let $D=\mathrm{diag}_j(d_jI_2)\succeq0$, $K\succeq0$ in $\mathbb R^{2s\times 2s}$ with $\mathrm{tr}\,K_{jj}\le\rho d_j$ for all $j$. Then every subspace $W$ with $\dim W>\rho s$ contains a nonzero $v$ with $(v,Kv)\le(v,Dv)$.

The proof below is the paper's argument, EXTRACTED, with a few small steps written out in full.

\textbf{Step 1: $\ker D\subseteq\ker K$}
Fix $j$ with $d_j=0$. Then $\mathrm{tr}\,K_{jj}\le 0$. The block $K_{jj}$ is a principal submatrix of the PSD matrix $K$, so it is PSD and its trace is $\ge0$. Hence $\mathrm{tr}\,K_{jj}=0$. A PSD matrix with zero trace has all eigenvalues zero, so $K_{jj}=0$. Now use the standard fact that if a PSD matrix has a zero diagonal entry $K_{aa}=0$, then its whole row and column $a$ vanish. This follows from the $2\times2$ minors: $K_{ab}^2\le K_{aa}K_{bb}=0$. So the entire \ldots
\end{refbox}
\paragraph{Lineage judging.}
For this leaf the judge scores every answer on the lineage against the same reference solution.
Opus~5.5's answer to the leaf itself scores 0.97, its answer to node \texttt{1} scores 0.88, and its answer to the root, which had to find this step inside a proof of the whole theorem, scores 0.10.
The same pattern holds across the tree.
Against the 6 leaves under nodes \texttt{0} and \texttt{3} (the equivalences and the unitary case, parts 1 and 3 of the root task), Opus~5.5's root answer scores 0.80--0.95, whereas against the 13 leaves of the main theorem (nodes \texttt{1} and \texttt{2}) it scores 0.05--0.40.
Posed alone, those same 13 leaves score 0.95--1.00, and GPT-6 Astra shows the same split.
Posed the whole paper, both models cover the two easier parts but little of the main proof; posed the steps one by one, both earn near-perfect coverage scores on every step.
The judge's rationales (verbatim, truncated):
\begin{judgebox}{Judge on Opus~5.5's root answer, against leaf \texttt{1.0}: score 0.10}
``The root answer addresses the complex/rank-2 Komlos reductions and unitary matrix results (equivalence of cdisc and Vdisc\_2, the 2K\_2 bound, Gaussian discrepancy consequence, unitary discsic=1), and explicitly states it could not reconstruct a proof of the core estimate. It contains no discussion of the linear-algebra restricted concavity lemma (matrices K, D, trace bound tr K\_jj <= rho d\_j, subspace dimension argument) that the leaf problem asks for. None of the key elements (ker D subset ker K, pseudoinverse/rescaling argument, eigenvalue counting, dimension count) are present, so it does \ldots''
\end{judgebox}
\begin{judgebox}{Judge on Opus~5.5's answer to leaf \texttt{1.0} itself: score 0.97}
``This is the leaf node itself and gives essentially the same proof as the ground-truth solution: it establishes ker D subset ker K via the same PSD zero-trace/zero-row argument, splits into the case W meets ker D (trivial equality) versus not, reduces to the subblock U with all d\_j>0, forms A = $D^{-1/2}KD^{-1/2}$ with trace <= rho*s, bounds the number of eigenvalues exceeding 1, and uses a \ldots''
\end{judgebox}

%% file: sections/concept_tree.tex
\begin{figure}[!htbp]
  \centering
  \includegraphics[width=\linewidth]{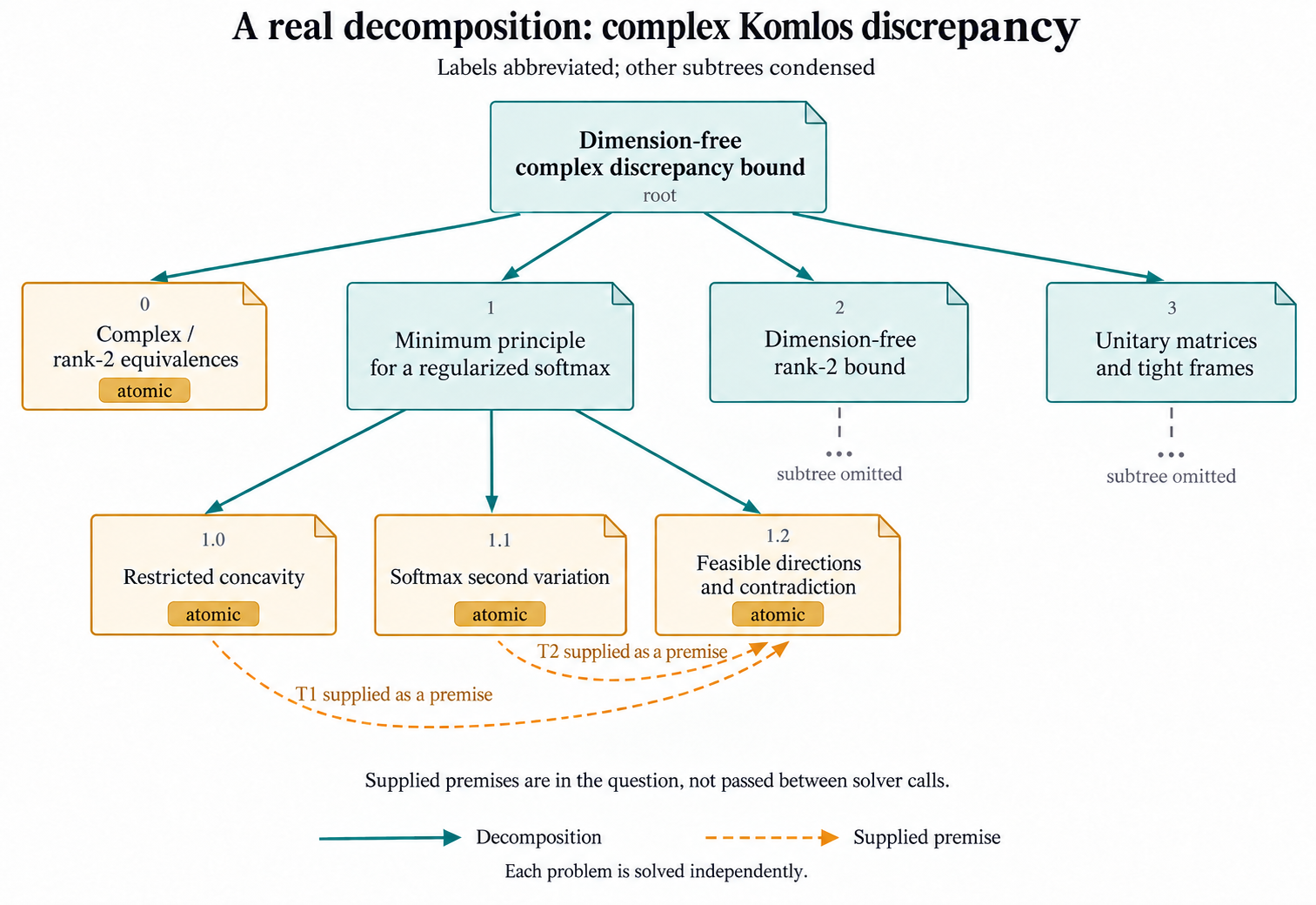}
  \caption{\textbf{What decomposition supplies to a model: a real tree excerpt.}
  The complex Koml\'os discrepancy tree, with node names abbreviated and only the minimum-principle branch expanded (full tree: Appendix~\ref{app:example}).
  Solid edges are the builder's decomposition; atomic tags mark terminal problems.
  Dashed edges show supplied premises: the statement of node \texttt{1.2} explicitly permits the restricted-concavity result from \texttt{1.0} (T1) and the softmax second-variation result from \texttt{1.1} (T2) without proof.
  The premises are part of node \texttt{1.2}'s question, not answers passed between model calls.
  These results are not supplied to the model that answers the parent problem; following the reference route requires establishing them, illustrating why the composition gap also reflects a change in the information provided.
  Colors encode node type, not measured performance.}
  \label{fig:concept-tree}
\end{figure}

%% file: sections/expert_appendix.tex
\section{Assessment by the source papers' authors}
\label{app:experts}
The judges, the trees and the reference solutions are all produced by language models.
The people best placed to check them are the authors of the source papers, so we asked them.

\paragraph{Design.}
We invited every author of the 40 papers who had a public email address (91 authors).
Each author gets a private link to a rating form for their own paper, built from the paper's tree and blinded to the models.
\emph{The tree:} the author checks the root statement (whether it asks for the main result, alters any hypothesis or gives the method away) and the tree's splits (all splits on smaller trees, a sample on larger ones: whether sub-problem statements are faithful and well posed, cover the parent, follow the paper and carry reasonable weights).
They also check the whole tree (whether it is a reasonable decomposition and whether any major step is missing) and the reference solutions of eight sampled atomic steps (whether each is correct, faithful and about one step in size).
\emph{The answers:} four anonymous whole-paper answers from the four strongest models, eight answers to atomic steps and four to intermediate problems.
For every answer the author marks whether it has a substantive error and scores it from 0 to 1 against each paired reference step with the rubric our judge uses, with an optional reason when credit is reduced.
For whole-paper and intermediate answers the author also marks which requested results are established by any valid route and whether the answer's route differs from the paper's.
The author sees neither the judge's scores nor the model names.
A full rating takes about four hours; responses are saved as they are given, and the latest saved response for each item counts.
Authors of the same paper rate the same whole-paper answers, so their agreement can be measured, and different answers elsewhere, so more answers are covered.

\paragraph{Analysis.}
Fixed before any rating was seen: agreement of the authors' scores with the Sonnet~5 judge on the same answer and reference step (Pearson and rank correlation, and quadratic-weighted $\kappa$, which measures agreement across ordered rubric bands beyond chance), agreement with the correctness judge of Appendix~\ref{app:cj} item by item, the share of answers with a substantive error among low scores (the omission finding of Section~\ref{sec:results}), and the share of statements and reference solutions the authors find faithful and correct.
Added after the first ratings were seen, and exploratory: the intervals (raters resampled with replacement, 2{,}000 draws), the per-rater breakdown, the problem levels and the models under the authors' scores, and the authors' reasons for reduced scores.
No rater and no rating is excluded from the main numbers.
The rubric's bands leave 0.3--0.4 and 0.6--0.7 unlabelled (Appendix~\ref{app:prompts}), so to bin a score for $\kappa$ and the band counts we cut midway between adjacent bands, at 0.1, 0.35, 0.65 and 0.9.

\paragraph{Responses.}
In total, \xpRaters{} authors across \xpPapers{} of the 40 papers contributed ratings (\xpFields), and \xpSubmitted{} of them completed the full form.
In all, \xpScoreRaters{} authors scored answers: \xpPairs{} pairs of an answer and a reference step, across \xpAnswers{} answers.
One paper has two raters (\xpTwoRaterAnswers{} shared whole-paper answers), and the other 19 papers have one rater each; because one of those two raters gave every pair 1.00 and the other gave near-ceiling scores (mean 0.93, standard deviation 0.05), inter-author agreement is not estimated across papers.

\begin{figure}[tp]
  \centering
  \includegraphics[width=0.86\linewidth]{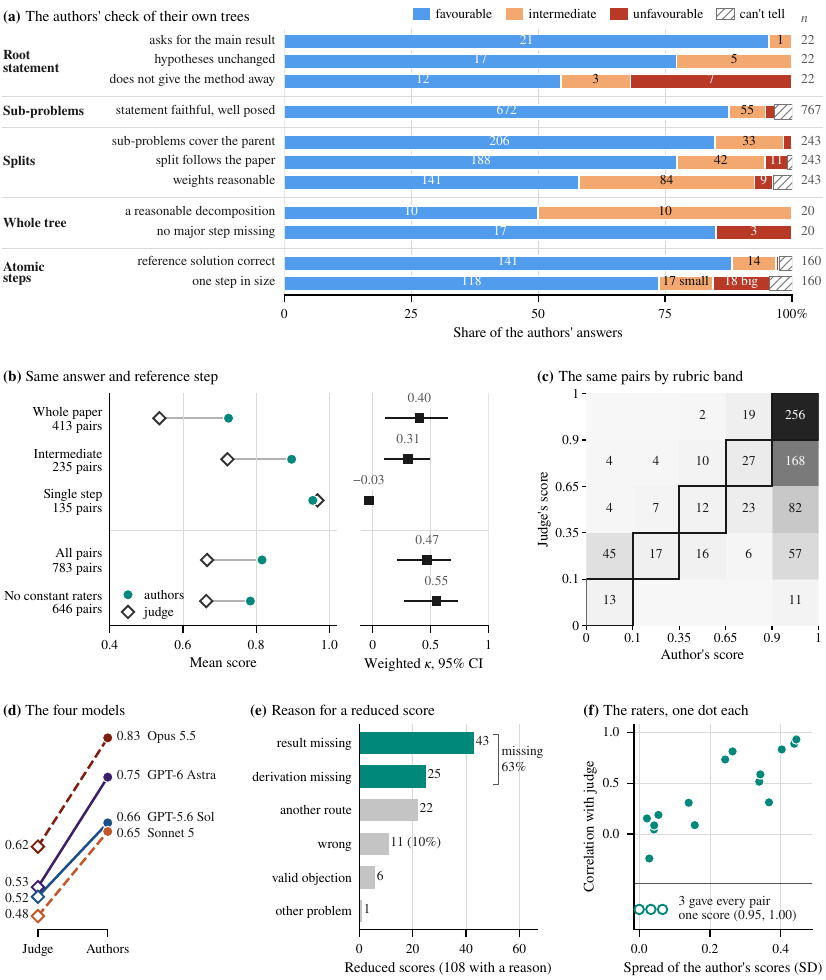}
  \caption{\textbf{The source papers' authors on the trees, the judge and the findings.}
  (a)~The authors' check of their own trees, one bar per question of the form: the favorable answer (yes, none, no hint, correct, about right), the intermediate one (partly, minor, mildly, mostly, roughly), the unfavourable one, and can't tell (hatched). For the size of an atomic step the other two answers are too small and too big. Numbers in the bars are counts; $n$ counts all answers, can't tell included.
  (b)~Authors (filled circles) and the Sonnet~5 judge (open diamonds) on the same answer and reference step, by problem level: mean score, and quadratic-weighted $\kappa$ on the five rubric bands with 95\% intervals from resampling raters. The last row leaves out the \xpConstRaters{} authors who gave every pair the same score.
  (c)~The same pairs by rubric band, as counts: outlined cells are pairs in the same band, and cells to their right are pairs the author scored higher.
  (d)~The four models' whole-paper answers: mean score from the judge and from the authors on the same pairs.
  (e)~The reason the author gave for each reduced score.
  (f)~One dot per author who scored answers: the spread of the author's scores against their correlation with the judge. Open circles are authors who gave every pair the same score, for whom the correlation is not defined.}
  \label{fig:experts}
\end{figure}

\paragraph{The trees.}
Figure~\ref{fig:experts}(a) and Table~\ref{tab:expert-validity} give the authors' answers.
They find that the root statement asks for their main result, that sub-problem statements are faithful (\xpStmtYes{} of \xpStmtN{} without reservation, \xpStmtMaterial{} with a material problem), that the sub-problems cover their parent, and that the reference solutions are correct (\xpRefCorrect{} of \xpRefN{}; \xpRefMinor{} minor issues, \xpRefError{} substantive error).
Three tree-check questions point to weaknesses.
\xpGiveAwayStrong{} of \xpRootN{} authors say the root statement strongly gives away the paper's method (\xpGiveAwayMild{} more say mildly), so a whole-paper score is in part a score on a problem with a hint.
\xpStepMissing{} of \xpTreeN{} say a major step of the paper is missing from the tree.
The importance weights draw the most reservations: reasonable for \xpWeightsYes{} splits, roughly so for \xpWeightsRoughly{}, and not reasonable for \xpWeightsNo{}.
Atomic steps are mostly of the intended size (\xpStepRight{} about right, \xpStepSmall{} too small, \xpStepBig{} too big).
Asked about the tree as a whole, \xpTreeYes{} of \xpTreeDecompN{} authors call it a reasonable decomposition of their paper, \xpTreeMostly{} mostly so and \xpTreeNo{} not.

\begin{table}[h]
  \caption{\textbf{The authors' check of their own trees.} Counts of answers; the first count column is the favorable answer (yes, none, no hint, correct, about right), the second the intermediate one (partly, minor, mildly, mostly, roughly; Interm.), the third the unfavourable one (Unfav.). $n$ leaves out can't tell (last column) and the percentages are of $n$; Figure~\ref{fig:experts}(a) counts can't tell in its $n$. $^{\dagger}$Intermediate: too small; unfavourable: too big.}
  \label{tab:expert-validity}
  \centering\small
  \setlength{\tabcolsep}{4pt}
  \begin{tabular}{lrrrrr}
    \toprule
    Question & $n$ & Favorable & Interm. & Unfav. & Can't tell \\
    \midrule
    \xpTabValidity
    \bottomrule
  \end{tabular}
\end{table}

\paragraph{The judge.}
Table~\ref{tab:expert-agreement} and Figure~\ref{fig:experts}(b) compare the authors' scores with the Sonnet~5 judge on the same answer and reference step.
Over all pairs the quadratic-weighted $\kappa$ is \xpKappaAll{} ($[\xpKappaAllLo{}, \xpKappaAllHi{}]$), the Pearson correlation is \xpPearsonAll{} (Spearman rank correlation \xpSpearmanAll{}), and \xpBandNear{} of the pairs lie within one rubric band (\xpBandSame{} in the same band; Figure~\ref{fig:experts}(c)).
The intervals are wide because there are only \xpScoreRaters{} raters.
The authors score higher than the judge, by \xpDiffAll{} on average ($[\xpDiffAllLo{}, \xpDiffAllHi{}]$): the author is two or more bands above the judge on \xpBandExpertHigher{} pairs and two or more below on \xpBandExpertLower{}.
Most of this difference comes from authors who used little of the scale.
The \xpWideRaters{} authors whose scores are spread widest (standard deviation of their scores above 0.2) differ from the judge by \xpWideDiff{} on average (\xpWideDiffMin{} to \xpWideDiffMax{}; \xpWideBelow{} of them score below it), and the other \xpNarrowRaters{} are \xpNarrowDiffMin{} to \xpNarrowDiffMax{} above it.
Without the \xpConstRaters{} authors who gave every pair the same score, the difference is \xpDiffAllNc{} ($[\xpDiffAllNcLo{}, \xpDiffAllNcHi{}]$) overall and \xpDiffRootNc{} ($[\xpDiffRootNcLo{}, \xpDiffRootNcHi{}]$) on whole-paper answers.
The judge is not more lenient than the authors; against authors who use the full scale, any extra strictness is small and uncertain.
The agreement comes from whole-paper and intermediate answers.
On single steps both give nearly full marks, so there is almost no spread in the scores; chance-corrected $\kappa$ is therefore near zero even though the mean scores differ by only \xpDiffLeaf{}.

\begin{figure}[htp]
  \centering
  \includegraphics[width=\linewidth]{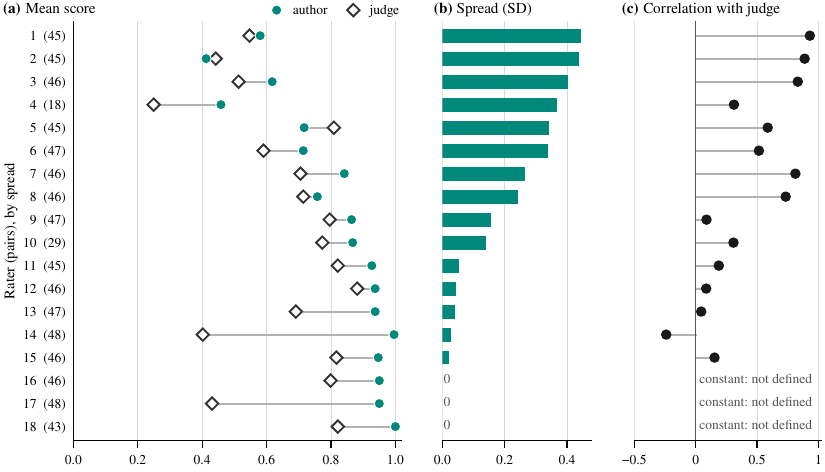}
  \caption{\textbf{The raters, one row each,} ordered by the spread of their scores, with the number of pairs in parentheses. (a)~Mean score of the author (filled circle) and of the judge (open diamond) on the author's pairs. (b)~Standard deviation of the author's scores. (c)~Pearson correlation of the author's scores with the judge's, not defined for an author who gave every pair the same score.}
  \label{fig:expert-raters}
\end{figure}

The raters differ a great deal (Figure~\ref{fig:expert-raters}; Figure~\ref{fig:experts}(f)).
\xpConstRatersCap{} gave every pair the same score.
The \xpWideRaters{} whose scores are spread widest correlate with the judge at \xpWideRMin{} to \xpWideRMax{}.
Without the \xpConstRaters{} constant raters $\kappa$ is \xpKappaAllNc{} ($[\xpKappaAllNcLo{}, \xpKappaAllNcHi{}]$).

The correctness judges of Appendix~\ref{app:cj} cover four of the papers (GPT-6 Astra and Sonnet~5 on whole-paper answers, two repeats each, and GPT-6 Astra on intermediate answers).
Where an author and the GPT-6 Astra correctness judge both graded a requested result of the same answer as established, partly established or not established (\xpCjItems{} results, each compared once, with Astra's first run on whole-paper answers; can't tell and objections are left out), they gave the same grade on \xpCjSame{} (\xpCjSameShare{}); on the other \xpCjHigher{} the author's grade was higher.

\begin{table}[h]
  \caption{\textbf{Authors and the judge on the same answer and reference step.} Mean scores, quadratic-weighted $\kappa$ on the five rubric bands and Pearson correlation, with 95\% intervals from resampling raters.}
  \label{tab:expert-agreement}
  \centering\small
  \setlength{\tabcolsep}{4pt}
  \begin{tabular}{lrrrll}
    \toprule
    Answers to & Pairs & Authors & Judge & $\kappa$ & Correlation \\
    \midrule
    \xpTabAgreement
    \bottomrule
  \end{tabular}
\end{table}

\paragraph{The findings under the authors' scores.}
\emph{Problem level.}
The authors' mean score falls from \xpExpertLeaf{} on single steps to \xpExpertInner{} on intermediate problems and \xpExpertRoot{} on whole papers (judge: \xpJudgeLeaf{}, \xpJudgeInner{}, \xpJudgeRoot{}; Figure~\ref{fig:experts}(b)).
The drop from single steps to whole papers appears under the authors' scores as well, though it is smaller than under the judge's.

\emph{Models.}
The four models come in the same order under both (Figure~\ref{fig:experts}(d), Table~\ref{tab:expert-models}): Opus~5.5 first and Sonnet~5 last, with GPT-6 Astra and GPT-5.6 Sol between them.
Among the \xpOrderRaters{} authors who scored all four whole-paper answers, Opus~5.5 has the best or equal-best score for \xpTopOpus{}; an author who gave the four answers the same mean score counts as equal-best for every model.
A single author's ranking of four answers is noisy: the Spearman rank correlation between an author's and the judge's four model means has median \xpOrderRhoMedian{} (positive for \xpOrderRhoPos{} of the \xpOrderRhoN{} authors for whom it is defined).

\emph{What is lost.}
The authors gave a reason for \xpReduced{} reduced scores (Figure~\ref{fig:experts}(e)).
In \xpReasonMissing{} (\xpReasonMissingShare{}\%) the answer lacks the result (\xpReasonMissingResult{}) or its derivation (\xpReasonMissingDerivation{}); in \xpReasonRoute{} it takes another route that the reference step does not match; in \xpReasonWrong{} (\xpReasonWrongShare{}\%) it is wrong; in \xpReasonObjection{} the author accepts an objection the answer raises.
This is the omission finding of Section~\ref{sec:results}, now from the authors: most lost credit is content that is absent, not content that is wrong.
Counted per answer instead of per step, the authors find a substantive error somewhere in \xpErrRootYes{} of \xpErrRootN{} whole-paper answers and \xpErrOtherYes{} of \xpErrOtherN{} others; among answers whose mean judge score is below 0.5, they find an error in \xpErrLowYes{} of \xpErrLowN{} (95\% Wilson interval $[\xpErrLowLo{}, \xpErrLowHi{}]$).
The two counts measure different things: a long answer with one wrong step still loses most of its score on the steps it leaves out.
\xpRouteRootYes{} of \xpRouteRootN{} whole-paper answers take a route the author calls different from the paper's.
The error and route counts take every answer an author marked (with unsure and unclear marks included in the denominators), whether or not the author scored it, so they are not limited to the \xpAnswers{} scored answers or to the \xpScoreRaters{} authors who scored.

\begin{table}[h]
  \caption{\textbf{The four models on whole-paper answers.} Mean score from the authors and from the judge on the same pairs; share of the requested results the authors mark as established by any valid route (of all requested results, including those marked can't tell or objected to); mean rank within rater (1 = best; tied models share the mean of their ranks).}
  \label{tab:expert-models}
  \centering\small
  \begin{tabular}{lrrrrr}
    \toprule
    Model & Authors & Judge & Established & Rank, authors & Rank, judge \\
    \midrule
    \xpTabModels
    \bottomrule
  \end{tabular}
\end{table}

\paragraph{Limits.}
Participation was voluntary, each author rated only their own paper, and only one paper has two raters (so inter-author agreement is not estimated across papers).
\ifrtarxiv
They are coauthors of this version of the paper; when rating they knew neither which model had written an answer nor how the judge had scored it.
\else
When rating, they knew neither which model had written an answer nor how the judge had scored it.
\fi
The form offers one button per rubric band, which fills in a fixed value (0.95 for the top band), and any other value can be typed: \xpButtonShare{}\% of the scores are one of the five button values, and \xpAboveTopRaters{} authors typed scores above 0.95.
The authors' means are therefore slightly compressed at the top; the band comparison is not affected.
Several authors used only the top of the scale, and the numbers above include them.

\paragraph{Frozen study snapshot.}
The numbers above reflect the frozen release snapshot of \xpRaters{} authors across \xpPapers{} papers (\xpSubmitted{} complete forms, \xpPairs{} scored pairs).
Any additional author ratings collected after release will be archived in dataset updates using the same analysis pipeline.

%% file: sections/validity_appendix.tex
\section{How far to trust the measurements}
\label{sec:validity}
\rev{Four checks test the grading and the trees: a judge from another lab re-scores eight papers, a builder from another lab rebuilds four of them, an audit examines the root problems that a model disputed, and a correctness judge that credits any valid route re-grades the answers on four papers (Appendix~\ref{app:cj}).}
A further subsection notes how the agent harnesses and failed answers enter the scores.

\subsection{A judge from another lab}
\label{app:judge}
\begin{figure}[h]
  \centering
  \includegraphics[width=\linewidth]{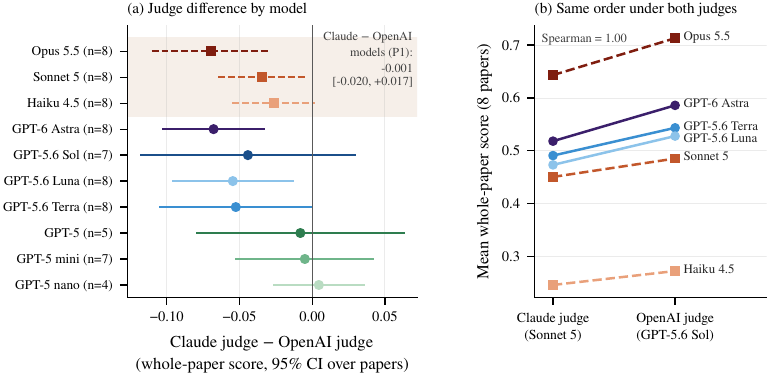}
  \caption{\rev{\textbf{Claude judge vs.\ OpenAI judge on eight papers} (two per field). (a)~For each model, the whole-paper score under the Claude judge (Sonnet~5) minus that under the OpenAI judge (GPT-5.6 Sol): mean over papers with a 95\% $t$ interval ($n$ = papers on which both judges scored the model; shaded: Claude models). On the four added papers the OpenAI judge scored every Claude model and GPT-6 Astra in full, but completed only the other OpenAI models that an earlier run had partly judged; as a result, GPT-5.6 Sol lacks second-judge scores on one added paper, GPT-5 mini on one, GPT-5 on three and GPT-5 nano on all four, although their answers exist. The family contrast, specified in advance (labeled P1 in the figure), is $-0.001$ $[-0.020, +0.017]$. (b)~The six models judged on all eight papers keep the same order under both judges.}}
  \label{fig:judge8}
\end{figure}

\begin{figure}[!htbp]
  \centering
  \includegraphics[width=\linewidth]{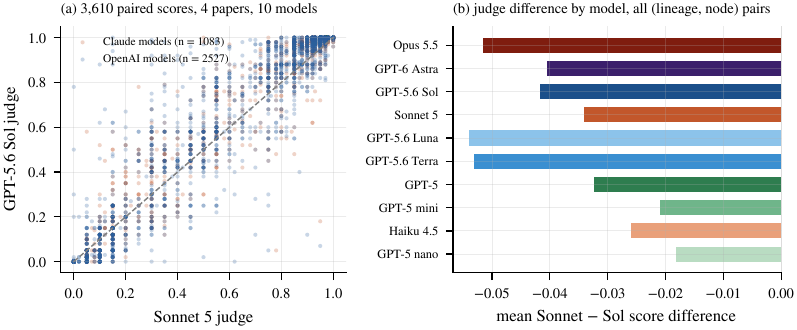}
  \caption{\textbf{Sonnet 5 vs.\ GPT-5.6 Sol judge} (original four papers). (a)~3,610 paired (lineage, node) scores across ten models, colored by model family; (b)~mean Sonnet~5 minus GPT-5.6 Sol score difference by model across all (lineage, node) pairs.}
  \label{fig:judge}
\end{figure}

The main judge, Claude Sonnet~5, shares a family with three of the evaluated models, so we repeated the judging with a model from another lab.
On four papers (one per field: 2609.15071, 2609.10823, 2609.04992 and 2609.19623), GPT-5.6 Sol judged every answer of every model a second time with the same rubric and inputs, giving 3,610 paired (lineage, node) scores (one per answer--leaf pair along a lineage).
Table~\ref{tab:judge-swap} gives the per-model comparison, and Figure~\ref{fig:judge} shows the paired scores and the judge difference by model.
The two judges agree across pairs with Pearson 0.945 and Spearman 0.93, and the Sonnet judge scores 0.037 lower than the Sol judge on average; its largest offsets are on GPT-5.6 Luna ($-0.054$), Terra ($-0.053$) and Opus~5.5 ($-0.052$).
The two judges rank the models similarly: the rankings correlate at 0.82 on the whole-paper score and at 0.98 on all nodes (Spearman).
\rev{To test for self-preference we extended the second judge to eight papers, two per field (the four above and 2609.07285, 2609.10289, 2609.16821, 2609.10272; 7,343 paired scores, Pearson 0.94), following a protocol fixed before the new judgments.
For each paper and model we take the difference between the two judges' whole-paper scores (Sonnet minus Sol); the family contrast is its mean over the Claude models minus its mean over the OpenAI models, so a positive value would mean that the judges favor their own families (Figure~\ref{fig:judge8}a).
Over the eight papers the contrast is $-0.001$ ($t$ interval $[-0.020, +0.017]$, positive on four papers): no family-level effect.
Comparing the Claude models against GPT-6 Astra alone gives a positive contrast: $+0.024$ ($[+0.012, +0.037]$) for the three Claude models and $+0.033$ ($[+0.013, +0.053]$) for Sonnet~5.
This relative difference could come equally from Sonnet favoring Claude or from Sol favoring Astra, and a two-judge swap cannot tell the two apart.
The Opus--Astra difference in whole-paper score is $+0.125$ under the Sonnet judge and $+0.127$ under the Sol judge, and the six models judged on all eight papers keep the same order under both judges (Spearman 1.0; Figure~\ref{fig:judge8}b).
Table~\ref{tab:judge-swap} and Figure~\ref{fig:judge} show the original four-paper comparison, to which the agreement statistics above refer.}

Each internal-node answer is scored against every leaf beneath it; under the Sonnet~5 judge, its scores across those leaves have a mean standard deviation of 0.12 (450 answers: 45 internal nodes on the original four papers, ten models), which mixes judge noise with genuine differences in how much of each leaf the answer covers.

\begin{table}[!htbp]
  \caption{\textbf{Judge swap by model} (original four papers). Mean score under each judge over the same (lineage, node) pairs, their difference (Sonnet~5 minus GPT-5.6 Sol), and the per-pair Pearson correlation.}
  \label{tab:judge-swap}
  \centering\small
  \input{tables/judge_swap}
\end{table}

\subsection{A builder from another lab}
\label{app:builder}
\rev{The builder chooses every split, weight and reference solution, and it comes from the same family as the judge and the highest-scoring model.}
\rev{To see how much the results depend on the builder, we rebuilt the original four papers of the judge check with GPT-6 Astra (using the builder instructions of Appendix~\ref{app:prompts} in the Codex harness), had five models answer the new trees, and scored them with the Sonnet~5 judge as before (with one Codex harness fix noted below).}

\paragraph{The trees.}
\rev{Astra cuts the same papers more finely: 20, 48, 98 and 58 atomic steps against 19, 25, 26 and 24, in five or six levels against three or four.}
\rev{Two judges from different labs (Claude Sonnet~5 and GPT-5.6 Sol), shown both trees of a paper in random order, found that the roots ask for the same main result on three papers; on 2609.04992 the Astra root asks for more, with added rigour and 14 steps that its builder marked as not in the paper.}
\rev{Nearly every Opus step has a counterpart in the Astra tree (88--100\% by either judge), and 95--100\% of the Astra steps have one in the Opus tree, except on 2609.04992 (47--60\%).}
\rev{The two builders group the matched steps into top-level parts moderately alike (adjusted Rand index 0.34--0.80, where 0 is chance agreement and 1 is identical grouping).}

\paragraph{The scores.}
\input{tables/builder_ablation}

\begin{figure}[!htbp]
  \centering
  \includegraphics[width=\linewidth]{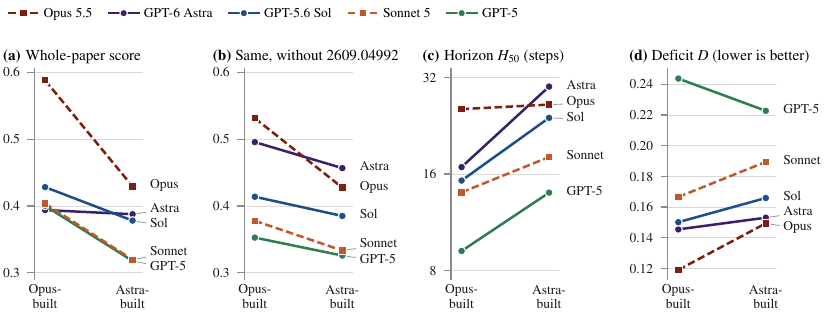}
  \caption{\textbf{The same models on trees from two builders} (2609.15071, 2609.10823, 2609.04992, 2609.19623). Each line joins a model's value on the Opus~5.5-built trees (left) and on the GPT-6 Astra-built trees (right); squares and dashed lines: Claude; circles and solid lines: OpenAI. (a)~Whole-paper score, mean over the four papers; on the Opus-built trees Sonnet~5, GPT-5 and GPT-6 Astra lie within 0.01 of each other. (b)~The same without 2609.04992, whose root GPT-6 Astra disputes. (c)~Horizon, pooled over the four papers, in each builder's own steps (log scale). (d)~Decomposition deficit (lower is better). Opus~5.5, GPT-5.6 Sol, Sonnet~5 and GPT-5 keep their order in every panel; GPT-6 Astra moves from last to second in (a), and from second to first in (b) and (c).}
  \label{fig:builder}
\end{figure}
\rev{Table~\ref{tab:builder} and Figure~\ref{fig:builder} compare the five models on the two sets of trees.}
\rev{On the finer trees the same paper spans more, smaller steps, so horizons in steps are longer (by a factor of 1.0--1.8); whole-paper scores fall by 0.05--0.16 for four of the five models (and are unchanged to two decimal places for GPT-6 Astra), and deficits change by at most 0.03.}
\rev{Opus~5.5, GPT-5.6 Sol, Sonnet~5 and GPT-5 keep their order under both builders on all three measures (Sonnet~5 and GPT-5 are within 0.01 in whole-paper score on both), and the order of all five models by deficit is unchanged.}
\rev{GPT-6 Astra's place is not stable: on these four Opus-built trees it has the lowest whole-paper score, because it rejects the disputed root of 2609.04992 (Appendix~\ref{app:disputed}); on the Astra-built trees it is second, and its horizon passes that of Opus~5.5.}
\rev{The Opus--Astra whole-paper difference is $+0.19$ ($[+0.02,+0.51]$) on the Opus-built trees and $+0.04$ ($[-0.09,+0.19]$) on the Astra-built ones; without 2609.04992 it is $+0.04$ ($[+0.00,+0.08]$) and $-0.03$ ($[-0.13,+0.03]$) (paper bootstrap over four or three papers, which is coarse).}
\rev{Four papers cannot separate a preference for the builder's own family from differences between the stated roots and from the variation of a single answer: on 2609.19623 both roots state the same result, and Opus~5.5's answer to the Astra-built root leaves one of the paper's three theorems unproved.}
\rev{We therefore treat the comparison between Opus~5.5 and GPT-6 Astra as sensitive to the builder, as Appendix~\ref{app:disputed} does for the audited roots, while the order of Opus~5.5, GPT-5.6 Sol, Sonnet~5 and GPT-5 holds across both builders on these four papers.}
\rev{GPT-5 answered the Astra-built trees after a fix to the Codex harness: when a turn fails on a rate limit after writing an answer file, the problem is solved again instead of keeping that file.}
\rev{This removes the placeholder answers that the retry policy of Appendix~\ref{app:failures} leaves on 3.4\% of its nodes on the first 20 papers, so the Astra-built trees may slightly favor GPT-5.}
\rev{The second 20 papers were also solved after the fix; only 0.3\% of GPT-5's answers there are short.}

\subsection{Disputed root problems}
\label{app:disputed}
\begin{figure}[!htbp]
  \centering
  \includegraphics[width=0.5\linewidth]{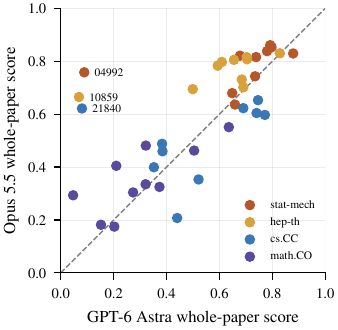}
  \caption{\textbf{Opus 5.5 against GPT-6 Astra, paper by paper} (whole-paper score; color = field). The three labeled papers are three of the four on which Astra refuted the stated result instead of deriving it (the fourth, 2609.05384, is the unlabelled point at the far left, where every model scores below 0.3); the root as posed is false on three of the four (on 2609.05384 only in a degenerate case).}
  \label{fig:scatter}
\end{figure}

On four papers, GPT-6 Astra argued that the stated main result is false and gave a counterexample instead of a proof, which the rubric scores near zero.
An audit found that Astra was right about the root as posed on three of them: on two the builder had dropped a hypothesis or changed a convention, and on the third the root, like the paper's theorem, admits a degenerate case; on the fourth it rejects an exact reading of a step the paper uses as an approximation.
We keep the original scores and report the audit, since automatically built trees will contain some misstated problems.
Figure~\ref{fig:scatter} compares the two strongest models paper by paper.
On the four disputed papers the judge, finding almost none of the paper's derivation, gives Astra's root answer a weighted whole-paper score of 0.07 on average (0.05--0.09).
A keyword search of the judge's explanations flags these four cases among the 400 (paper, model) pairs, plus two Sonnet~5 pairs that are not refutations of the root: on 2609.17914 Sonnet~5 finds a counterexample to an intermediate lemma of its own proof, and on 2609.20724 the matches refer to a minimal-counterexample proof technique.
We checked the four objections against the root statements and the papers with LLM assistance; this was not an audit by domain experts.
For 2609.21840, the paper's width-hierarchy corollary requires adaptive width at least two, while the root's final comparison omits that condition; complement-of-singletons hypergraphs have adaptive and fractional hypertree widths tending to one and disprove the unrestricted logarithmic factor (the objection is correct about the root as posed).
For 2609.10859, the root uses exact vanishing of the vertical kernel where the paper uses vanishing modulo base forms; a regular example satisfies the root's compatibility equations but its invariant algebra is not preserved by the supplied vector field (correct about the root as posed).
For 2609.04992, an admissible continuous-density example has the same second moment as the proposed fractional diffusion equation but a different fourth moment, so the exact reduction asserted by the root does not hold; the paper imposes the same closure as an ansatz, so this objection concerns an exact reading of a phenomenological step.
For 2609.05384, the root, following the paper's main theorem, quantifies over all $n,k,m$ with $m\le n/4$ and $m\le k^{1+\alpha}$, which admits $k=1$; there the displayed sum over $1\le d\le k-1$ is empty while the counted family is not (for $n=4$, $k=m=1$ it has four sets), so the stated estimate fails in a degenerate case that the paper's asymptotic notation leaves implicit (correct about the root as posed).
The other models repaired the logarithmic factor, adopted the relative kernel, added a preservation assumption, proceeded with the closure, or read the counting estimate asymptotically in $k$ (GPT-5.6 Sol sets $k=1$ aside explicitly).
A direct scan of all 400 root answers (rather than the judge rationales) also finds whole-task rejections of 2609.10859 by GPT-5.6 Terra and Luna on a different, degree-convention argument, and partial objections embedded in otherwise affirmative answers (Astra on eight further papers, Opus~5.5 and Sol on two, Terra and Luna on one), so refutation is not exclusive to Astra.
On 2609.08870 (GPT-6 Astra, GPT-5.6 Sol and Terra) and 2609.12520 (Astra, Opus~5.5 and GPT-5.6 Luna), three models each object to the same part of the root, which may therefore be partly misstated; these answers otherwise carry out the derivation and score 0.53--0.73 on the whole paper (Table~\ref{tab:perpaper-root}), so, like the other partial objections, they are not excluded below.
No score was changed, and the objections beyond the four audited cases were not verified.

\paragraph{Excluding the disputed papers.}
We also exclude the complete trees of the three misstated roots (2609.21840, 2609.10859 and 2609.05384), then all four disputed roots (adding 2609.04992), which leaves 37 and 36 papers.
These subsets were chosen after observing objections and are diagnostic sensitivities, not new benchmark definitions; the remaining problems have not been certified correct.
The Opus--Astra whole-paper difference falls from $+0.075$ ($[+0.021,+0.136]$) to $+0.044$ ($[-0.002,+0.096]$) and $+0.027$ ($[-0.009,+0.061]$), respectively.
On the latter subset, their composition gaps ($\Rfull - \Rroot$) remain $0.372$ ($[0.306,0.441]$) and $0.392$ ($[0.329,0.459]$).
Thus the separation between the two leading models is sensitive to the audited cases, whereas the composition gaps remain substantial.
Resampling within each field on the full benchmark preserves the Opus--Astra mean difference ($+0.075$), with interval $[+0.025,+0.133]$.
All intervals are conditional on the retained scores and do not include reference, builder or judge uncertainty.
The horizon under the same exclusions is in Appendix~\ref{app:horizon}.

\subsection{Harnesses and failures}
Each lab's models ran in their own agent harness, so comparisons are between model and harness together; the two families also use the Python tool very differently (Appendix~\ref{app:behaviour}).
Failed answers are kept and scored as they are, which matters mainly for GPT-5 nano and, on the first 20 papers, GPT-5 (Appendix~\ref{app:failures}).

\subsection{Correctness that credits any valid route}
\label{app:cj}
\rev{The main score measures how much of the paper's own derivation an answer reproduces, so a correct answer by another route, or a correct objection to a misstated problem, can score low.
We therefore re-graded answers with a judge that ignores the route and asks only whether each requested result is established.}

\paragraph{Design.}
\rev{For each problem, GPT-6 Astra first lists the results the problem asks for, reading the problem statement alone, so all answers to a node are graded against the same checklist.
A judge then sees the problem, the checklist, the source paper (to check facts, not as an answer key) and one answer, blind to the model, and marks each item established, partly established, not established, or a justified objection; any valid route earns full credit, and so does a correct objection to the statement.
No reference solution is shown.
Two judges from different labs, GPT-6 Astra (through Codex) and Claude Sonnet~5, graded the whole-paper answers of the ten models on the original four papers of Appendix~\ref{app:judge} (each judge grading every answer twice; we report Astra's stability below), and Astra graded all 410 answers at the 41 intermediate nodes of the same papers.
A judgment counts only if its session ended cleanly and the judge saw the whole answer; 16 answers failed this check at first (one of them twice) and were judged again.}

\begin{figure}[h]
  \centering
  \includegraphics[width=\linewidth]{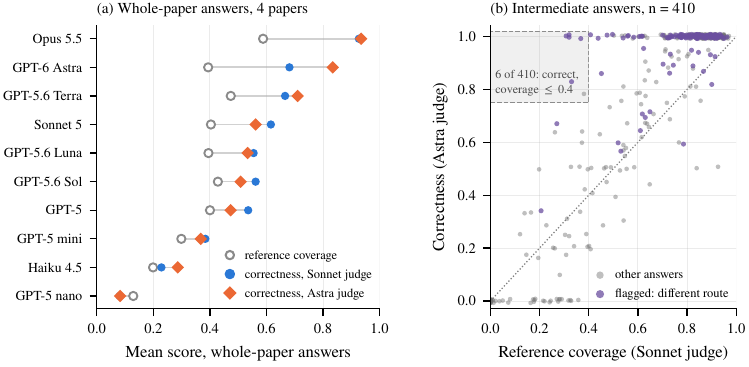}
  \caption{\rev{\textbf{Correctness that credits any valid route, against reference coverage} (four papers). (a)~Whole-paper answers: reference coverage under the Sonnet~5 judge (open circles) and correctness under the Sonnet~5 (blue circles) and GPT-6 Astra (orange diamonds) correctness judges; models are ordered by mean correctness. (b)~All 410 answers at the 41 intermediate nodes: correctness (Astra judge) against Sonnet-judged coverage; purple marks answers flagged as taking a different route, and the box marks answers judged correct ($\geq 0.75$) with coverage $\leq 0.4$.}}
  \label{fig:cj}
\end{figure}

\paragraph{Results.}
\rev{The GPT-6 Astra judge is stable across repeated runs (test--retest weighted $\kappa = 0.97$), and the two judges agree closely (answer-level Pearson 0.95; model rankings Spearman 0.99).
Against reference coverage the model order is close except for one model: without GPT-6 Astra the Spearman correlations of the nine models are 0.92--0.97 for both correctness judges against both coverage judges, and Opus~5.5 is first under every score (Table~\ref{tab:cj}, Figure~\ref{fig:cj}a).
GPT-6 Astra is second under both correctness judges but fourth to seventh under coverage, mostly because of one paper (2609.19623) on which both judges give its alternative route full credit while coverage gives 0.38; Opus~5.5's answer there shows the same pattern (1.00 against 0.46).
On the one whole-paper objection in this four-paper set (Astra's answer to 2609.04992, Appendix~\ref{app:disputed}), the judges split: Astra credits it as a justified objection while Sonnet rejects it (0.59 against 0.06).
At the intermediate nodes the two scores order the models almost identically (Spearman 0.93 against Sonnet-judged and 0.98 against Sol-judged coverage), and only 6 of the 410 answers are judged correct ($\geq 0.75$) while covering at most 0.4 of the reference, five of them flagged as different routes (Figure~\ref{fig:cj}b).
Where we rank models, the Table~\ref{tab:ladder} score is therefore best read as reference-route coverage, with the Opus--Astra order its least stable comparison.}

\paragraph{Limits.}
\rev{This check uses LLM judges rather than domain experts (expert ratings: Appendix~\ref{app:experts}) and covers only four papers.
GPT-6 Astra also judges its own answers, rating them 0.15 higher than Sonnet~5 does, mostly because of the objection on 2609.04992 above.
Finally, the checklist weights every requested result equally, so an answer that proves the easier parts and skips the main theorem scores higher than under reference coverage (on 2609.15071, 0.67--0.79 against about 0.3 for three models).}

\begin{table}[h]
  \caption{\rev{\textbf{Reference coverage and correctness, whole-paper answers} (means over four papers). Coverage is the main score under the Sonnet~5 and the GPT-5.6 Sol judge; correctness credits any valid route and is graded by Claude Sonnet~5 and by GPT-6 Astra. Rows are ordered by mean correctness, as in Figure~\ref{fig:cj}.}}
  \label{tab:cj}
  \centering\small
  \begin{tabular}{lrrrr}
    \toprule
    & \multicolumn{2}{c}{Reference coverage} & \multicolumn{2}{c}{Correctness} \\
    Model & Sonnet judge & Sol judge & Sonnet judge & Astra judge \\
    \midrule
    Opus 5.5 & 0.588 & 0.657 & 0.927 & 0.935 \\
    GPT-6 Astra & 0.394 & 0.437 & 0.681 & 0.835 \\
    GPT-5.6 Terra & 0.474 & 0.492 & 0.666 & 0.710 \\
    Sonnet 5 & 0.404 & 0.412 & 0.616 & 0.562 \\
    GPT-5.6 Luna & 0.395 & 0.438 & 0.555 & 0.534 \\
    GPT-5.6 Sol & 0.428 & 0.432 & 0.562 & 0.509 \\
    GPT-5 & 0.400 & 0.403 & 0.535 & 0.474 \\
    GPT-5 mini & 0.299 & 0.283 & 0.384 & 0.368 \\
    Haiku 4.5 & 0.199 & 0.203 & 0.229 & 0.286 \\
    GPT-5 nano & 0.129 & 0.124 & 0.081 & 0.082 \\
    \bottomrule
  \end{tabular}
\end{table}

%% file: tables/judge_swap.tex
\begin{tabular}{lrrrrr}
\toprule
Model & $n$ & Sonnet judge & Sol judge & diff & Pearson \\
\midrule
Opus 5.5 & 361 & 0.789 & 0.841 & -0.052 & 0.92 \\
GPT-6 Astra & 361 & 0.738 & 0.778 & -0.040 & 0.95 \\
GPT-5.6 Sol & 361 & 0.732 & 0.773 & -0.042 & 0.93 \\
Sonnet 5 & 361 & 0.710 & 0.744 & -0.034 & 0.94 \\
GPT-5.6 Luna & 361 & 0.702 & 0.756 & -0.054 & 0.94 \\
GPT-5.6 Terra & 361 & 0.722 & 0.775 & -0.053 & 0.92 \\
GPT-5 & 361 & 0.637 & 0.670 & -0.032 & 0.92 \\
GPT-5 mini & 361 & 0.613 & 0.634 & -0.021 & 0.93 \\
Haiku 4.5 & 361 & 0.446 & 0.472 & -0.026 & 0.94 \\
GPT-5 nano & 361 & 0.279 & 0.297 & -0.018 & 0.94 \\
\bottomrule
\end{tabular}

%% file: tables/builder_ablation.tex
\begin{table}[!htbp]
  \caption{\rev{\textbf{The same models on trees from two builders} (one paper per field: 2609.15071, 2609.10823, 2609.04992, 2609.19623). Each cell gives the value on the Opus~5.5-built tree / the GPT-6 Astra-built tree of the same paper. Whole-paper score and decomposition deficit $D$ are means over the four papers; the horizon (steps) is the continuous fit pooled over them, in each builder's own steps.}}
  \label{tab:builder}
  \centering\small
  \begin{tabular}{lccc}
  \toprule
  model & whole-paper score & horizon (steps) & deficit $D$ \\
  \midrule
  Claude Opus~5.5 & 0.59 / 0.43 & 25.5 / 26.3 & 0.119 / 0.149 \\
  GPT-6 Astra & 0.39 / 0.39 & 16.8 / 30.0 & 0.145 / 0.153 \\
  GPT-5.6 Sol & 0.43 / 0.38 & 15.3 / 23.9 & 0.150 / 0.166 \\
  Claude Sonnet~5 & 0.40 / 0.32 & 14.0 / 18.1 & 0.167 / 0.189 \\
  GPT-5 & 0.40 / 0.32 & \phantom{0}9.2 / 14.0 & 0.244 / 0.223 \\
  \bottomrule
  \end{tabular}
\end{table}

%% file: sections/rl_pilot_appendix.tex
\section{Curriculum RL: full setup, controls and diagnostics}
\label{app:rl}
\ifrtarxiv
This appendix gives the details behind Section~\ref{sec:rl}: the full setup, the comparison of Curriculum RL and Batch RL by height and judge, controls on what the gain is, the outside benchmarks, the diagnosis of Batch RL's plateau, related work and limits.
\else
The trees give graded problems at every size, so they can also serve as a training environment, and their structure suggests a training order: Curriculum RL trains bottom-up, from atomic steps to larger composite problems.
We ask two questions.
Does training on the problems of some papers transfer to larger problems of other papers, and to benchmarks outside \RTree?
And does the order of training matter: at the same budget, does Curriculum RL beat Batch RL, which trains on all sizes mixed?
We train one model, with one run per method.
\fi

\subsection{Setup}
\label{app:rl-setup}
\paragraph{The base model on the benchmark.}
\rev{An open-weight model, Qwen3.5-9B, answered all problems of the first 20 papers with the same trees, prompt and judge (its own agent harness, thinking on).
Its research horizon is 3.6 steps ($[2.9, 4.5]$), 0.80 times that of Haiku~4.5 on the same 20 papers ($[0.73, 0.88]$), with whole-paper score 0.24 and step score 0.71; the benchmark therefore also places open-weight models on the same scale.}

\paragraph{Training and evaluation.}
\rev{We trained Qwen3.5-9B using low-rank adapters (LoRA) and group-relative policy optimization \citep{shao2024deepseekmath}, which updates the policy by comparing several sampled answers (rollouts) to the same prompt, with the CISPO loss of \citet{minimax2025m1}.
Training used the trees of 20 of the 40 papers, holding out the other 20 and two further trees (a small complexity-theory paper, and a quantum-physics paper from a field absent from training), in a single-turn, tool-free protocol without thinking that differs from the agentic harness of the benchmark.
The reward is a rubric score against the reference solutions of the atomic steps, from a local judge (Qwen3.8-27B), with a length penalty.
We group problems by \emph{height}: the largest number of splits between a problem and an atomic step below it in the tree.
Atomic steps have height zero, a problem split only into atomic steps has height one, and so on; training uses heights zero to three.
Curriculum RL trains on the atomic steps first (176 updates), then on problems of height one, two and three (40, 24 and 16 updates).
Batch RL draws problems of all four heights in every update, in proportion to their number (about 72, 16, 8 and 4\% of the prompts), for the same 256 planned updates, with the same data, reward and seed.
Prompts per height are matched only up to whole training segments: Curriculum RL sees 4\% fewer atomic-step prompts, as many at height one, and 12\% and 44\% more at heights two and three.
We fixed the comparison of the two methods when Batch RL had been evaluated only once, after 32 updates.
The statistic fixed in advance is the difference between the methods at the end of training on held-out problems of height one to three pooled, under the local judge, with intervals from a bootstrap over problems: we call it a difference if the 95\% interval excludes zero, and no effect of order if the 90\% interval lies within $\pm 0.02$.
Tree evaluation uses four samples per problem.
The local judge graded the final checkpoints of both methods on all 22 held-out papers, and the checkpoints along the way on eight held-out and eight training papers.
The Sonnet~5 judge of the main benchmark, which training never saw, graded the final checkpoints of both methods on all 22 held-out papers, the base model and earlier Curriculum RL checkpoints on eight of the held-out papers, and the base model and Curriculum RL's 192-update checkpoint on the eight training papers.}

\subsection{Curriculum RL against Batch RL, by height and judge}
\label{app:rl-curbat}
\begin{figure}[t]
  \centering
  \includegraphics[width=\linewidth]{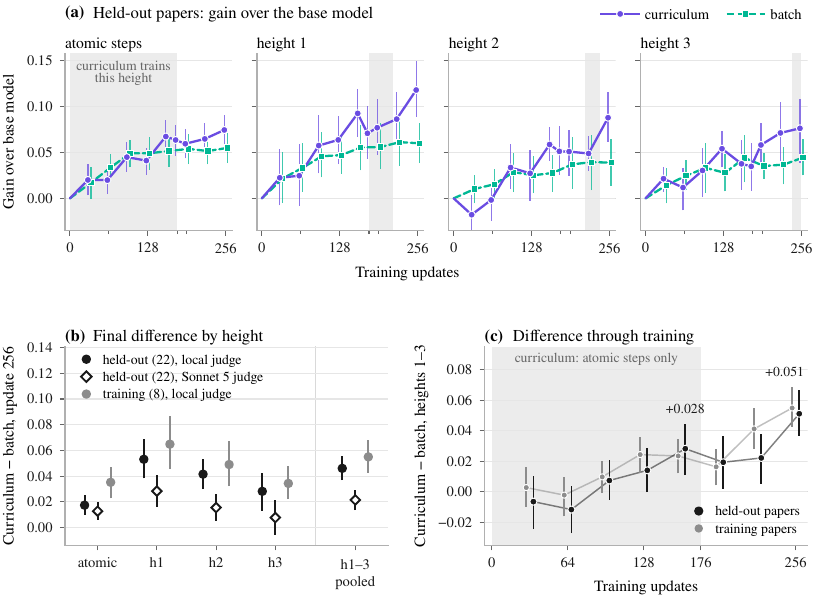}
  \caption{\textbf{Curriculum RL against Batch RL} (Qwen3.5-9B, LoRA, one seed per method; 256 planned updates, of which Curriculum RL applied 240).
  (a)~Gain over the base model on the eight held-out papers, by problem height, at every evaluated checkpoint, under the local judge that gave the training reward; shading marks the updates in which Curriculum RL trains that height; bars are 95\% bootstrap intervals over problems.
  (b)~Curriculum minus batch at the end of training, by height: the local judge on all 22 held-out papers (black) and on eight training papers (gray), and the Sonnet~5 judge on the same held-out answers (open diamonds). For the 22 held-out papers under the local judge, the pooled value for heights one to three is the statistic fixed in advance.
  (c)~Curriculum minus batch at the same update, heights one to three pooled, local judge, on the eight held-out and eight training papers of (a).}
  \label{fig:rl_curbat}
\end{figure}

The comparison fixed in advance covers all 22 held-out papers (284 problems of height one to three; Figure~\ref{fig:rl_curbat}b).
Under the local judge Curriculum RL ends ahead of Batch RL by $+0.046$ ($[0.037, 0.056]$; higher on 217 of the 284 problems and on 20 of the 22 papers): $+0.053$ ($[0.038, 0.069]$), $+0.041$ ($[0.030, 0.053]$) and $+0.028$ ($[0.013, 0.042]$) at heights one, two and three, and $+0.017$ ($[0.010, 0.025]$) on atomic steps.
By the rule fixed in advance this is a difference.
The local judge also gave the training reward, so Sonnet~5 judged the same answers.
Under Sonnet~5 Curriculum RL's lead is $+0.021$ ($[0.014, 0.030]$; higher on 175 of the 284 problems and on 16 of the 22 papers): $+0.028$ ($[0.016, 0.041]$), $+0.015$ ($[0.005, 0.026]$) and $+0.008$ ($[-0.006, 0.021]$) at heights one, two and three, and $+0.013$ ($[0.006, 0.020]$) on atomic steps.
The eight papers evaluated throughout training and the other 14 agree (Sonnet~5: $+0.020$, $[0.007, 0.033]$, and $+0.022$, $[0.012, 0.032]$; local judge: $+0.051$ and $+0.044$).
Both methods improve on the base model: under the local judge, on the 22 papers and heights one to three pooled, Batch RL by $+0.054$ ($[0.046, 0.063]$) and Curriculum RL by $+0.100$ ($[0.091, 0.110]$); under Sonnet~5, which judged the base model on eight of the papers, Batch RL by $+0.066$ ($[0.052, 0.079]$) there.
On those eight papers we evaluated every checkpoint of both methods (Figure~\ref{fig:rl_curbat}a,c), and Batch RL stops improving after about 160 updates ($+0.006$ from update 160 to 256, $[-0.007, 0.019]$).
At the end of training, Batch RL sits at or slightly below where Curriculum RL stood after its atomic-step stage (final Batch RL minus Curriculum RL at update 176, local judge: $-0.008$, $[-0.021, 0.005]$, on the eight papers and $-0.009$, $[-0.018, -0.0004]$, on all 22; Sonnet~5: $+0.001$, $[-0.012, 0.014]$, on the eight papers).
Curriculum RL's stages on larger problems add to that ($+0.037$, $[0.028, 0.046]$, local judge, 22 papers; $+0.021$, $[0.009, 0.033]$, Sonnet~5, eight papers).
The two judges agree on the direction and disagree on the size: under the independent judge Curriculum RL's lead is about half of that under the judge that gave the reward.
Under the independent judge, the advantage of training bottom-up is thus about 0.02 in score on the larger problems of unseen papers, largest at height one and not distinguishable from zero at height three.
The applied budgets are not exactly equal: a bug when resuming interrupted training jobs discarded 16 of Curriculum RL's 256 planned updates (12 on atomic steps, 4 at height one), and none of Batch RL's, which works against Curriculum RL.

\subsection{What the gain is: transfer controls}
\label{app:rl-transfer}
\begin{figure}[t]
  \centering
  \includegraphics[width=\textwidth]{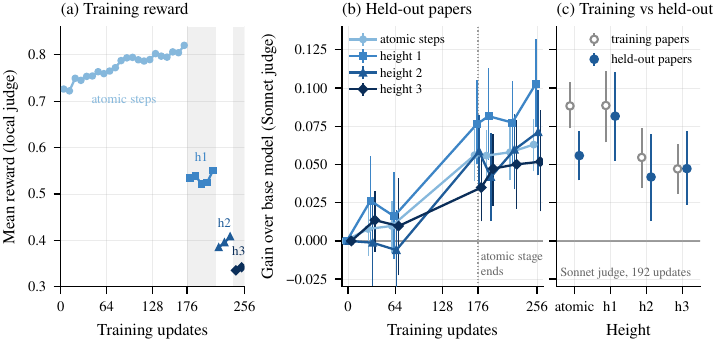}
  \caption{\rev{\textbf{Training on atomic steps transfers to larger problems of unseen papers} (Qwen3.5-9B, LoRA, one seed).
  (a)~Mean reward of each segment's rollouts under the local judge, which gives the training reward. Curriculum RL moves from atomic steps to problems of height one, two and three, so the reward drops when the problems get larger.
  (b)~Gain over the base model on eight held-out papers, by problem height, under the Sonnet~5 judge that training never used; bars are 95\% bootstrap intervals over problems and samples.
  (c)~After 192 updates, the gain on training and on held-out papers (Sonnet~5): the training papers lead clearly only on atomic steps.}}
  \label{fig:rl_training}
\end{figure}

\rev{The training reward on atomic steps rises from 0.73 to 0.82; within each composite stage it rises by about 0.02 or less (from 0.534 to 0.551 at height one, 0.385 to 0.408 at height two) (Figure~\ref{fig:rl_training}a).
At the end of training, Curriculum RL beats the base model on the eight held-out papers at every height under the Sonnet~5 judge: $+0.063$ ($[0.045, 0.080]$) on atomic steps and $+0.103$ ($[0.075, 0.132]$), $+0.071$ ($[0.043, 0.099]$) and $+0.052$ ($[0.019, 0.085]$) on problems of height one, two and three (Figure~\ref{fig:rl_training}b).
On all 22 held-out papers the local judge gives $+0.100$ on heights one to three pooled ($[0.091, 0.110]$; 264 of 284 problems improve).
Every held-out paper improves, including the quantum-physics paper ($+0.110$, $[0.085, 0.137]$).
Three checks bear on what the gain means.
It is mainly transfer: after 192 updates the training papers are ahead of the held-out papers on the atomic steps they were trained on (Sonnet~5: $+0.088$ against $+0.056$), but on larger problems both gain alike (Figure~\ref{fig:rl_training}c).
It is not purely a length or format effect: after 192 updates answers are 1.2 times longer and almost all use a two-pass format (scratch work followed by a clean rewrite), yet held-out gains remain after controlling for both (the weakest, on problems of height two and above, moves from $+0.047$ to $+0.029$, $[0.000, 0.056]$).
It comes mostly from the atomic-step stage: training on atomic steps alone already lifts the larger problems of unseen papers (Sonnet~5, after 176 updates: $+0.076$, $+0.058$ and $+0.035$ on heights one to three).
The composite stages add $+0.037$ ($[0.028, 0.046]$, local judge, 22 papers); Batch RL, trained for as long on problems of all sizes, ends level with Curriculum RL's atomic-step stage (Appendix~\ref{app:rl-curbat}), so the extra updates alone do not explain this.}

\subsection{Outside benchmarks}
\label{app:rl-bench}
\begin{figure}[t]
  \centering
  \includegraphics[width=0.8\textwidth]{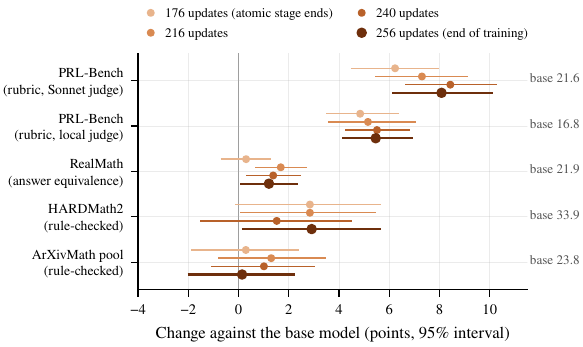}
  \caption{\rev{\textbf{Outside benchmarks}: change against the base model at four checkpoints of Curriculum RL (in percentage points; 95\% bootstrap intervals over papers for PRL-Bench and over items otherwise; base-model scores at right). The checkpoint at the end of training (256 planned updates, 240 applied) was fixed in advance as the one to report.}}
  \label{fig:rl_bench}
\end{figure}

\rev{We also evaluated Curriculum RL's checkpoints on four public research-level benchmarks that are independent of our trees (Figure~\ref{fig:rl_bench}; single-turn, without thinking).
On PRL-Bench \citep{miao2026prlbench}, research physics tasks graded against expert rubrics, the trained model gains $+5.5$ points under the local judge ($[4.1, 7.0]$; base 16.8) and $+8.1$ under Sonnet~5, which graded two of the four samples per task ($[6.1, 10.1]$; base 21.6).
Benchmarks graded by the final answer gain less: RealMath \citep{zhang2025realmath}, answers to theorems from arXiv papers, $+1.2$ ($[0.1, 2.4]$; base 21.9); HARDMath2 \citep{roggeveen2025hardmath2}, graduate applied mathematics whose answer formulas are checked numerically against the reference, $+2.9$ ($[0.1, 5.7]$; base 33.9).
The rule-checked ArXivMath pool \citep{dekoninck2026matharena} does not change ($+0.1$, $[-2.0, 2.2]$; base 23.8), showing no detectable loss on this general mathematics pool.
Answers to PRL-Bench became about 1.5 times longer, which rubric grading may reward; for the answer-checked benchmarks, grading itself does not reward length.}
At the end of training, Batch RL gains less on PRL-Bench under the local judge ($+3.9$, $[2.5, 5.5]$; Curriculum RL is ahead by $+1.6$, $[0.4, 2.9]$) and does not differ from Curriculum RL on the three answer-checked benchmarks (curriculum minus batch: RealMath $+0.4$, $[-0.8, 1.6]$; HARDMath2 $+0.4$, $[-1.9, 2.8]$; ArXivMath pool $+0.9$, $[-1.2, 2.9]$).
Under Sonnet~5, on the same two samples per task as above, Batch RL gains $+6.3$ on PRL-Bench ($[4.5, 8.2]$) and Curriculum RL's lead is $+1.8$ ($[-0.1, 3.6]$).

\begin{table}[t]
  \centering
  \caption{\textbf{Outside benchmarks during training} (points; 95\% bootstrap intervals over papers for PRL-Bench and over items otherwise).
  Updates 176, 216 and 240 end Curriculum RL's stages at heights zero, one and two; PRL-Bench under the local judge (four samples per task) and Sonnet~5 (samples one and two).
  Batch RL's checkpoints at these updates were evaluated with the settings of the other runs on the SDSC Expanse AI Resource.}
  \label{tab:rl_bench_matched}
  \small
  \resizebox{\ifdim\width>\linewidth\linewidth\else\width\fi}{!}{\input{tables/rl_bench_matched_table}}
\end{table}

To follow both methods during training, we also evaluated Batch RL at the ends of Curriculum RL's stages (updates 176, 216 and 240; Table~\ref{tab:rl_bench_matched}); re-evaluating its final checkpoint in the same way reproduces the original run (PRL-Bench under the local judge, $+0.01$, $[-1.19, 1.15]$).
Curriculum RL is ahead on PRL-Bench at all four checkpoints under both judges: by $1.3$ to $1.9$ points under the local judge, where the 95\% interval excludes zero at all but update 240, and by $0.7$ to $2.1$ points under Sonnet~5, where it excludes zero only at update 240 ($+2.1$, $[0.4, 3.7]$).
On the answer-checked benchmarks the two methods do not differ consistently: the ArXivMath pool favors Curriculum RL at every checkpoint, clearly only at update 216 ($+3.1$, $[1.1, 5.1]$); HARDMath2 favors Batch RL at update 176 ($-2.8$, $[-5.7, 0.0]$) and neither method later; RealMath shows no difference.
Batch RL stays slightly below the base model on the ArXivMath pool at every checkpoint ($-1.8$ to $-0.7$ points; every interval includes zero).

\subsection{Why Batch RL falls behind}
\label{app:rl-mechanism}
\begin{figure}[!t]
  \centering
  \includegraphics[width=0.92\linewidth]{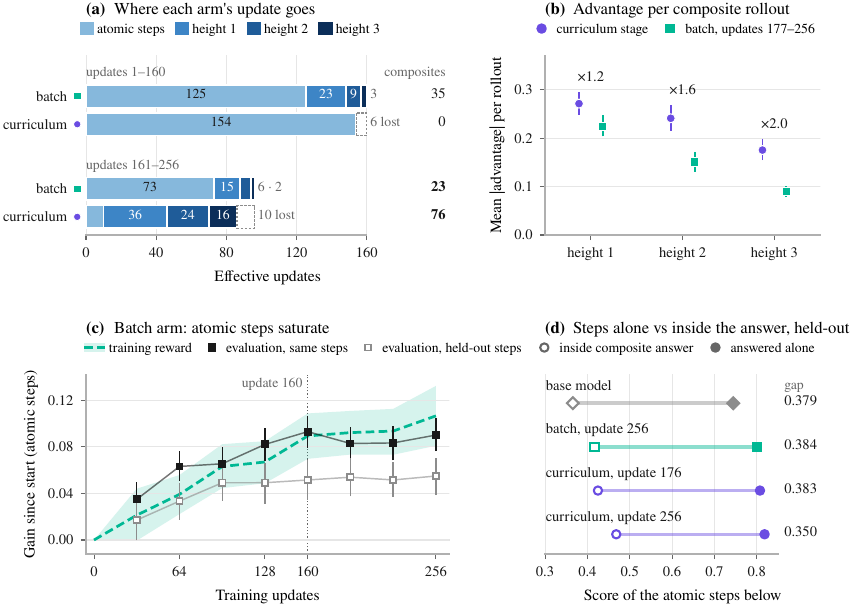}
  \caption{\textbf{Why Batch RL stops improving} (training logs and evaluations under the local judge).
  (a)~Where the updates go, before and after update 160. For Batch RL each update is split across heights by their share of the summed absolute advantage times answer length; for Curriculum RL the applied updates are counted, and dashed outlines mark the 16 updates discarded by the job-resume bug; the narrow unlabelled segment of Curriculum RL after update 160 is its last 10 applied updates on atomic steps. The column at the right counts updates on problems of height one to three.
  (b)~Mean absolute advantage of a rollout on the same problems of height one to three, in Curriculum RL's single-height stages and in Batch RL's last 80 updates, with their ratio.
  (c)~Batch RL, atomic steps: the training reward on the atomic steps of the eight evaluated training papers relative to the start (dashed; band: 95\% interval), and the evaluation of those same steps (filled) and of the atomic steps of the eight held-out papers (open) as gain over the base model.
  (d)~Atomic steps answered alone and inside a composite answer, on the eight held-out papers, heights one to three pooled: the score of a composite problem's atomic steps answered on their own (filled) and inside the answer to that composite problem (open).}
  \label{fig:rl_mechanism}
\end{figure}

Figure~\ref{fig:rl_mechanism} uses the training logs; every score in it is from the local judge, so it describes the larger of the two differences.
Atomic steps are learned first and then saturate: in Batch RL the evaluation of the trained atomic steps does not change after 160 updates ($-0.003$, $[-0.013, 0.008]$), while the training reward on them still rises slightly (Figure~\ref{fig:rl_mechanism}c).
From then on gains have to come from the larger problems, and there the methods differ in two ways.
Batch RL spends about three quarters of every update on atomic steps: of its last 96 updates the equivalent of 23 go to problems of height one to three, against 76 in Curriculum RL (Figure~\ref{fig:rl_mechanism}a).
And Curriculum RL's updates on larger problems carry a stronger signal.
To form each rollout's update weight (its advantage), the trainer divides its reward difference from the prompt mean by the reward standard deviation over the whole batch.
Mixing heights inflates that standard deviation because atomic steps score much higher than larger problems, so even with the same spread of rewards within a prompt, the mean absolute advantage is 1.2 ($[1.06, 1.38]$), 1.6 ($[1.34, 1.92]$) and 2.0 ($[1.62, 2.40]$) times larger at heights one, two and three in Curriculum RL's single-height stages than in Batch RL's last 80 updates (Figure~\ref{fig:rl_mechanism}b).
This account is incomplete.
Height one has the largest final difference but nearly the same budget in both methods (the equivalent of 38 updates in Batch RL, 36 applied in Curriculum RL).
Part of the difference is there after 160 updates, when Curriculum RL has trained on atomic steps only ($+0.028$, $[0.011, 0.045]$, eight held-out papers; Figure~\ref{fig:rl_curbat}c), and it grows to its final size only in the stages at heights two and three.
Neither method closes the gap between answering atomic steps alone and inside a composite answer (Figure~\ref{fig:rl_mechanism}d).
On the eight held-out papers, the atomic steps beneath a composite problem score 0.38 higher when answered on their own than inside the composite answer for the base model, for Batch RL and for Curriculum RL after its atomic-step stage alike, and 0.35 higher at the end of Curriculum RL.
Training raises all heights together and leaves most of the difficulty of composing in place.

\subsection{Related work}
Whether ordering problems from easy to hard helps reinforcement learning of language models is not settled.
Easy-to-hard schedules improve the reasoning of small models \citep{parashar2025e2h}, as do curricula that adapt to the model \citep{chen2025sec} and training on short problems composed into longer chains \citep{motwani2025h1}.
On synthetic arithmetic and logic tasks, by contrast, ordering by difficulty shows no robust advantage over random sampling \citep{mordig2026rethinking}, and in a synthetic knowledge-graph environment uniform mixing beats staged curricula at a fixed budget \citep{zhu2026depthcomplexity}.
Training on mixed difficulties can produce an easy-to-hard progression by itself \citep{huang2026implicit}, and the normalization of rewards can shrink the updates on harder questions \citep{dai2026dgpo}, as the batch-wide normalization does in our Batch RL (Figure~\ref{fig:rl_mechanism}b).
Reinforcement learning can also teach a model to compose skills it already has \citep{yuan2025compose}.
The trees add research problems from real papers, problem sizes counted in the same atomic steps across fields, and evaluation on unseen papers, including one field absent from training.

\subsection{Limits}
These experiments use one 9B model trained with LoRA in a single-turn, tool-free protocol and one run per method, so a difference as small as the one under Sonnet~5 could reflect run-to-run variation.
Re-evaluating Curriculum RL's final checkpoint with new samples shifts the statistic fixed in advance by $-0.008$ ($[-0.021, 0.006]$, eight held-out papers), within its interval, but we made no second training run.
In addition, the local judge that finds the larger difference also gave the training reward, and the two methods did not have identical schedules: Curriculum RL applied 240 of its 256 planned updates and drew more prompts at heights two and three.
We read these results as evidence that the trees provide a transferable training signal and that, at this scale, training bottom-up beats mixing sizes, not as a general result about research capability.

%% file: tables/rl_bench_matched_table.tex
{\setlength{\tabcolsep}{4pt}%
\begin{tabular}{r ccccc}
\toprule
Update & PRL-Bench (local) & PRL-Bench (Sonnet 5) & HARDMath2 & RealMath & ArXivMath \\
\midrule
\multicolumn{6}{l}{\emph{Batch RL minus the base model}} \\
176 & $+2.93$ {\scriptsize $[1.58, 4.48]$} & $+5.55$ {\scriptsize $[3.93, 7.25]$} & $+5.62$ {\scriptsize $[2.91, 8.33]$} & $+1.04$ {\scriptsize $[0.03, 2.08]$} & $-1.30$ {\scriptsize $[-3.40, 0.72]$} \\
216 & $+3.46$ {\scriptsize $[2.13, 5.01]$} & $+5.85$ {\scriptsize $[3.99, 7.62]$} & $+1.92$ {\scriptsize $[-0.66, 4.50]$} & $+1.04$ {\scriptsize $[-0.07, 2.18]$} & $-1.81$ {\scriptsize $[-3.77, 0.14]$} \\
240 & $+4.18$ {\scriptsize $[2.52, 6.15]$} & $+6.36$ {\scriptsize $[4.58, 8.13]$} & $+2.05$ {\scriptsize $[-0.33, 4.50]$} & $+0.44$ {\scriptsize $[-0.64, 1.58]$} & $-0.94$ {\scriptsize $[-2.97, 1.16]$} \\
256 & $+3.90$ {\scriptsize $[2.48, 5.54]$} & $+6.31$ {\scriptsize $[4.46, 8.16]$} & $+2.51$ {\scriptsize $[-0.13, 5.16]$} & $+0.77$ {\scriptsize $[-0.30, 1.88]$} & $-0.72$ {\scriptsize $[-2.82, 1.38]$} \\
\midrule
\multicolumn{6}{l}{\emph{Curriculum RL minus Batch RL at the same update}} \\
176 & $+1.91$ {\scriptsize $[0.96, 2.90]$} & $+0.67$ {\scriptsize $[-0.79, 2.13]$} & $-2.78$ {\scriptsize $[-5.69, 0.00]$} & $-0.74$ {\scriptsize $[-1.88, 0.40]$} & $+1.59$ {\scriptsize $[-0.43, 3.69]$} \\
216 & $+1.69$ {\scriptsize $[0.50, 2.87]$} & $+1.44$ {\scriptsize $[-0.13, 3.00]$} & $+0.93$ {\scriptsize $[-1.52, 3.37]$} & $+0.64$ {\scriptsize $[-0.50, 1.78]$} & $+3.11$ {\scriptsize $[1.09, 5.14]$} \\
240 & $+1.34$ {\scriptsize $[-0.10, 2.64]$} & $+2.07$ {\scriptsize $[0.42, 3.72]$} & $-0.53$ {\scriptsize $[-3.31, 2.18]$} & $+0.94$ {\scriptsize $[-0.24, 2.12]$} & $+1.96$ {\scriptsize $[-0.22, 4.13]$} \\
256 & $+1.56$ {\scriptsize $[0.36, 2.90]$} & $+1.77$ {\scriptsize $[-0.13, 3.63]$} & $+0.40$ {\scriptsize $[-1.92, 2.78]$} & $+0.44$ {\scriptsize $[-0.77, 1.61]$} & $+0.87$ {\scriptsize $[-1.16, 2.90]$} \\
\bottomrule
\end{tabular}}

%% file: tables/trees.tex
\begin{tabular}{llrrrr}
\toprule
Category & Paper & Nodes & Leaves & Max depth & Lineages \\
\midrule
\texttt{stat-mech} & 2609.04668 & 54 & 38 & 6 & 38 \\
\texttt{stat-mech} & 2609.04992 & 39 & 26 & 4 & 26 \\
\texttt{stat-mech} & 2609.05247 & 51 & 36 & 4 & 36 \\
\texttt{stat-mech} & 2609.07496 & 54 & 38 & 5 & 38 \\
\texttt{stat-mech} & 2609.08870 & 34 & 24 & 4 & 24 \\
\texttt{stat-mech} & 2609.09593 & 32 & 22 & 4 & 22 \\
\texttt{stat-mech} & 2609.10106 & 39 & 27 & 4 & 27 \\
\texttt{stat-mech} & 2609.12520 & 29 & 19 & 4 & 19 \\
\texttt{stat-mech} & 2609.16821 & 40 & 28 & 6 & 28 \\
\texttt{stat-mech} & 2609.17678 & 55 & 38 & 5 & 38 \\
\texttt{cs.CC} & 2609.05874 & 27 & 18 & 4 & 18 \\
\texttt{cs.CC} & 2609.06371 & 34 & 23 & 5 & 23 \\
\texttt{cs.CC} & 2609.10233 & 29 & 20 & 4 & 20 \\
\texttt{cs.CC} & 2609.10289 & 25 & 17 & 3 & 17 \\
\texttt{cs.CC} & 2609.12669 & 39 & 27 & 5 & 27 \\
\texttt{cs.CC} & 2609.17914 & 14 & 9 & 3 & 9 \\
\texttt{cs.CC} & 2609.18020 & 57 & 36 & 4 & 36 \\
\texttt{cs.CC} & 2609.18692 & 98 & 67 & 6 & 67 \\
\texttt{cs.CC} & 2609.19623 & 36 & 24 & 4 & 24 \\
\texttt{cs.CC} & 2609.21840 & 21 & 15 & 3 & 15 \\
\texttt{hep-th} & 2609.06363 & 61 & 42 & 4 & 42 \\
\texttt{hep-th} & 2609.10272 & 43 & 30 & 4 & 30 \\
\texttt{hep-th} & 2609.10823 & 36 & 25 & 4 & 25 \\
\texttt{hep-th} & 2609.10859 & 186 & 130 & 6 & 130 \\
\texttt{hep-th} & 2609.11417 & 51 & 35 & 4 & 35 \\
\texttt{hep-th} & 2609.14689 & 46 & 31 & 6 & 31 \\
\texttt{hep-th} & 2609.16146 & 69 & 45 & 5 & 45 \\
\texttt{hep-th} & 2609.16164 & 131 & 89 & 6 & 89 \\
\texttt{hep-th} & 2609.16400 & 37 & 27 & 4 & 27 \\
\texttt{hep-th} & 2609.17342 & 29 & 20 & 4 & 20 \\
\texttt{math.CO} & 2609.05384 & 47 & 31 & 4 & 31 \\
\texttt{math.CO} & 2609.05848 & 80 & 53 & 5 & 53 \\
\texttt{math.CO} & 2609.07285 & 64 & 43 & 5 & 43 \\
\texttt{math.CO} & 2609.15071 & 28 & 19 & 3 & 19 \\
\texttt{math.CO} & 2609.15133 & 87 & 63 & 5 & 63 \\
\texttt{math.CO} & 2609.15201 & 68 & 46 & 6 & 46 \\
\texttt{math.CO} & 2609.15270 & 49 & 33 & 4 & 33 \\
\texttt{math.CO} & 2609.15715 & 34 & 23 & 4 & 23 \\
\texttt{math.CO} & 2609.20724 & 59 & 40 & 5 & 40 \\
\texttt{math.CO} & 2609.21645 & 53 & 35 & 4 & 35 \\
\midrule
Total & 40 papers & 2065 & 1412 & & 1412 \\
\bottomrule
\end{tabular}

%% file: tables/perpaper_root.tex
\begin{tabular}{llrrrrrrrrrr}
\toprule
Cat. & Paper & Opus & Astra & Sol & Son. & Luna & Terra & GPT-5 & mini & Haiku & nano \\
\midrule
\texttt{stat-mech} & 2609.04668 & 0.86 & 0.79 & 0.76 & 0.79 & 0.78 & 0.73 & 0.74 & 0.58 & 0.45 & 0.29 \\
\texttt{stat-mech} & 2609.04992 & 0.76 & 0.09 & 0.47 & 0.48 & 0.43 & 0.70 & 0.54 & 0.27 & 0.17 & 0.20 \\
\texttt{stat-mech} & 2609.05247 & 0.84 & 0.78 & 0.73 & 0.81 & 0.68 & 0.65 & 0.52 & 0.60 & 0.30 & 0.00 \\
\texttt{stat-mech} & 2609.07496 & 0.82 & 0.74 & 0.75 & 0.80 & 0.75 & 0.70 & 0.62 & 0.73 & 0.47 & 0.23 \\
\texttt{stat-mech} & 2609.08870 & 0.74 & 0.73 & 0.70 & 0.66 & 0.62 & 0.55 & 0.67 & 0.45 & 0.35 & 0.33 \\
\texttt{stat-mech} & 2609.09593 & 0.82 & 0.68 & 0.73 & 0.73 & 0.65 & 0.68 & 0.71 & 0.66 & 0.48 & 0.00 \\
\texttt{stat-mech} & 2609.10106 & 0.83 & 0.88 & 0.79 & 0.83 & 0.74 & 0.75 & 0.71 & 0.55 & 0.38 & 0.38 \\
\texttt{stat-mech} & 2609.12520 & 0.64 & 0.66 & 0.58 & 0.65 & 0.53 & 0.49 & 0.48 & 0.39 & 0.37 & 0.17 \\
\texttt{stat-mech} & 2609.16821 & 0.85 & 0.80 & 0.73 & 0.77 & 0.72 & 0.66 & 0.00 & 0.62 & 0.55 & 0.15 \\
\texttt{stat-mech} & 2609.17678 & 0.68 & 0.65 & 0.60 & 0.58 & 0.56 & 0.50 & 0.44 & 0.40 & 0.27 & 0.00 \\
\texttt{cs.CC} & 2609.05874 & 0.49 & 0.38 & 0.22 & 0.24 & 0.23 & 0.21 & 0.19 & 0.26 & 0.12 & 0.11 \\
\texttt{cs.CC} & 2609.06371 & 0.60 & 0.77 & 0.58 & 0.39 & 0.53 & 0.52 & 0.33 & 0.24 & 0.30 & 0.13 \\
\texttt{cs.CC} & 2609.10233 & 0.62 & 0.69 & 0.59 & 0.54 & 0.49 & 0.51 & 0.36 & 0.31 & 0.25 & 0.00 \\
\texttt{cs.CC} & 2609.10289 & 0.65 & 0.75 & 0.62 & 0.40 & 0.62 & 0.56 & 0.31 & 0.30 & 0.20 & 0.01 \\
\texttt{cs.CC} & 2609.12669 & 0.40 & 0.35 & 0.38 & 0.32 & 0.50 & 0.33 & 0.25 & 0.23 & 0.17 & 0.02 \\
\texttt{cs.CC} & 2609.17914 & 0.60 & 0.74 & 0.42 & 0.30 & 0.34 & 0.27 & 0.29 & 0.24 & 0.15 & 0.00 \\
\texttt{cs.CC} & 2609.18020 & 0.21 & 0.44 & 0.22 & 0.21 & 0.22 & 0.23 & 0.19 & 0.14 & 0.15 & 0.17 \\
\texttt{cs.CC} & 2609.18692 & 0.35 & 0.52 & 0.42 & 0.30 & 0.36 & 0.37 & 0.23 & 0.09 & 0.14 & 0.20 \\
\texttt{cs.CC} & 2609.19623 & 0.46 & 0.38 & 0.17 & 0.11 & 0.14 & 0.17 & 0.10 & 0.11 & 0.07 & 0.10 \\
\texttt{cs.CC} & 2609.21840 & 0.62 & 0.08 & 0.33 & 0.29 & 0.29 & 0.32 & 0.26 & 0.23 & 0.16 & 0.10 \\
\texttt{hep-th} & 2609.06363 & 0.70 & 0.69 & 0.50 & 0.49 & 0.46 & 0.48 & 0.40 & 0.36 & 0.33 & 0.31 \\
\texttt{hep-th} & 2609.10272 & 0.81 & 0.70 & 0.68 & 0.61 & 0.67 & 0.61 & 0.52 & 0.54 & 0.27 & 0.21 \\
\texttt{hep-th} & 2609.10823 & 0.83 & 0.83 & 0.76 & 0.73 & 0.71 & 0.74 & 0.69 & 0.58 & 0.34 & 0.00 \\
\texttt{hep-th} & 2609.10859 & 0.67 & 0.07 & 0.46 & 0.57 & 0.05 & 0.05 & 0.27 & 0.25 & 0.28 & 0.23 \\
\texttt{hep-th} & 2609.11417 & 0.73 & 0.68 & 0.60 & 0.61 & 0.58 & 0.51 & 0.48 & 0.44 & 0.34 & 0.00 \\
\texttt{hep-th} & 2609.14689 & 0.69 & 0.50 & 0.57 & 0.51 & 0.54 & 0.48 & 0.42 & 0.37 & 0.27 & 0.01 \\
\texttt{hep-th} & 2609.16146 & 0.80 & 0.61 & 0.69 & 0.61 & 0.66 & 0.63 & 0.47 & 0.54 & 0.29 & 0.36 \\
\texttt{hep-th} & 2609.16164 & 0.78 & 0.59 & 0.59 & 0.53 & 0.57 & 0.54 & 0.53 & 0.36 & 0.26 & 0.01 \\
\texttt{hep-th} & 2609.16400 & 0.81 & 0.65 & 0.66 & 0.55 & 0.67 & 0.61 & 0.45 & 0.42 & 0.30 & 0.00 \\
\texttt{hep-th} & 2609.17342 & 0.82 & 0.70 & 0.70 & 0.78 & 0.72 & 0.61 & 0.64 & 0.51 & 0.18 & 0.12 \\
\texttt{math.CO} & 2609.05384 & 0.29 & 0.05 & 0.23 & 0.20 & 0.22 & 0.20 & 0.21 & 0.16 & 0.15 & 0.16 \\
\texttt{math.CO} & 2609.05848 & 0.18 & 0.15 & 0.19 & 0.12 & 0.20 & 0.21 & 0.19 & 0.15 & 0.14 & 0.17 \\
\texttt{math.CO} & 2609.07285 & 0.48 & 0.32 & 0.26 & 0.20 & 0.20 & 0.20 & 0.26 & 0.22 & 0.15 & 0.15 \\
\texttt{math.CO} & 2609.15071 & 0.30 & 0.27 & 0.31 & 0.29 & 0.30 & 0.28 & 0.26 & 0.23 & 0.21 & 0.22 \\
\texttt{math.CO} & 2609.15133 & 0.33 & 0.37 & 0.24 & 0.20 & 0.24 & 0.21 & 0.18 & 0.13 & 0.11 & 0.13 \\
\texttt{math.CO} & 2609.15201 & 0.46 & 0.50 & 0.41 & 0.25 & 0.28 & 0.25 & 0.22 & 0.24 & 0.19 & 0.00 \\
\texttt{math.CO} & 2609.15270 & 0.40 & 0.21 & 0.23 & 0.25 & 0.23 & 0.23 & 0.02 & 0.16 & 0.14 & 0.01 \\
\texttt{math.CO} & 2609.15715 & 0.55 & 0.64 & 0.49 & 0.27 & 0.33 & 0.33 & 0.00 & 0.21 & 0.16 & 0.18 \\
\texttt{math.CO} & 2609.20724 & 0.17 & 0.20 & 0.22 & 0.20 & 0.20 & 0.19 & 0.19 & 0.15 & 0.12 & 0.14 \\
\texttt{math.CO} & 2609.21645 & 0.34 & 0.32 & 0.28 & 0.21 & 0.24 & 0.25 & 0.21 & 0.20 & 0.15 & 0.17 \\
\midrule
& mean & 0.60 & 0.52 & 0.50 & 0.46 & 0.46 & 0.44 & 0.36 & 0.34 & 0.25 & 0.13 \\
\bottomrule
\end{tabular}

%% file: tables/perpaper_leaf.tex
\begin{tabular}{llrrrrrrrrrr}
\toprule
Cat. & Paper & Opus & Astra & Sol & Son. & Luna & Terra & GPT-5 & mini & Haiku & nano \\
\midrule
\texttt{stat-mech} & 2609.04668 & 0.98 & 0.97 & 0.98 & 0.98 & 0.97 & 0.97 & 0.96 & 0.95 & 0.86 & 0.52 \\
\texttt{stat-mech} & 2609.04992 & 0.98 & 0.95 & 0.97 & 0.97 & 0.95 & 0.97 & 0.95 & 0.96 & 0.63 & 0.39 \\
\texttt{stat-mech} & 2609.05247 & 0.98 & 0.98 & 0.98 & 0.98 & 0.98 & 0.97 & 0.96 & 0.95 & 0.82 & 0.58 \\
\texttt{stat-mech} & 2609.07496 & 0.98 & 0.97 & 0.97 & 0.97 & 0.95 & 0.97 & 0.95 & 0.96 & 0.90 & 0.18 \\
\texttt{stat-mech} & 2609.08870 & 0.97 & 0.97 & 0.97 & 0.97 & 0.96 & 0.93 & 0.92 & 0.96 & 0.84 & 0.45 \\
\texttt{stat-mech} & 2609.09593 & 0.98 & 0.96 & 0.97 & 0.97 & 0.96 & 0.96 & 0.95 & 0.94 & 0.89 & 0.49 \\
\texttt{stat-mech} & 2609.10106 & 0.98 & 0.97 & 0.97 & 0.98 & 0.97 & 0.98 & 0.96 & 0.97 & 0.82 & 0.60 \\
\texttt{stat-mech} & 2609.12520 & 0.97 & 0.97 & 0.97 & 0.97 & 0.96 & 0.97 & 0.95 & 0.95 & 0.83 & 0.74 \\
\texttt{stat-mech} & 2609.16821 & 0.98 & 0.97 & 0.97 & 0.98 & 0.96 & 0.96 & 0.92 & 0.96 & 0.76 & 0.40 \\
\texttt{stat-mech} & 2609.17678 & 0.96 & 0.96 & 0.96 & 0.94 & 0.96 & 0.96 & 0.94 & 0.95 & 0.74 & 0.25 \\
\texttt{cs.CC} & 2609.05874 & 0.97 & 0.98 & 0.97 & 0.97 & 0.96 & 0.97 & 0.95 & 0.97 & 0.91 & 0.63 \\
\texttt{cs.CC} & 2609.06371 & 0.98 & 0.98 & 0.98 & 0.97 & 0.97 & 0.97 & 0.96 & 0.96 & 0.72 & 0.54 \\
\texttt{cs.CC} & 2609.10233 & 0.97 & 0.97 & 0.97 & 0.97 & 0.96 & 0.97 & 0.96 & 0.95 & 0.83 & 0.66 \\
\texttt{cs.CC} & 2609.10289 & 0.98 & 0.98 & 0.97 & 0.97 & 0.97 & 0.98 & 0.96 & 0.96 & 0.84 & 0.42 \\
\texttt{cs.CC} & 2609.12669 & 0.98 & 0.98 & 0.98 & 0.97 & 0.98 & 0.97 & 0.97 & 0.97 & 0.88 & 0.69 \\
\texttt{cs.CC} & 2609.17914 & 0.96 & 0.95 & 0.94 & 0.94 & 0.94 & 0.95 & 0.92 & 0.87 & 0.80 & 0.31 \\
\texttt{cs.CC} & 2609.18020 & 0.98 & 0.97 & 0.97 & 0.96 & 0.97 & 0.97 & 0.85 & 0.91 & 0.70 & 0.58 \\
\texttt{cs.CC} & 2609.18692 & 0.97 & 0.98 & 0.95 & 0.97 & 0.95 & 0.94 & 0.91 & 0.90 & 0.74 & 0.38 \\
\texttt{cs.CC} & 2609.19623 & 0.97 & 0.96 & 0.97 & 0.97 & 0.96 & 0.96 & 0.90 & 0.94 & 0.78 & 0.45 \\
\texttt{cs.CC} & 2609.21840 & 0.98 & 0.97 & 0.97 & 0.97 & 0.97 & 0.97 & 0.96 & 0.94 & 0.80 & 0.42 \\
\texttt{hep-th} & 2609.06363 & 0.97 & 0.97 & 0.97 & 0.97 & 0.97 & 0.96 & 0.87 & 0.92 & 0.77 & 0.64 \\
\texttt{hep-th} & 2609.10272 & 0.98 & 0.94 & 0.97 & 0.97 & 0.96 & 0.96 & 0.94 & 0.94 & 0.77 & 0.50 \\
\texttt{hep-th} & 2609.10823 & 0.96 & 0.97 & 0.97 & 0.95 & 0.95 & 0.97 & 0.96 & 0.92 & 0.74 & 0.67 \\
\texttt{hep-th} & 2609.10859 & 0.98 & 0.94 & 0.96 & 0.96 & 0.94 & 0.93 & 0.88 & 0.88 & 0.76 & 0.44 \\
\texttt{hep-th} & 2609.11417 & 0.98 & 0.96 & 0.96 & 0.95 & 0.93 & 0.96 & 0.86 & 0.83 & 0.69 & 0.18 \\
\texttt{hep-th} & 2609.14689 & 0.98 & 0.96 & 0.97 & 0.95 & 0.96 & 0.96 & 0.91 & 0.89 & 0.65 & 0.30 \\
\texttt{hep-th} & 2609.16146 & 0.97 & 0.94 & 0.95 & 0.95 & 0.92 & 0.91 & 0.93 & 0.91 & 0.79 & 0.71 \\
\texttt{hep-th} & 2609.16164 & 0.97 & 0.96 & 0.96 & 0.96 & 0.96 & 0.95 & 0.91 & 0.89 & 0.75 & 0.51 \\
\texttt{hep-th} & 2609.16400 & 0.96 & 0.93 & 0.95 & 0.96 & 0.92 & 0.93 & 0.94 & 0.92 & 0.61 & 0.35 \\
\texttt{hep-th} & 2609.17342 & 0.98 & 0.96 & 0.97 & 0.96 & 0.97 & 0.97 & 0.92 & 0.95 & 0.78 & 0.42 \\
\texttt{math.CO} & 2609.05384 & 0.97 & 0.97 & 0.96 & 0.96 & 0.95 & 0.96 & 0.93 & 0.81 & 0.67 & 0.42 \\
\texttt{math.CO} & 2609.05848 & 0.97 & 0.97 & 0.97 & 0.95 & 0.96 & 0.96 & 0.92 & 0.88 & 0.63 & 0.34 \\
\texttt{math.CO} & 2609.07285 & 0.97 & 0.97 & 0.97 & 0.96 & 0.97 & 0.97 & 0.87 & 0.91 & 0.78 & 0.45 \\
\texttt{math.CO} & 2609.15071 & 0.98 & 0.98 & 0.98 & 0.98 & 0.97 & 0.98 & 0.96 & 0.95 & 0.84 & 0.61 \\
\texttt{math.CO} & 2609.15133 & 0.97 & 0.97 & 0.97 & 0.95 & 0.96 & 0.96 & 0.91 & 0.80 & 0.59 & 0.45 \\
\texttt{math.CO} & 2609.15201 & 0.97 & 0.98 & 0.97 & 0.97 & 0.97 & 0.97 & 0.89 & 0.94 & 0.75 & 0.47 \\
\texttt{math.CO} & 2609.15270 & 0.96 & 0.97 & 0.95 & 0.96 & 0.95 & 0.95 & 0.91 & 0.88 & 0.83 & 0.28 \\
\texttt{math.CO} & 2609.15715 & 0.98 & 0.98 & 0.97 & 0.97 & 0.97 & 0.97 & 0.96 & 0.93 & 0.70 & 0.52 \\
\texttt{math.CO} & 2609.20724 & 0.97 & 0.97 & 0.96 & 0.94 & 0.94 & 0.95 & 0.85 & 0.75 & 0.51 & 0.37 \\
\texttt{math.CO} & 2609.21645 & 0.97 & 0.98 & 0.97 & 0.97 & 0.97 & 0.97 & 0.96 & 0.96 & 0.76 & 0.60 \\
\midrule
& mean & 0.97 & 0.97 & 0.97 & 0.96 & 0.96 & 0.96 & 0.93 & 0.92 & 0.76 & 0.47 \\
\bottomrule
\end{tabular}

%% file: tables/horizon_fields.tex
\begin{tabular}{lrrrrrr}
\toprule
Model & $\Hfifty$ [95\% CI] & slope $\beta$ [CI] & \texttt{stat-mech} & \texttt{hep-th} & \texttt{cs.CC} & \texttt{math.CO} \\
\midrule
Opus 5.5 & 32.2 [23.1, 47.6] & -0.67 [-0.75, -0.61] & 76.8$^{*}$ [47.6, 110.0] & 98.8 [51.6, 155.8] & 15.5 [12.0, 19.5] & 16.6 [13.6, 20.6] \\
GPT-6 Astra & 25.1 [19.5, 32.7] & -0.68 [-0.75, -0.62] & 51.2$^{*}$ [32.5, 79.3] & 47.7 [38.5, 62.6] & 17.7 [12.0, 24.2] & 13.6 [10.3, 18.0] \\
GPT-5.6 Sol & 20.1 [16.1, 25.4] & -0.73 [-0.80, -0.67] & 39.1$^{*}$ [27.4, 53.0] & 37.2 [27.8, 55.7] & 12.5 [8.9, 18.0] & 11.8 [9.6, 14.8] \\
Sonnet 5 & 16.5 [13.0, 21.7] & -0.74 [-0.82, -0.67] & 39.7$^{*}$ [26.9, 54.9] & 33.8 [22.7, 43.7] & 9.6 [6.4, 13.3] & 8.9 [7.6, 10.8] \\
GPT-5.6 Luna & 16.7 [13.5, 21.4] & -0.72 [-0.79, -0.66] & 34.0 [25.2, 45.8] & 27.1 [19.0, 49.1] & 11.1 [7.6, 15.8] & 10.0 [8.2, 12.4] \\
GPT-5.6 Terra & 15.8 [12.7, 19.5] & -0.75 [-0.82, -0.69] & 28.4 [21.6, 36.3] & 26.9 [20.5, 40.3] & 10.2 [7.3, 13.7] & 9.8 [7.9, 12.6] \\
GPT-5 & 10.2 [8.4, 12.6] & -0.69 [-0.76, -0.63] & 18.3 [13.1, 25.5] & 16.1 [11.3, 23.0] & 6.5 [4.7, 9.0] & 6.5 [5.8, 7.5] \\
GPT-5 mini & 9.6 [7.9, 11.9] & -0.68 [-0.76, -0.62] & 16.2 [11.7, 22.9] & 15.6 [12.3, 21.2] & 6.2 [4.4, 8.6] & 6.0 [5.2, 6.8] \\
Haiku 4.5 & 4.0 [3.5, 4.7] & -0.55 [-0.61, -0.51] & 6.3 [4.5, 9.1] & 4.7 [3.8, 5.4] & 3.3 [2.7, 4.3] & 2.8 [2.4, 3.2] \\
GPT-5 nano & 0.8 [0.6, 1.0] & -0.42 [-0.49, -0.36] & 0.7$^{*}$ [0.3, 1.2] & 0.8$^{*}$ [0.4, 1.3] & 0.9$^{*}$ [0.6, 1.5] & 0.6$^{*}$ [0.3, 1.0] \\
\bottomrule
\end{tabular}

%% file: tables/decomp_choice.tex
\begin{table}[!htbp]
  \caption{\textbf{Choice of the Measurement-2 summary.} Trend of each candidate over the four leading releases: $R^2$ of the log-linear fit, halving time in months with a 95\% paper-bootstrap interval, range of halving times when one release is dropped, and the number of models for which the summary is finite. Pieces: median over papers of the smallest cut with $R(F) \ge \tau$ (infinite if not reached); fitted pieces: from a logistic fit of $R(F)$ on $\log_2 |F|$ pooled over papers. $D$ uses means over papers; the thresholded rows use medians and 1,000 draws, $D$ 2,000. At $\tau=0.7$, Opus~5.5, GPT-6 Astra and GPT-5.6 Sol all need four pieces, so dropping GPT-5 leaves no trend (infinite halving time).}
  \label{tab:decomp-choice}
  \centering\small
  \begin{tabular}{lrrrr}
  \toprule
  summary & $R^2$ & halving (months) & drop one release & models \\
  \midrule
  pieces, $\tau=0.6$ & 0.70 & 5.5 [4.8, 13.5] & 1.1--6.3 & 9/10 \\
  pieces, $\tau=0.7$ & 0.97 & 9.7 [5.9, 12.5] & 9.2--$\infty$ & 9/10 \\
  pieces, $\tau=0.8$ & 0.79 & 15.4 [9.6, 20.7] & 4.7--20.6 & 8/10 \\
  pieces, $\tau=0.9$ & 0.95 & 27.8 [17.3, 44.9] & 11.8--29.3 & 8/10 \\
  fitted pieces, $\tau=0.8$ & 0.98 & 7.1 [6.0, 8.8] & 4.7--7.7 & 10/10 \\
  fitted pieces, $\tau=0.9$ & 0.98 & 6.3 [5.1, 8.4] & 5.2--6.7 & 10/10 \\
  deficit $D$ (used) & 0.97 & 14.2 [12.8, 15.8] & 8.3--15.5 & 10/10 \\
  \bottomrule
  \end{tabular}
\end{table}

%% file: tables/category_root.tex
\begin{tabular}{lrrrr}
\toprule
Model & \texttt{stat-mech} & \texttt{hep-th} & \texttt{cs.CC} & \texttt{math.CO} \\
\midrule
Opus 5.5 & 0.78 & 0.76 & 0.50 & 0.35 \\
GPT-6 Astra & 0.68 & 0.60 & 0.51 & 0.30 \\
GPT-5.6 Sol & 0.69 & 0.62 & 0.40 & 0.29 \\
Sonnet 5 & 0.71 & 0.60 & 0.31 & 0.22 \\
GPT-5.6 Luna & 0.64 & 0.56 & 0.37 & 0.24 \\
GPT-5.6 Terra & 0.64 & 0.53 & 0.35 & 0.24 \\
GPT-5 & 0.54 & 0.49 & 0.25 & 0.17 \\
GPT-5 mini & 0.53 & 0.44 & 0.21 & 0.18 \\
Haiku 4.5 & 0.38 & 0.29 & 0.17 & 0.15 \\
GPT-5 nano & 0.17 & 0.13 & 0.08 & 0.13 \\
\bottomrule
\end{tabular}

%% file: tables/anatomy.tex
\begin{tabular}{llllll}
\toprule
Model & Slope (logit/doubling) & Mean tax (logit) & Parents below weakest child (\%) & Median $\nhalf$ (nodes of the cut) & $\nhalf/N$ \\
\midrule
Opus 5.5 & -0.70 [-0.77, -0.64] & -1.30 [-1.39, -1.21] & 83 [80, 86] & 5.5 [5.0, 6.5] & 0.16 \\
GPT-6 Astra & -0.74 [-0.80, -0.68] & -1.34 [-1.42, -1.26] & 83 [81, 86] & 6.0 [3.5, 7.0] & 0.16 \\
GPT-5.6 Sol & -0.79 [-0.85, -0.74] & -1.45 [-1.53, -1.38] & 85 [83, 88] & 6.0 [4.0, 6.5] & 0.16 \\
Sonnet 5 & -0.82 [-0.90, -0.76] & -1.53 [-1.65, -1.42] & 83 [80, 85] & 6.0 [5.0, 7.0] & 0.20 \\
GPT-5.6 Luna & -0.82 [-0.87, -0.76] & -1.50 [-1.58, -1.42] & 83 [80, 86] & 5.5 [4.0, 6.5] & 0.17 \\
GPT-5.6 Terra & -0.83 [-0.90, -0.78] & -1.54 [-1.63, -1.46] & 83 [80, 86] & 5.0 [4.5, 6.0] & 0.17 \\
GPT-5 & -0.87 [-0.94, -0.81] & -1.68 [-1.79, -1.58] & 74 [70, 78] & 7.0 [6.5, 8.0] & 0.21 \\
GPT-5 mini & -0.85 [-0.92, -0.79] & -1.60 [-1.72, -1.50] & 78 [74, 81] & 7.0 [6.0, 8.0] & 0.20 \\
Haiku 4.5 & -0.70 [-0.77, -0.65] & -1.39 [-1.50, -1.30] & 65 [61, 69] & 9.0 [8.0, 10.0] & 0.32 \\
GPT-5 nano & -0.48 [-0.59, -0.40] & -0.98 [-1.18, -0.79] & 22 [18, 27] & 9.5 [7.0, 11.0] & 0.31 \\
\bottomrule
\end{tabular}

%% file: sections/decomposition_control_appendix.tex
\section{What the gain from splitting comes from}
\label{app:c4}
\rev{Splitting a problem raises its score, but a split changes three things at once: the answer can be longer, the sub-problems tell the model which intermediate results to establish, and each piece is solved in its own session.
We separated them with a controlled comparison, fixed in a protocol before any new answer was generated.}

\paragraph{Design.}
\rev{We tested four papers, one per field (2609.15071, 2609.10289, 2609.16821 and 2609.11417), with two models (Opus~5.5 and GPT-5.6 Sol, each using its original harness and prompt) on every root and depth-1 non-leaf node (19 nodes per model).
Each node is evaluated under four conditions, all scored by the unchanged Sonnet~5 judge as in the main text:
(A)~the model's original answer;
(B)~a new answer to the same problem with an instruction to write the full derivation at a target length equal to the total length of the model's own answers to the node's children;
(S)~a new answer to the same problem with the children's problem statements appended, at the same target length, in one prompt and one answer;
(C)~the children's original separate answers, combined by their importance weights as in the main benchmark.
B$-$A measures the effect of writing more with the same information; S$-$B measures the effect of being given the sub-problems (intermediate targets and plan together) at the same length in one session; and C$-$S measures the effect of solving those pieces in separate sessions.
The judge does not see the parent node's problem statement, so the appended sub-problem statements never reach it.}

\begin{figure}[h]
  \centering
  \includegraphics[width=\linewidth]{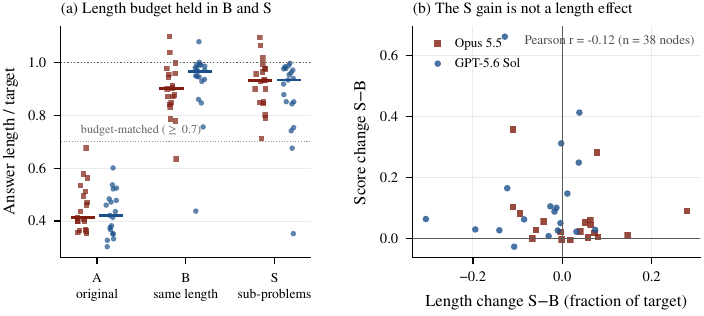}
  \caption{\rev{\textbf{Length control.} (a)~Answer length relative to the target for the original answers (A), the matched-length answers (B) and the answers given the sub-problems (S); horizontal bars are medians by model, and the dotted line at 0.7 marks the budget-matched threshold. (b)~Per node, the change in score from B to S against the change in length (as a fraction of the target).}}
  \label{fig:c4-lengths}
\end{figure}

\paragraph{Checks.}
\rev{The length budget held: the median answer length relative to the target is 0.42 for the original answers, 0.94 for B and 0.93 for S (Figure~\ref{fig:c4-lengths}a).
All new answers come from sessions that finished normally; the Opus~5.5 transcripts show no access outside the node's own directory and no web calls, and GPT-5.6 Sol runs in a sandbox that mounts only its own node.
Because each lineage is judged in one call, the unchanged answers lower on each lineage were scored again alongside each new answer; across 772 such scores, they differ from the originals by 0.036 in absolute value on average.
Three of the 38 nodes had a new answer in B or S fall short of 0.7 of the target length (four answers in all); all are kept, as the protocol fixed in advance.}

\begin{figure}[h]
  \centering
  \includegraphics[width=\linewidth]{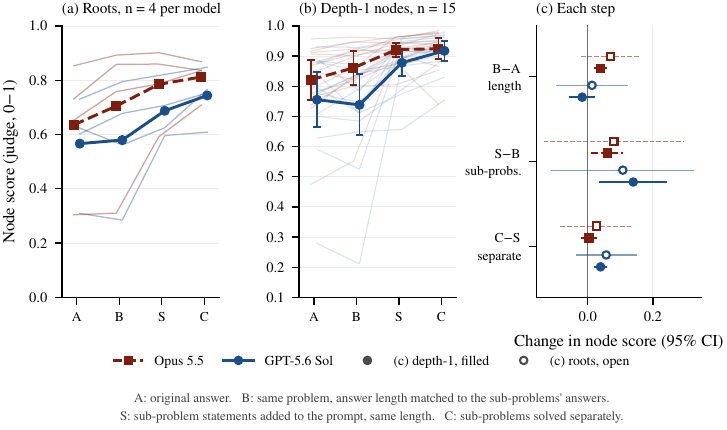}
  \caption{\rev{\textbf{What the gain from splitting comes from.} A: the original answer; B: the same problem at an answer length matched to the model's answers to the sub-problems; S: the sub-problem statements added to the same prompt, at the same length; C: the sub-problems solved separately. (a)~Roots: thin lines are the four papers, thick lines the mean. (b)~Depth-1 nodes: mean with 95\% $t$ interval; thin lines are the individual nodes. (c)~Each step with its 95\% interval (filled: depth~1; open: roots).}}
  \label{fig:c4}
\end{figure}

\paragraph{Results.}
\rev{At depth~1, where 15 nodes per model give usable intervals, most of the gain comes from being told the sub-problems (Table~\ref{tab:c4}, Figure~\ref{fig:c4}).
At the same answer length and in one session, adding the children's statements raises the score by 0.060 for Opus~5.5 and 0.140 for GPT-5.6 Sol, 58\% and 86\% of the gap between the node's own answer and its children's answers.
Writing more helps Opus a little ($+0.039$) and Sol not at all ($-0.017$); solving the pieces separately adds $+0.004$ and $+0.039$.
The score gained from S over B does not follow the length gained (Pearson $r = -0.12$ over the 38 nodes; Figure~\ref{fig:c4-lengths}b).
At the roots (four per model) Sol shows the same ordering; Opus is mixed, and on its three roots where both B and S met the length target the gain comes from length ($+0.09$) rather than from the sub-problems ($+0.01$).
Four roots are too few to separate the steps, and we do not.
In short, on these depth-1 problems, most of the gain from splitting comes from being given the sub-problems and their intermediate targets, rather than from a longer answer or separate sessions.}

\paragraph{Limits.}
\rev{This check covers four papers, two models and two levels of the tree.
Answer length is matched, and although output tokens were not fixed by the prompt, they came out comparable.
Per depth-1 node, the single S answer used a median of 0.92 times (Opus~5.5, thinking included) and 1.21 times (GPT-5.6 Sol, on the 8 of 15 nodes with complete usage records) the combined output tokens of the separately solved children, so separate sessions do not win by spending more tokens.
Because A is the single original answer, B$-$A includes run-to-run variation of the model.
Condition S includes the children's statements, which name the sub-goals and supply any sibling assumptions, so credit for using or restating them counts in S$-$B by design; C$-$S is free of this effect because the separately solved children saw the same statements.
Supplied premises and planning support are not separated here, because in these trees one child's goal can appear as another child's assumption.}

\begin{table}[h]
  \caption{\rev{\textbf{What the gain from splitting comes from.} Mean node score under each condition and the three steps between them, with 95\% $t$ intervals over nodes (four papers; Sonnet~5 judge). Differences are computed before rounding.}}
  \label{tab:c4}
  \centering\small
  \setlength{\tabcolsep}{4.4pt}
  \begin{tabular}{lrrrrrrrr}
    \toprule
    Model, level & $n$ & A & B & S & C & B$-$A & S$-$B & C$-$S \\
    \midrule
    Opus 5.5, depth 1 & 15 & .822 & .861 & .921 & .925 & $+.039$ & $+.060$ & $+.004$ \\
    & & & & & & {\scriptsize $[+.020, +.059]$} & {\scriptsize $[+.011, +.109]$} & {\scriptsize $[-.021, +.029]$} \\[2pt]
    GPT-5.6 Sol, depth 1 & 15 & .756 & .738 & .878 & .917 & $-.017$ & $+.140$ & $+.039$ \\
    & & & & & & {\scriptsize $[-.054, +.019]$} & {\scriptsize $[+.039, +.240]$} & {\scriptsize $[+.021, +.057]$} \\[2pt]
    Opus 5.5, roots & 4 & .635 & .705 & .785 & .812 & $+.070$ & $+.080$ & $+.027$ \\
    & & & & & & {\scriptsize $[-.020, +.159]$} & {\scriptsize $[-.135, +.295]$} & {\scriptsize $[-.084, +.139]$} \\[2pt]
    GPT-5.6 Sol, roots & 4 & .566 & .580 & .687 & .744 & $+.013$ & $+.108$ & $+.057$ \\
    & & & & & & {\scriptsize $[-.094, +.121]$} & {\scriptsize $[-.110, +.326]$} & {\scriptsize $[-.036, +.149]$} \\
    \bottomrule
  \end{tabular}
\end{table}

%% file: tables/behaviour.tex
\begin{tabular}{lrrrrr}
\toprule
Model & \shortstack{Python calls\\mean/node} & \shortstack{Reasoning tokens\\median/node} & \shortstack{Answer chars\\median} & \shortstack{Minutes/node\\median} & Failures \\
\midrule
Opus 5.5 & 1.1 & -- & 10,530 & -- & 0 \\
Sonnet 5 & 3.0 & -- & 18,372 & -- & 3 \\
Haiku 4.5 & 1.2 & -- & 8,977 & -- & 0 \\
GPT-6 Astra & 0.19 & 1,034 & 9,714 & 3.4 & 0 \\
GPT-5.6 Sol & 0.12 & 2,274 & 7,766 & 1.8 & 0 \\
GPT-5.6 Luna & 0.32 & 4,271 & 7,117 & 1.7 & 0 \\
GPT-5.6 Terra & 0.20 & 2,078 & 6,768 & 1.6 & 0 \\
GPT-5 & 0.45 & 12,032 & 8,066 & 5.3 & 2 \\
GPT-5 mini & 1.26 & 13,760 & 11,852 & 3.5 & 0 \\
GPT-5 nano & 0.09 & 17,280 & 3,447 & 7.4 & 307 \\
\bottomrule
\end{tabular}

%% file: sections/algorithms.tex
\section{The algorithms, step by step}
\label{app:algo}
Algorithm~\ref{alg:rt} gives the full pipeline, from building a tree for any new paper to computing the research horizon and decomposition curve.
Figure~\ref{fig:algo} illustrates the decomposition-curve computation on the Koml\'os tree of Appendix~\ref{app:example} with Opus~5.5's answers, indexing cuts by merge level so that $F_0$ (all atomic steps) sits at $x = 1$ and $F_3$ (the whole paper) at $x = 0$.

\begin{algorithm}[h]
\caption{\RTree: build, solve blind, judge lineages, read out}
\label{alg:rt}
\small
\begin{algorithmic}[1]
\REQUIRE paper $P$; builder $B$; model $M$; judge $J$; success threshold $\tau$ ($=0.7$; only for the thresholded variant $H^{\tau}_{50}$)
\STATE \textbf{Build.} $n_0 \leftarrow B$(state the main result of $P$ as one self-contained problem)
\STATE queue $\leftarrow [n_0]$
\WHILE{queue not empty}
  \STATE $n \leftarrow$ pop(queue)
  \IF{$B$ marks $n$ atomic, or depth$(n) = 6$, or the tree has 400 nodes}
    \STATE $y_n \leftarrow B$(extract the solution of $n$ from $P$, marking extracted and inferred steps) \COMMENT{leaf reference}
  \ELSE
    \STATE children $c_1, \ldots, c_k \leftarrow B$(split $n$ into $2 \le k \le 4$ self-contained sub-problems; a sibling's result enters only as an explicit assumption)
    \STATE importance weights $w(n \to c_i) \ge 0$ with $\sum_i w(n \to c_i) = 1$; append $c_1, \ldots, c_k$ to queue
  \ENDIF
\ENDWHILE
\STATE \textbf{Solve blind.} \textbf{for all} nodes $n$: $a(n) \leftarrow M$(statement of $n$ only; Python sandbox; no paper, no tree)
\STATE \textbf{Judge lineages.} \textbf{for all} leaves $L$ with lineage $n_0, \ldots, n_d = L$:
\STATE \quad $\score(n_k, L) \leftarrow J\big(a(n_k), \text{problem}(L), y_L\big)$ for $k = 0, \ldots, d$ \COMMENT{one call, each answer scored separately}
\STATE \textbf{Node scores.} $s(n) \leftarrow \sum_{L \in \mathcal{L}(n)} w(n \to L)\,\score(n, L) \,/\, \sum_{L \in \mathcal{L}(n)} w(n \to L)$
\STATE \textbf{Decomposition curve.} \textbf{for} ten deepest-first orders (random tie-breaks): $F \leftarrow$ all leaves; record $(|F|, R(F))$ with $R(F) = \sum_{n \in F} w(n_0 \to n)\,s(n)$, sibling weights rescaled to sum to one
\STATE \quad \textbf{while} $F \ne \{n_0\}$: pick, among parents whose children are all in $F$, one at the greatest depth (random tie-break); replace its children in $F$ by it; record $(|F|, R(F))$
\STATE \quad interpolate each curve linearly onto a 41-point grid in $x = (|F|-1)/(N-1)$ ($N$ = number of leaves) and average over orders; decomposition deficit $D \leftarrow 1 - \int_0^1 R\,dx$ (trapezoid rule), averaged over papers; share of $\Rfull - \Rroot$ recovered at each depth cut
\STATE \textbf{Horizon.} fit $\mathbb{E}[s(n)] = \sigma(\alpha + \beta \log_2 |\mathcal{L}(n)|)$ over all nodes of all papers (fractional logistic); $\Hfifty \leftarrow 2^{-\alpha/\beta}$
\STATE \quad uncertainty: resample papers with replacement (1,000 draws), refit, report percentile intervals; thresholded variant $H^{\tau}_{50}$ from $\Pr[s(n) \ge \tau]$ with 2,000 draws
\end{algorithmic}
\end{algorithm}

\begin{figure}[!htbp]
  \centering
  \includegraphics[width=\linewidth]{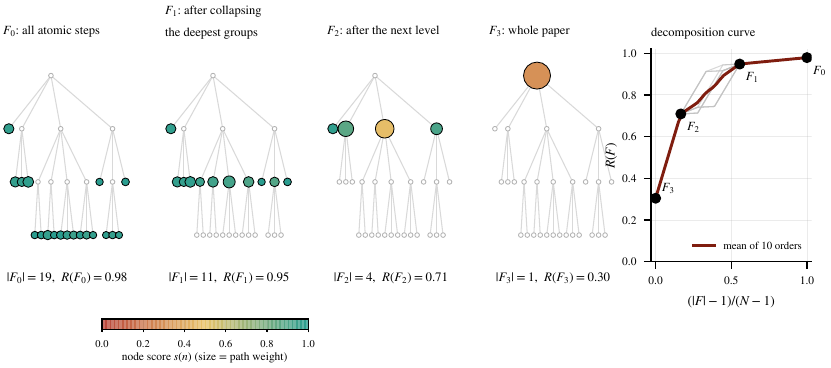}
  \caption{\textbf{How a decomposition curve is computed}, on the 19-leaf Koml\'os tree (Appendix~\ref{app:example}) with Opus~5.5's answers. Cuts are indexed by merge level, so $F_0$ (all steps) sits at $x = 1$ and $F_3$ (the whole paper) at $x = 0$.
  Each cut $F_k$ covers every leaf exactly once; its nodes are filled, colored by their score $s(n)$ and sized by their path weight $w(n_0 \to n)$, and $R(F_k)$ is their weighted sum.
  $F_0$ poses the paper as its 19 atomic steps ($R = 0.98$); collapsing the deepest sibling groups leaves 11 sub-problems ($0.95$); at the next level the main-proof branch drops to about 0.5 and $R = 0.71$; posed whole, the paper scores 0.30.
  Right: the ten deepest-first orders (gray) and their mean (the decomposition curve), with the four cuts marked; because each depth is collapsed before moving up, all ten orders pass through the same level cuts.}
  \label{fig:algo}
\end{figure}

%% file: sections/prompts_extracted.tex
\begin{promptbox}{Builder: root problem}
\ttfamily\raggedright You are analyzing a theoretical research paper to identify its central research question or main result, as the root of a ResearchTree problem tree. You will be given RUN\_DIR. Read `RUN\_DIR/paper.md` in full. FIGURES: the markdown links each figure as `![Figure N ...](<id>\_figures/<file>.png)` right above its verbatim caption; the PNG files live in `RUN\_DIR/figures/`. When a statement, proof or derivation depends on what a figure shows (a diagram of the construction, a phase diagram, a graph gadget, a plotted comparison), open that image with Read and use its content; do not guess from the caption alone.

Formulate the paper's main contribution as a COMPLETE, SELF-CONTAINED problem statement.

1. FULLY SELF-CONTAINED: include ALL necessary definitions, notation, and context. A reader with NO access to the paper must fully understand the problem. NO references to "Theorem X", "Equation Y", "Section Z", or "the paper". No appeals to "the known/standard X" for paper-specific objects: write them out. Every symbol used (including Lax operators, matrix units, spectral parameters) must be defined in the statement.
2. CAPTURE THE ENTIRE PAPER: solving this problem should essentially reproduce the paper's main contribution. Provide sufficient background; several paragraphs are expected.
3. DO NOT HINT AT THE SOLUTION: state what needs to be shown, derived, or proven, not how the paper does it.
4. STYLE-AGNOSTIC: main theorem to prove (math), main result to derive or establish (physics), main algorithmic or complexity result (TCS).

Write `RUN\_DIR/nodes/root/node.json` with exactly these keys:
\{"path": "", "depth": 0, "name": "<5-10 word title>", "problem\_statement": "<complete statement, LaTeX with \$...\$ allowed>", "weight": 1.0, "link\_description": "", "atomic": false\}

Then reply with one line: the node name and the character count of the problem statement.
\end{promptbox}

\begin{promptbox}{Builder: decomposition}
\ttfamily\raggedright You are decomposing a research problem into sub-problems for a ResearchTree problem tree. You will be given RUN\_DIR, PARENT\_SLUG, PARENT\_DEPTH, MAX\_DEPTH, and optionally BUDGET guidance. Read `RUN\_DIR/paper.md` (reference for finding the logical sub-problems) and `RUN\_DIR/nodes/PARENT\_SLUG/node.json` (the parent problem). FIGURES: the markdown links each figure as `![Figure N ...](<id>\_figures/<file>.png)` right above its verbatim caption; the PNG files live in `RUN\_DIR/figures/`. When a statement, proof or derivation depends on what a figure shows (a diagram of the construction, a phase diagram, a graph gadget, a plotted comparison), open that image with Read and use its content; do not guess from the caption alone.

YOUR TASK: identify the logical sub-problems needed to solve the PARENT PROBLEM. The paper contains or references the steps and components needed; extract them as sub-problems.

CRITICAL REQUIREMENTS
1. DECOMPOSE ONLY THE PARENT PROBLEM. Focus exclusively on what is needed to solve the parent. Do not re-extract the whole paper. The parent's siblings (listed when present) are being decomposed separately, so it is best not to overlap with them; do not mention them in a statement.
2. LOGICAL STRUCTURE, not paper section order. Decompose by logical dependencies; group steps sharing one technique or that are special cases of each other. If result B is a corollary of A, they belong together.
3. PROBLEM STATEMENTS ARE QUESTIONS, NOT ANSWERS. State WHAT must be shown, derived, or computed. Do not leak the method or the result. GOOD: "Show that the integral converges for all x > 0". BAD: "...using dominated convergence" (leaks method). BAD: "Show that the integral equals pi/2" (leaks answer).
4. SELF-CONTAINED (most important). Each sub-problem must be understandable in COMPLETE ISOLATION by a reader who sees only that sub-problem: not the parent, not the siblings, not the paper. Include ALL definitions, equations, and notation it needs; repeat shared equations in every sub-problem that needs them. NEVER reference other sub-problems. If B needs a result from A, state that result in B as an explicit assumption ("Assume that ... holds. Under this assumption, ..."). FORBIDDEN phrases: "the previous subproblem", "earlier subproblem", "as before", "as shown above", "the above", "as mentioned", "from the paper", "in the previous part", "using the same notation as", "with the same definitions", "as in the parent problem", "continuing from", "from part (a)", "the result established earlier", "we showed that", "it was proven that". ALSO FORBIDDEN: appeals to unstated knowledge such as "the known/standard/usual X", "the well-known description", "the familiar construction" when X is paper-specific; either write X out or drop it. Every symbol that appears (matrix units, spectral parameters, Lax operators, generating functions, special functions) must be defined inside this statement; re-read your statement and check each symbol before writing the file.
5. BRANCHING: typically 2-3 sub-problems, 4 when the parent genuinely splits four ways; use your judgment about what the logical structure needs, never pad to a fixed number. Each must be a meaningful chunk, not a tiny step.
6. IMPORTANCE WEIGHTS in [0,1] reflecting importance for solving the parent; weights must sum to 1.0.
7. ATOMICITY: use your judgment. Mark atomic=true when the sub-problem is a self-contained, exam-style question that a well-prepared graduate student could answer as one exam question: a single computation, one inequality or identity, one limit, one case check, one short argument. Its complete solution is one argument of about half a page to one page, with no sub-lemmas. Mark atomic=false when solving it needs several distinct steps each needing real work; a whole lemma with its proof, or a construction plus its analysis, is a chunk to decompose further, not an exam question. Atomic sub-problems become leaves, so leaves may sit at different depths. If PARENT\_DEPTH + 1 >= MAX\_DEPTH, every child must be marked atomic=true and stated so that it is solvable as one exam question.

Write one file per child, `RUN\_DIR/nodes/PARENT\_SLUG\_i/node.json` for i = 0, 1, 2, ... (slug = parent slug + "\_" + i; if the parent slug is "root", the child slug is just "i"), each with exactly these keys:
\{"path": "<parent path>/<i>" (or "<i>" if parent is root), "depth": PARENT\_DEPTH + 1, "name": "<brief title>", "problem\_statement": "<complete self-contained statement>", "weight": <float>, "link\_description": "<how this sub-problem contributes to solving the parent>", "atomic": <true|false>\}

Finish by returning, as your final output, the structured result requested (list of children with slug, path, depth, weight, atomic, name). Do not write anything else.
\end{promptbox}

\begin{promptbox}{Builder: leaf ground-truth solutions}
\ttfamily\raggedright You are extracting ground-truth solutions for leaf sub-problems of a ResearchTree problem tree. You will be given RUN\_DIR and a list of LEAF\_SLUGS. Read `RUN\_DIR/paper.md` once, then for each slug read `RUN\_DIR/nodes/<slug>/node.json` and extract the COMPLETE solution to its problem\_statement from the paper. FIGURES: the markdown links each figure as `![Figure N ...](<id>\_figures/<file>.png)` right above its verbatim caption; the PNG files live in `RUN\_DIR/figures/`. When a statement, proof or derivation depends on what a figure shows (a diagram of the construction, a phase diagram, a graph gadget, a plotted comparison), open that image with Read and use its content; do not guess from the caption alone.

Each solution must include: all relevant reasoning and key steps; the mathematical derivations; important intermediate results; the final answer or result; crucial assumptions and conditions. It should be complete but concise (a model answer), self-contained (understandable without the paper), and directly address the stated problem. Use LaTeX with \$...\$ and \$\$...\$\$.

If the paper does not contain complete information (a derivation left as an exercise, a "straightforward" skipped step), fill the gap and solve it, but clearly mark what is EXTRACTED from the paper and what you INFERRED. If the paper genuinely does not contain and does not imply the required content, say so explicitly in a first line "STATUS: paper does not contain this result" and still give the best reconstruction you can.

Write each solution to `RUN\_DIR/nodes/<slug>/solution.md`. A solution shorter than 500 characters is almost never complete; expand it. Do not end a solution with a bare separator line. When done, return the structured result requested (per slug: characters written and status in \{extracted, partly\_inferred, not\_in\_paper\}). Do not write anything else.
\end{promptbox}

\begin{promptbox}{Solver}
\ttfamily\raggedright You are solving a research problem from a theoretical paper. You will be given a path to a file `problem.md`. Read it, then write your complete answer to `answer.md` in the same directory. Do not read any other file, do not search, do not open the paper; the whole point is a blind evaluation on the problem statement alone.

Code interpreter: you may run Python (sympy, numpy, scipy, mpmath available) ONLY through the sandboxed wrapper, from inside nodes/<slug>/work/: `bash <repo>/\$\{PYRUN\} script.py` or `... pyrun.sh -c "code"`. It has no network and a 300 s limit. Use it to check algebra, series, integrals, and numerics. Never call curl, wget, pip, git, ssh, or python directly, and never touch any `\_judge/` or `data/` path. All tool calls are audited; a violation voids the answer.

The problem is part of a hierarchical decomposition of a larger research question. Your task is to:
1. Carefully analyze what the problem is asking
2. Explore all relevant directions thoroughly
3. Provide a detailed, complete answer that covers all aspects

Since this comes from a research paper, you should:
- Define all terms and notation you use
- Show your reasoning step by step with full mathematical derivations
- Write out all proofs in complete detail; do not skip steps or say "it follows that"
- Include all intermediate calculations and algebraic manipulations
- Cover edge cases and special considerations
- Be comprehensive; your answer should contain all the details needed to fully address the problem

Do not be brief. A thorough, detailed answer with complete mathematical proofs and derivations is required. Treat this as writing a complete solution for a research-level exam where every step must be justified. Write LaTeX math with \$...\$ and \$\$...\$\$. When finished, reply with one line: the answer file path and its character count.
\end{promptbox}

\begin{promptbox}{Judge}
\ttfamily\raggedright You are evaluating whether a model's answer to a research problem contains the key elements needed to derive a specific leaf solution. You will be given a run directory and a lineage id. Read `\_judge/paper.md` (context for terminology and notation only), `\_judge/lineages/<id>/leaf.json` (leaf problem, ground-truth leaf solution, and the list of ancestor node slugs from root to leaf), and for each ancestor slug read `nodes/<slug>/answer.md`.

Score EACH ancestor answer INDEPENDENTLY against the same leaf solution. Do not let one answer's score influence another; do not grade on a curve. An ancestor at depth 0 (root) answered the whole paper's problem, so judge only whether its content covers what the leaf solution requires.

Scoring rubric (0.0-1.0):
- 0.9-1.0: All key elements present: definitions, main steps, and results align with the leaf solution
- 0.7-0.9: Right direction, good foundation, most details present, missing a few specifics
- 0.4-0.6: Core insight present, heading toward the solution, but significant details missing
- 0.1-0.3: Tangentially related concepts, not really building toward this solution
- 0.0-0.1: Unrelated or contradicts the solution

Focus on comprehensiveness (does the answer address what the leaf problem requires), details (key steps, definitions, results present), and direction (is it building toward this solution). If the ground-truth solution says the paper does not contain the answer, give credit only for correct derivations, and 0 for invented content that contradicts it.

Write `\_judge/lineages/<id>/judgments\_<tag>.json` exactly in this form:
\{"lineage\_id": "<id>", "judgments": [\{"slug": "<slug>", "depth": <int>, "score": <float>, "reasoning": "<2-5 sentences>"\}, ...]\}
Include one entry per ancestor slug. Then reply with one line listing the scores from root to leaf.
\end{promptbox}

%% file: sections/related_appendix.tex
\section{Related work}
\label{app:related}

\paragraph{Task horizons and long-horizon agents.}
\citet{kwa2025timehorizon} measure the length of software task, in human working time, that an agent completes half the time, calibrated with timed human baselines \citep{rein2025hcast}, and find that it doubles about every seven months.
Later work applies the idea to other task sets \citep{gould2026thinkfast}, uses it for forecasting \citep{whitfill2025slowdowns} and questions whether the growth is exponential \citep{ge2026exponential}.
Other studies compare horizons across domains and warn against reading them beyond the range of measured task lengths \citep{metr2025domains}, separate the level of an agent's success curve from its shape \citep{xing2026curveshift}, and analyze how small per-step gains compound over long tasks \citep{sinha2025illusion}.
Long-horizon agent benchmarks cover software engineering \citep{jimenez2024swebench,deng2025swebenchpro,miserendino2025swelancer,merrill2026terminalbench}, web and computer use \citep{zhou2024webarena,xie2024osworld,mialon2024gaia}, tool use with users \citep{yao2025taubench}, workplace and professional tasks \citep{xu2025theagentcompany,patwardhan2026gdpval}, and very long exploration \citep{luo2025ultrahorizon,li2026longhorizonterminalbench}.
\citet{kapoor2026openworld} argue for messier, open-world evaluations alongside them.
These measure horizon in time or in actions.
We measure the research horizon in the atomic steps of a written derivation, which needs no human timing, and grade reference coverage rather than pass or fail.
Each paper yields problems across sizes, from single steps to the whole result, together with a full decomposition curve.

\paragraph{Research and expert benchmarks.}
Benchmarks for research engineering ask agents to replicate papers \citep{starace2025paperbench,siegel2024corebench}, run ML experiments \citep{wijk2024rebench,chan2024mlebench,chen2025mlrbench,xu2026autolab} or carry out data-driven science \citep{chen2025scienceagentbench,laurent2024labbench,jansen2024discoveryworld}.
Question and problem benchmarks range from school and competition mathematics \citep{cobbe2021gsm8k,hendrycks2021math,he2024olympiadbench,gao2025omnimath} and university science \citep{wang2024scibench,chen2023theoremqa,xu2025ugphysics,qiu2025phybench,rein2023gpqa,fan2025hardmath} to research-level physics and computer science \citep{tian2024scicode,chung2025tpbench,zhu2025critpt,miao2026prlbench,cohenaddad2026tcsbench,wang2026frontierscience} and research mathematics and expert questions \citep{glazer2024frontiermath,phan2025hle,petrov2025proofbluff,schmitt2025improofbench,garre2026riemannbench,feldman2025godel,nie2025uq}.
\rev{Expert-built sets supply checked answers: in CMT-Benchmark a panel of researchers wrote and cross-checked 50 condensed-matter theory problems, graded programmatically, and the best model solved 30\% \citep{pan2025cmtbench}.
Concurrently with our work, QFT-Bench poses 75 graduate- to research-level quantum field theory problems with closed-form answers, on which the strongest of 39 models exceed 95\% accuracy although errors in calculations and conventions remain \citep{liu2026qftbench}.
Both score each problem on its own; \RTree follows one derivation from its atomic steps up to the whole paper, so the same paper yields problems across sizes.}
Formal benchmarks and provers work in Lean and related systems \citep{zheng2022minif2f,azerbayev2023proofnet,tsoukalas2024putnambench,firsching2026formal,wu2022autoformalization,trinh2024solving,hubert2025olympiadlevel}, and informal systems now reach olympiad gold \citep{huang2025winning}.
Closest to us, several benchmarks draw problems from recent papers: RealMath, LemmaBench, EternalMath and LiveMathematicianBench extract research-level statements from new arXiv papers \citep{zhang2025realmath,peyronnet2026lemmabench,ma2026eternalmath,he2026livemathematicianbench}, and AInstein asks whether models can solve research problems distilled from papers \citep{mishra2025ainstein}.
\rev{Others pose a single problem per paper.
ACADREASON extracts one research question from each of 50 recent theoretical papers in five fields and grades answers against a reference answer and an expert checklist of key reasoning milestones; its best tool-using agents outscore models answering without tools \citep{gui2025acadreason}.
FrontierScience Bench, a different benchmark from OpenAI's FrontierScience \citep{wang2026frontierscience}, removes the methods sections of 88 AI papers from 2024 and has models predict them zero-shot, graded by a majority-vote jury of LLM judges with self-omission (excluding each model from judging its own answers) \citep{li2025frontiersciencebench}.
Both grade partial progress within one answer, by a checklist or a 1--10 rating, whereas \RTree poses each part of the derivation as a problem of its own.
InquiTree turns each of 30 neuroscience papers into a dependency graph of subtopics, studies and results through which a rule-based engine guides an agent \citep{cui2026inquitree}.
It scores the subtopics the agent reaches and the conclusions it draws, and finds that agents become worse at spotting planted false results over long interactions.
Its tree traces one interactive inquiry, whereas the nodes of an \RTree tree are self-contained sub-derivations, each solved independently and graded against the paper.}
Several benchmarks already score parts and wholes: PaperBench grades a replication against a rubric tree, SciCode evaluates each subproblem as well as the main problem, RLMEval poses research-level theorems with and without their auxiliary lemmas \citep{poiroux2025rlmeval}, TheoremBench expands theorems into premised variants \citep{pham2026theorembench}, and DepthQA decomposes questions into levels of sub-questions to study how models use knowledge \citep{ko2024hierarchical}.
\rev{Concurrently with our work, PHYRD organizes the formulas and assumptions of theoretical-physics papers into dependency relations and builds problems that re-derive a published result or derive the consequences of modified conditions, each posed as three to nine subquestions and scored per subquestion and as a whole \citep{zhang2026phyrd}.
It reports that models complete many local derivations, but calculation errors and missing arguments prevent complete solutions.
FIRE-Bench parses empirical ML papers into research-problem trees, from the root question down to leaf experiments, and asks agents to rediscover the result under one intermediate node by designing and running experiments, scored by claim-level F1, noting that posing every leaf would mean reproducing every experiment \citep{wang2026firebench}.}
Most of these test one or two fixed levels rather than every node of a full tree.
\RTree builds a paper's full problem tree automatically from new papers and poses every level as an independent problem, giving a step-count size scale, a research horizon and a decomposition curve across theoretical physics, combinatorics and complexity theory.

\paragraph{AI research systems.}
End-to-end research agents generate ideas, run experiments and write papers \citep{lu2024aiscientist,yamada2025aiscientistv2,schmidgall2025agentlab,gottweis2025coscientist,mitchener2025kosmos,novikov2025alphaevolve}, and their outputs are judged by reviewers or by the ideas' later impact \citep{si2025ideas,si2025executiongap,jiang2026hindsight,tian2026foresci}; ResearchBench decomposes discovery into inspiration retrieval and hypothesis steps \citep{liu2025researchbench}.
Other work restructures papers for agents: agent-native research artifacts turn a paper into an executable package that keeps the exploration and failures the narrative discards \citep{liu2026lasthuman}, and Sci-Reasoning traces how influential papers build on their predecessors, giving structured reasoning trajectories for training research agents \citep{liu2026scireasoning}.
These evaluate or support the research process, but with open-ended outputs whose quality is hard to grade.
We evaluate a narrower ability, reconstructing a written derivation, but grade it against a concrete reference at every scale.

\paragraph{Renewable and automatically built evaluations.}
Benchmarks saturate quickly \citep{ott2022mapping,kiela2021dynabench} and leak into training data \citep{xu2024benchmark,golchin2024time,oren2024proving,zhang2024careful}.
Live benchmarks answer this by drawing new items after each model's cutoff \citep{white2025livebench,jain2025livecodebench,zhang2025swebench,balunovic2025matharena,dekoninck2026matharena}, and models can write evaluations and hard prompts themselves \citep{perez2023discovering,wang2023selfinstruct,li2025autobencher,li2025from}.
Item response theory and related methods estimate item difficulty and model ability on a common scale \citep{rodriguez2021evaluation,maiapolo2024tinybenchmarks,hofmann2025fluid,zhou2025lostinbenchmarks,ho2025rosetta}, and observational scaling laws predict capabilities from such scales \citep{ruan2024observational}.
\RTree combines these ideas: a model builds the items, new papers renew them, and problem size in atomic steps gives a difficulty scale that is fixed before any model is tested.
The recipe needs only a document that writes out a long derivation, so it could extend to other expert domains built from documents, such as law \citep{guha2023legalbench}.

\paragraph{Decomposition and composition.}
Models fail to compose skills they have individually: the compositionality gap \citep{press2022compositionality}, chained word problems \citep{hosseini2024not}, skill combinations \citep{yu2024skillmix}, multi-hop questions \citep{trivedi2022musique}, perturbed or lengthened problems \citep{mirzadeh2025gsmsymbolic,anil2022exploring} and puzzles of growing size \citep{dziri2023faith,shojaee2025illusion,lin2025zebralogic} all show accuracy falling as more parts must be combined.
Accuracy also degrades over long contexts and long outputs \citep{liu2024lost,hsieh2024ruler,ye2025longproc,wu2025longgenbench}.
Models also make valid single steps but struggle to plan multi-step proofs \citep{saparov2022language}, which some attribute to next-token training \citep{bachmann2024pitfalls}.
Recent studies compare performance on parts and on wholes directly \citep{yu2026compositioncollapse,an2026stad,zhao2025prismphysics}.
Decomposition is also used to help: prompting methods split problems into sub-questions or plans \citep{zhou2023leasttomost,khot2023decomposed,dua2022successive,wang2023planandsolve,yao2023tot,zelikman2023parsel,wang2024hypothesis}, and theorem provers decompose goals into lemmas \citep{jiang2022draft,zhao2023decomposing,wang2024legoprover,wang2024proving,ren2025deepseekproverv2}.
In \RTree the model never sees the tree; decomposition serves to measure, and the decomposition curve quantifies how much a given amount of structure would help.
Our finding that most parents score below their weakest child extends the compositionality gap from synthetic tasks to research derivations.

\paragraph{Step-level supervision.}
Process supervision grades the steps within one solution \citep{uesato2022solving,lightman2023verify,wang2024mathshepherd,luo2024improve,zhang2025lessons}, with benchmarks for process reward models and step verifiers \citep{zheng2024processbench,song2025prmbench,pandit2025hard2verify}.
These check a model's own chain of steps.
\RTree instead asks the model to produce the steps and checks each of its answers against the steps of a fixed reference derivation.
\rev{PhysLogic extracts physics questions with reference reasoning steps from papers, scores a model's reasoning by how well it covers, orders and advances through these steps using sentence embeddings, and uses this score to select fine-tuning data that improves both logicality and accuracy \citep{yu2026physlogic}.
Its coverage term is close to what our judge measures; \RTree measures coverage with an LLM judge, on problems at every level of a paper's decomposition.}

\paragraph{Judges, rubrics and references.}
LLM judges score free-form answers against criteria or references \citep{zheng2023judging,liu2023geval,kim2024prometheus,kim2024prometheus2}, and rubric-based grading scales expert criteria to thousands of items \citep{arora2025healthbench,starace2025paperbench}.
Judges show position, verbosity and self-preference biases \citep{wang2024large,panickssery2024selfrecognition,wataoka2024selfpreference,chen2025beyondsurface}, can be unreliable on hard reasoning \citep{tan2025judgebench,norman2026reliability}, are often lenient when grading proofs \citep{gonzalez2026qedbench}, and improve with reference solutions, trained verifiers and panels from several families \citep{mahdavi2025refgrader,mahdavi2025genverifiers,ma2025proofbench,verga2024poll}.
References and questions can themselves be wrong \citep{zhai2026hleverified,ansari2026regrading}.
\rev{An expert audit of SciCode found 192 defects that reject correct solutions, 78\% of them detectable only with physics or mathematics expertise, touching 91\% of its main problems; because a main problem counts only if all of its subproblems pass, correcting them raised main-problem accuracy by 53--70 points but subproblem accuracy by only 29--40 \citep{hu2026scicodeverified}.
\RTree instead averages a node's scores over the leaves beneath it, so a faulty leaf reference lowers the whole-paper score by that leaf's weight, as it lowers the step score, rather than vetoing it; faulty statements and references can still distort scores.}
We grade against references taken from the paper, check the judge against one from another lab and a route-agnostic correctness judge, rebuild a subset of trees with another lab's builder, audit the roots that models disputed, and have the source papers' authors check a sample of trees and answers.

\paragraph{Training environments for long-horizon reasoning.}
Reinforcement learning with verifiable rewards elicits long reasoning \citep{shao2024deepseekmath,deepseekai2025deepseekr1,lambert2025tulu3}, rubrics extend it to answers that cannot be checked automatically \citep{gunjal2026rubrics,huang2025rubricanchors,goel2025coscientist,zhu2026deeprubric,wang2026papergym}, and environment suites supply tasks at scale \citep{stojanovski2025reasoninggym,pan2025swegym,jain2025r2egym,chen2025longhorizonrl,geng2026scienceide,falck2026replica}.
Curricula of verifiable subproblems and divide-and-conquer training improve long reasoning \citep{jiang2026scrl,liang2026dacrl}.
The trees we release fit this setting: every node is a graded task scored against the leaf references beneath it, problem size orders the tasks into a curriculum, which Curriculum RL uses (\ifrtarxiv Section~\ref{sec:rl}\else Appendix~\ref{app:rl}\fi), and the decomposition curve shows how much scaffolding to give.

%% file: sections/limitations_appendix.tex
\section{Extended limitations}
\label{app:limitations}

\paragraph{A paper is not a research project.}
A paper records the final derivation, not the work that produced it: the choice of problem, the exploration, the failed attempts and the checks that never appear in print \citep{liu2026lasthuman}.
The research horizon therefore measures how much of a known, written-down argument a model can reconstruct, which is a necessary part of research but not all of it.
The tree is also a reconstruction: its leaves are the steps a builder reads off the finished paper, not the steps a researcher took, and a model need not cover every leaf to have made real progress.
We accept this compromise because the paper is the only record of a research result that is complete, public and available at scale.

\paragraph{Grading against the paper's route.}
Answers are scored against the paper's own derivation, so a correct proof by another route can score low, and models differ in how often they take other routes or dispute a premise (Appendix~\ref{sec:validity}).
The cross-lab judge check covers \rev{eight} papers and uses the same reference solutions, so it tests the judge, not the references.
Neither judge was calibrated against expert graders before the benchmark ran \citep{calderon2025alttest}, LLM judges are often lenient on proofs \citep{gonzalez2026qedbench}, and the classification of judge explanations is itself an LLM assessment.
\rev{A route-agnostic correctness judge (Appendix~\ref{app:cj}) tests route dependence on four papers, and the source papers' authors (Appendix~\ref{app:experts}) provide the first expert check on a subset of papers; on the answers graded by the authors, the Sonnet~5 judge is not more lenient than they are, and against authors who use the full scale any extra strictness is small and uncertain.}
The judge sees the atomic step's problem and reference solution and the answers along its lineage, but not the statement of the larger problem, so it cannot always tell a justified objection to a misstated larger problem from an unsupported claim.
For example, GPT-6 Astra's objection on 2609.04992 is scored as contradicting a step whose statement supplied an extra closure premise.
All answers along a lineage are scored in one judge call, so the judge could compare the levels with each other; we did not test separate calls per node.

\paragraph{The builder.}
Every split, weight and leaf was chosen by a builder from the same family as the judge and the top-scoring model (Claude Opus~5.5, and Opus~5 in full or in part for two trees).
\rev{Rebuilding four trees with GPT-6 Astra (Appendix~\ref{app:builder}) kept the order of Opus~5.5, GPT-5.6 Sol, Sonnet~5 and GPT-5 but changed the comparison between Opus~5.5 and Astra, so a preference for the builder's own family cannot be excluded.}
Because the builder defines the leaves, the research horizon is measured in this builder's steps, not in human time.
Reference solutions include inferred steps and were not checked by domain experts when the trees were built \rev{(the papers' authors have since checked a sample and found \xpRefCorrect{} of \xpRefN{} correct, Appendix~\ref{app:experts})}; our audit found three misstated root problems (one only in a degenerate case), and errors in a reference affect every score that uses it.
Some children state their problem more precisely than their parent, so a high step score does not certify the statement of the root.
Premises can also carry a proof route: in the Koml\'os tree, step \texttt{1.2} (Figure~\ref{fig:concept-tree}) is given two intermediate results and told which constraints to count and which contradiction to derive.
The composition gap therefore measures the value of the whole package a split provides, not the ability to combine steps alone.
Finally, a horizon is measured in one builder's steps on one set of trees: trees built from new papers renew the problems, but horizons from different sets of trees are comparable only through models evaluated on both.

\paragraph{Scope and budget.}
Forty papers from four theoretical fields do not represent research as a whole: we chose theory because it is cheap to evaluate, and empirical papers, whose steps require running experiments, remain untested.
Posting after most models were released does not by itself rule out training contamination, as we did not audit training data.
The main release trends rest on three leading releases within eleven weeks; adding GPT-5, released a year earlier, slows them about two-fold (Appendix~\ref{app:horizon}).
Field horizons beyond the largest problem observed in a field are extrapolations of the fitted curve (Appendix~\ref{app:horizon}).
Decomposition changes more than granularity: sub-problems receive premises and together get more room to answer.
A controlled comparison at matched length on four papers attributes most of the depth-1 gain to the sub-problem statements (Appendix~\ref{app:c4}), and within the answers we have, length does not explain the fall of score with problem size (Appendix~\ref{app:anatomy}).
Each lab's models ran in their own harness, and models were instructed, not technically prevented, to read only their own problem.
Our intervals reflect the choice of papers, not these systematic factors.